\documentclass{article} 
\usepackage{iclr2027_conference,times}

\usepackage{amsmath,amsfonts,bm}

\def\eqref#1{equation~\ref{#1}}

\def\1{\bm{1}}

\DeclareMathAlphabet{\mathsfit}{\encodingdefault}{\sfdefault}{m}{sl}
\SetMathAlphabet{\mathsfit}{bold}{\encodingdefault}{\sfdefault}{bx}{n}

\usepackage{hyperref}
\usepackage{url}
\usepackage[utf8]{inputenc} 
\usepackage[T1]{fontenc}    
\usepackage{hyperref}       
\usepackage{url}            
\usepackage{booktabs}       
\usepackage{amsfonts}       
\usepackage{nicefrac}       
\usepackage{microtype}      
\usepackage{xcolor}         

\usepackage{kotex} 
\usepackage{graphicx}
\usepackage{subcaption}
\usepackage{amsmath}
\usepackage{cleveref}
\usepackage{multirow}
\usepackage{multicol}
\usepackage{amsmath}
\usepackage{wrapfig}
\usepackage{xcolor}
\usepackage{colortbl}
\usepackage{pifont}
\usepackage{caption}
\usepackage{overpic}
\usepackage{contour}
\usepackage{enumitem}
\usepackage{pgfplots}
\usepackage{pgfplotstable}
\pgfplotsset{compat=1.18}
\usepackage{multicol}
\usepackage[table]{xcolor}

\newcommand{\statUp}[2]{#1$_{\textcolor{red}{\,\text{(+#2\%)}}}$}
\newcommand{\statDown}[2]{#1$_{\textcolor{blue}{\,\text{(#2\%)}}}$}
\newcommand{\statEqual}[2]{#1$_{\,\text{(#2\%)}}$}
\renewcommand{\thefootnote}{\fnsymbol{footnote}}

\colorlet{revcolor}{blue}

\makeatletter
\newif\ifrevsec
\let\rev@orig@seccntformat\@seccntformat
\renewcommand{\@seccntformat}[1]{\ifrevsec\color{revcolor}\fi\rev@orig@seccntformat{#1}}
\makeatother

\DeclareCaptionFont{revc}{\color{revcolor}}

\usepackage{array, makecell}
\newcommand{\tightcell}[2]{\makecell[c]{#1\\[-2pt] \scriptsize$\pm$ #2}}

\definecolor{linkcolor}{HTML}{1A5FB4}
\hypersetup{
  colorlinks=true,
  linkcolor=black,
  citecolor=black,
  urlcolor=linkcolor
}

\title{FreeID: Calibrating Attention for Identity Preservation in Image-conditioned T2I Models}

\author{
Wongi Jeong\textsuperscript{1,*} \quad Seunggyu Lee\textsuperscript{1,*} \quad Suh Yoon Jeon\textsuperscript{1,*} \quad
Kyungryeol Lee\textsuperscript{1,*} \quad Se Young Chun\textsuperscript{1,2\dag} \\
$^{1}$Dept. of Electrical and Computer Engineering, $^{2}$INMC \& IPAI \\
Seoul National University, Republic of Korea \\
\texttt{\{wg7139, leeseunggyu, euniejeon, kr.lee, sychun\}@snu.ac.kr} \\[4pt]
{\small Project page: \href{https://ignoww.github.io/FreeID_project/}{\nolinkurl{ignoww.github.io/FreeID_project}}}
}

\iclrfinalcopy 
\begin{document}

\maketitle

\footnotetext[1]{Equal contribution.}
\footnotetext[2]{Corresponding author.}
\renewcommand{\thefootnote}{\arabic{footnote}}
\setcounter{footnote}{0}

\begin{figure}[h]
  \centering 
  \includegraphics[width=\linewidth]{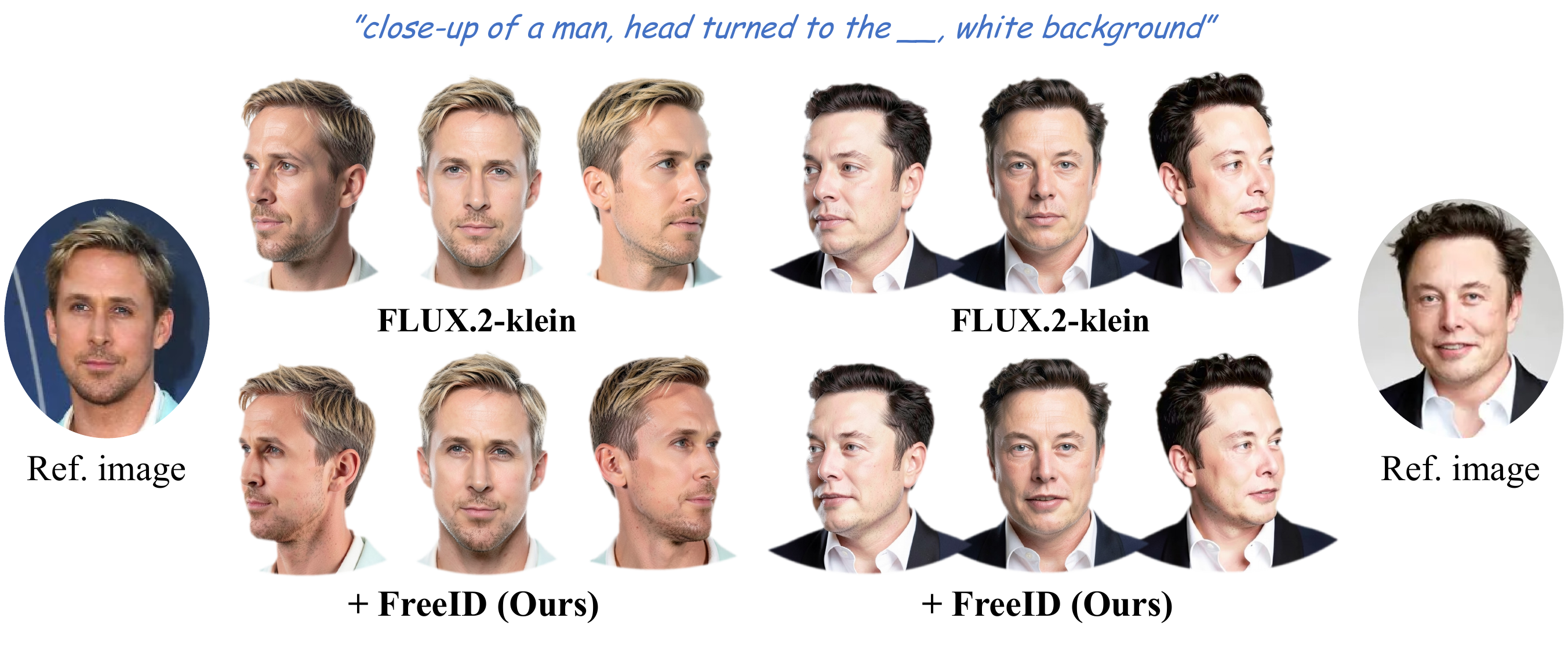}
  \caption{We propose \textbf{FreeID}, a training-free attention calibration framework that enhances identity preservation from a single reference image in image-conditioned text-to-image (IT2I) models.}
\end{figure}

\begin{abstract}
Text-to-Image (T2I) diffusion models have driven rapid progress in personalized image generation, yet preserving subject identity from a reference image remains a central challenge. Conventional pipelines add identity through per-subject optimization or learned identity-conditioning modules trained on large-scale data. More recently, image-conditioned T2I (IT2I) models condition on reference images natively, processing text, reference images, and generation tokens within a unified attention framework. Yet this native conditioning still fails in demanding cases such as cross-view generation or small-scale subjects. Our analysis traces this failure to a specific mechanistic gap: IT2I models identify \emph{which} reference tokens to attend to, but lack a mechanism to calibrate \emph{how much} attention identity-critical features should receive, under-weighting them relative to peripheral ones; boosting facial attention alone recovers identity. Motivated by findings from human face recognition that internal facial regions carry disproportionate identity weight, we propose FreeID, a training-free framework that closes this gap at inference time. FreeID exploits the model's own attention responses to match reference facial keypoint tokens to their corresponding generation tokens, then injects sparse attention biases that amplify these identity-critical links, with magnitudes set by a closed-form bound on attention-output drift that adapts per token and step. Applied to state-of-the-art IT2I models, FreeID improves face similarity by up to 17.2\% with negligible quality degradation, and further improves learned identity modules and image-to-video (I2V) models.
\end{abstract}

\section{Introduction}

Text-to-Image (T2I) diffusion models~\citep{rombach2022high, esser2024scaling, wu2025qwen, xie2025sana, black2024flux} have demonstrated unprecedented capabilities in visual generation. This rapid advancement has sparked a growing demand for personalized image generation, which aims to synthesize images guided by specific reference images to strictly preserve subject identity within novel contexts.

In conventional T2I pipelines, reference-image conditioning is typically retrofitted onto models originally designed for text-only generation:
per-subject optimization
is costly, while adapter- and encoder-based alternatives 
rely on learned auxiliary modules, and training-free methods 
still operate mostly within T2I or inpainting pipelines rather than models with native reference-image tokens (Sec.~\ref{subsec:idpres}).
Recently, Image-conditioned Text-to-Image (IT2I) models~\citep{black2025flux2, team2025longcat, xiao2025omnigen} have emerged as a natural alternative: they
treat text, reference-image, and generation tokens as interconnected inputs within a unified attention framework,
enabling direct cross-modal interactions and reference-image conditioning without additional training or auxiliary adapters.

However, even IT2I models struggle to preserve identity in challenging scenarios such as cross-view generation or when the generated subject appears at a small scale, where even subtle facial deviations can noticeably affect perceived identity. Through careful analysis, we identify what IT2I models know (Sec.~\ref{sec:IT2I_knows}) and what they do not know (Sec.~\ref{sec:IT2I_doesnt_know}). During generation, IT2I models exhibit strong semantic alignment: each generation token (query) concentrates on its corresponding reference tokens (keys) while barely attending to irrelevant regions. However, IT2I models do not know \textit{how much} to attend to these tokens for effective identity preservation. We observe that IT2I models tend to over-attend to less identity-critical details such as hair and clothing, rather than the internal facial features that carry disproportionate identity weight—a disparity consistent with findings from human face recognition research~\citep{bruce1986understanding, sinha2007face, valentine1991unified}. Building on this analysis, we propose \textbf{FreeID}, a training-free plug-in that closes this gap by calibrating the host model's reference attention toward facial keypoint tokens.
Our contributions are as follows:
\begin{itemize}[leftmargin=0.6cm, topsep=0.3em, itemsep=0.2em]
\item We reveal a key limitation of IT2I models for identity preservation: their attention localizes corresponding reference regions but allocates less to identity-critical facial features than peripheral ones. Boosting facial attention alone recovers identity, confirming this under-allocation causes drift. 
\item We introduce FreeID, a training-free attention calibration method that leverages the model's own attention maps to match reference facial keypoint tokens to their corresponding generation tokens, then injects sparse biases only into identity-relevant reference-attention links.
\item We derive a closed-form bound on the attention-output drift induced by the bias, yielding a per-token adaptive bias magnitude governed by a single parameter $\tau$, and an architecture-aware rule that predicts $\tau$ from the number of blocks and steps as a starting point.
\item We demonstrate that FreeID improves identity preservation across diverse IT2I backbones with minimal impact on image quality and text alignment, and complements learned identity modules and image-to-video models.
\end{itemize}

\section{Related Work}
\subsection{Identity preservation in diffusion models}
\label{subsec:idpres}

Early personalization methods learn specific concepts from reference images through either model weight fine-tuning \citep{gu2023mix, kumari2023multi, liu2023cones, ruiz2023dreambooth, shah2024ziplora, zhu2025multibooth, seo2025efficient}, which updates the network weights directly, or embedding optimization \citep{galimage}, which learns a new textual representation without altering the base model. While these techniques achieve identity preservation, they require significant computational resources and time due to the iterative optimization process necessary for each new subject.

To improve efficiency, encoder-based methods have been developed to pre-train auxiliary modules on large-scale datasets \citep{li2023blip, zhang2024flashface, wangms, li2024photomaker, guo2024pulid, zhang2024ssr}. Instead of training full encoders, some approaches learn specialized adapters to inject identity \citep{chen2024anydoor, wang2024instantid, tan2025ominicontrol, ye2023ip}. While these approaches enable efficient zero-shot inference, they require large-scale identity-specific training, and FreeID can be applied on top of them (Sec.~\ref{sec:Generalization}).
An alternative line of work sidesteps external modules by fine-tuning the base model itself on self-generated paired data~\citep{cai2025diffusion}, achieving competitive zero-shot identity preservation without per-subject optimization—but still requiring a training stage.

Training-free methods offer an efficient alternative via shared attention and feature injection~\citep{tewel2024training}, inpainting-based prompting with uniform reference-attention enhancement~\citep{shin2025large}, token replacement~\citep{feng2026personalize}, sampling-time concept composition~\citep{kwontweediemix}, or attention manipulation for pretrained ID adapters~\citep{karpukhin2025fastface}.
While avoiding per-subject parameter updates, they generally retrofit reference conditioning onto T2I/inpainting pipelines or adapters, rather than calibrating identity-relevant reference attention within native IT2I models.

\subsection{Image-conditioned text-to-image models}
Recently, Image-conditioned Text-to-Image (IT2I) models~\citep{black2025flux2, team2025longcat, xiao2025omnigen} have emerged based on unified diffusion transformers. These models natively process multi-modal inputs. As this paradigm is nascent, the number of publicly available IT2I models remains limited; several capable systems exist only as closed APIs~\citep{gptimage, nanobanana, grok, seedream}, where the underlying architectures are not disclosed.

IT2I models support visual conditions through a unified token sequence. Concatenating text tokens $\mathbf{T}$, reference image tokens $\mathbf{I}$, and generation tokens $\mathbf{Z}$, the update for generation-token queries is:
\begin{equation}
\label{eq:it2i}
\mathbf{Z} \leftarrow 
\operatorname{softmax}_{\mathrm{key}}\left(
\frac{(\mathbf{Z}\mathbf{W}_Q)([\mathbf{T};\mathbf{I};\mathbf{Z}]\mathbf{W}_K)^\top}{\sqrt{d_h}}
\right)
([\mathbf{T};\mathbf{I};\mathbf{Z}]\mathbf{W}_V).
\end{equation}
where $\mathbf{W}_Q,\mathbf{W}_K,\mathbf{W}_V$ are learned projection matrices and $d_h$ is the head dimension.
Queries from $\mathbf{Z}$ thus interact directly with the keys and values of both $\mathbf{T}$ and $\mathbf{I}$, whereas standard T2I models use only $[\mathbf{T};\mathbf{Z}]$ and require additional encoders, adapters, or fine-tuning to incorporate reference images.

\section{Analysis}
\label{sec:analysis}

\subsection{What IT2I models already know: Region awareness and semantic alignment}
\label{sec:IT2I_knows}
\begin{figure*}[!t]
    \centering
    \includegraphics[width=\linewidth]{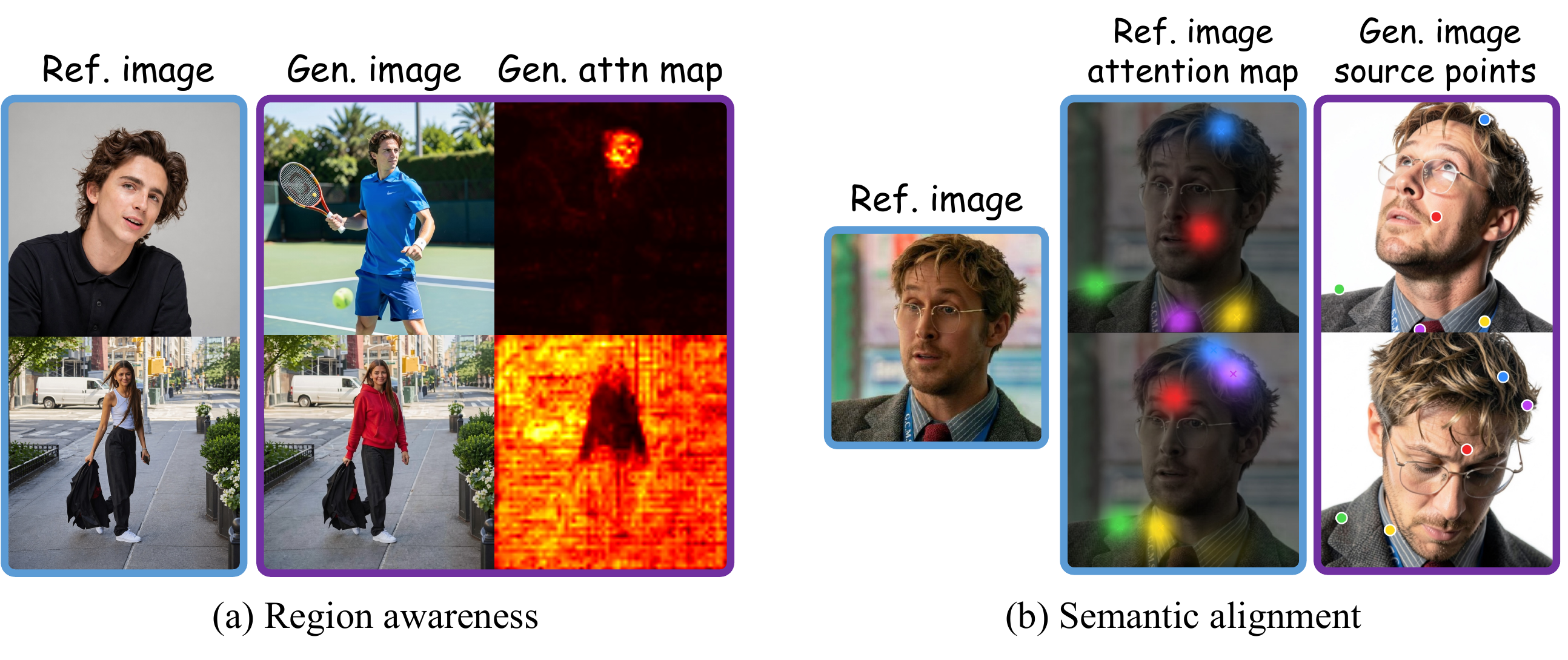}
    \vspace{-0.5cm}
    \caption{\textbf{Intrinsic spatial awareness in IT2I models.} \textbf{(a)} Attention maps showing which regions of the generated image are most influenced by the reference image. \textbf{(b)} Localized semantic alignment analysis revealing that IT2I models identify which regions of the reference image to attend to for each local area in the generated output.}
    \vspace{-0.3cm}
    \label{fig:IT2I_knows}
\end{figure*}

Fig.~\ref{fig:IT2I_knows}(a) presents attention maps that indicate which regions of the generated image are most influenced by the reference image. Each attention value represents the aggregated influence across all reference latent tokens, demonstrating that IT2I models understand \emph{which} spatial regions should be derived from the reference image. This observation is supported by quantitative analysis over 50 samples. We measure each generation token's reference attention, normalized to its sample's mean. The result shows higher reference attention in personalized regions (2.56) than in background regions (0.66), indicating that personalized regions rely more strongly on the reference image. Full protocol and metric 
definitions are in Appendix~\ref{supp:attention_analysis}.

While Fig.~\ref{fig:IT2I_knows}(a) provides an aggregated view of how strongly each generated region attends to the reference image, we analyze \emph{where} in the reference image each local region of the generated output attends to. We first quantify the selectivity of reference attention using normalized attention entropy, finding lower entropy in personalized regions (0.52) than in background regions (0.70), indicating that personalized regions concentrate their attention on a smaller set of reference tokens. Fig.~\ref{fig:IT2I_knows}(b) reveals the specific reference locations that each generated region relies on. IT2I models exhibit semantic alignment: each local region attends predominantly to its corresponding region in the reference image. This attention is fine-grained, even within visually similar or repetitive regions such as hair.

\subsection{What IT2I models do not know: Misaligned attention allocation for identity preservation}
\label{sec:IT2I_doesnt_know}
\begin{figure*}[h]
    \centering
    \vspace{-0.2cm}
    \includegraphics[width=\linewidth]{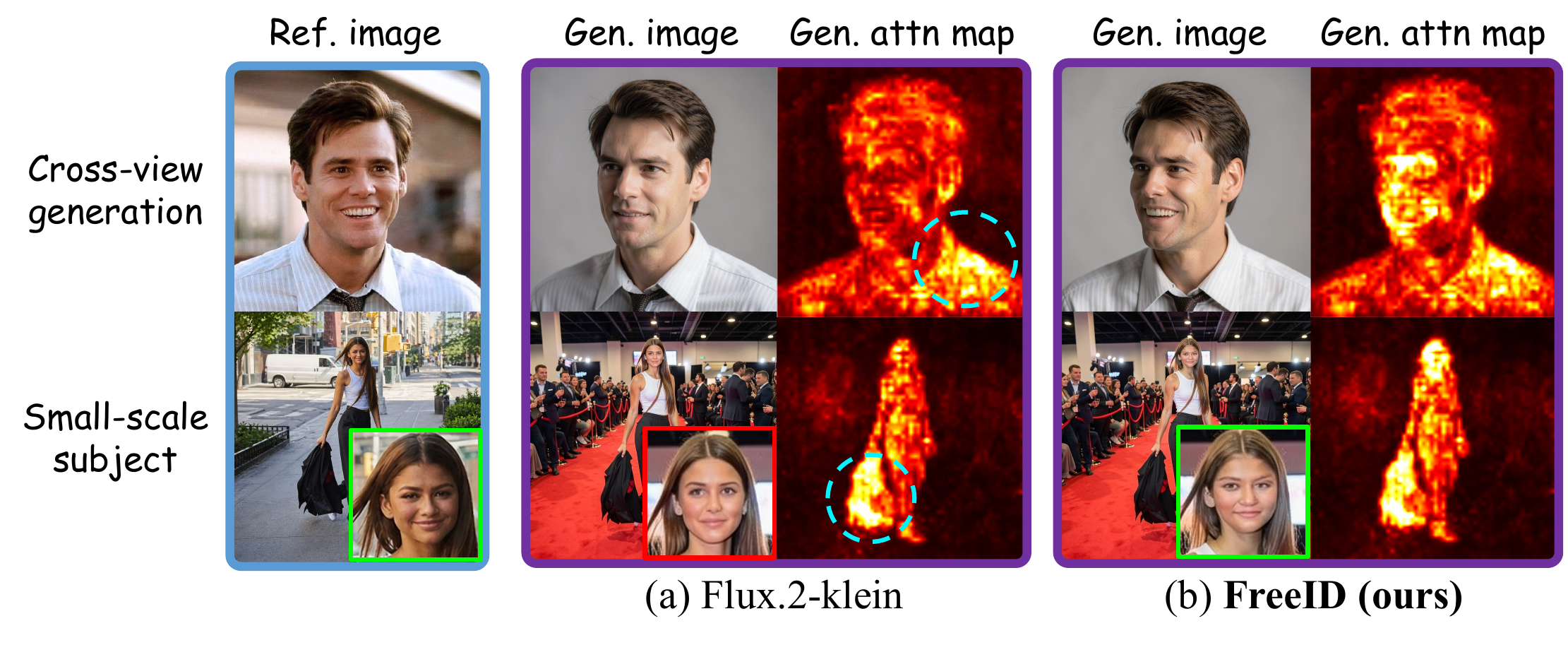}
    \vspace{-0.5cm}
    \caption{\textbf{Misaligned attention allocation in IT2I models.} \textbf{(a)} Attention maps revealing that IT2I models disproportionately focus on peripheral features (hair, clothing) rather than identity-defining facial features (\textcolor{cyan}{highlighted in cyan}). \textbf{(b)} Effect of attention bias injection: applying attention bias to facial regions during intermediate denoising steps improves identity preservation but requires careful calibration to avoid artifacts.}
    \vspace{-0.2cm}
    \label{fig:IT2I_doesnt_know}
\end{figure*}


Fig.~\ref{fig:IT2I_doesnt_know}(a) shows attention maps during identity-preserved image generation, similar to Fig.~\ref{fig:IT2I_knows}(a), but reveals an imbalance in attention allocation: IT2I models know \emph{where} to attend, but not \emph{how much}. 
Cognitive research in face recognition~\citep{bruce1986understanding, sinha2007face} shows that humans perceive identity primarily through internal facial features rather than peripheral details such as hair texture or clothing, suggesting that these features should receive the most reference attention. However, the attention maps reveal that current IT2I models disproportionately attend to these peripheral elements.
Our quantitative analysis supports this: decomposing the personalized region into face and peripheral, we observe higher per-token reference attention in peripheral regions (2.73) than in face regions (1.78). This imbalance explains why identity drift concentrates in the two settings of Fig.~\ref{fig:IT2I_doesnt_know}(a): peripheral regions such as hair and clothing can be copied from the reference regardless of pose, whereas under viewpoint change the face must be re-synthesized from weakly attended tokens, and at small scale those tokens are few to begin with.

Fig.~\ref{fig:IT2I_doesnt_know}(b) demonstrates the effect of injecting attention bias toward facial regions during intermediate denoising steps, using the calibration we develop in Sec.~\ref{sec:method}. When attention bias is applied to guide the model toward face-relevant reference tokens, identity preservation improves compared to the baseline. However, this injection requires calibration: excessive bias values or attending to undesired reference regions can cause image degradation, introducing artifacts or incorporating background elements into the generated subject.

These observations reveal a critical gap in current IT2I models: while they possess strong spatial correspondence capabilities, they lack the ability to allocate sufficient attention to identity-critical facial features. Importantly, this under-allocation is causal rather than merely correlated with identity drift: Fig.~\ref{fig:IT2I_doesnt_know}(b) shows that raising facial attention alone, with the model itself unchanged, recovers identity.
In the following section, we introduce FreeID, a training-free framework that closes this gap by directly calibrating reference attention toward identity-critical facial regions.

\section{Method}
\label{sec:method}
\begin{figure*}[t]
    \centering
    \includegraphics[width=0.95\linewidth]{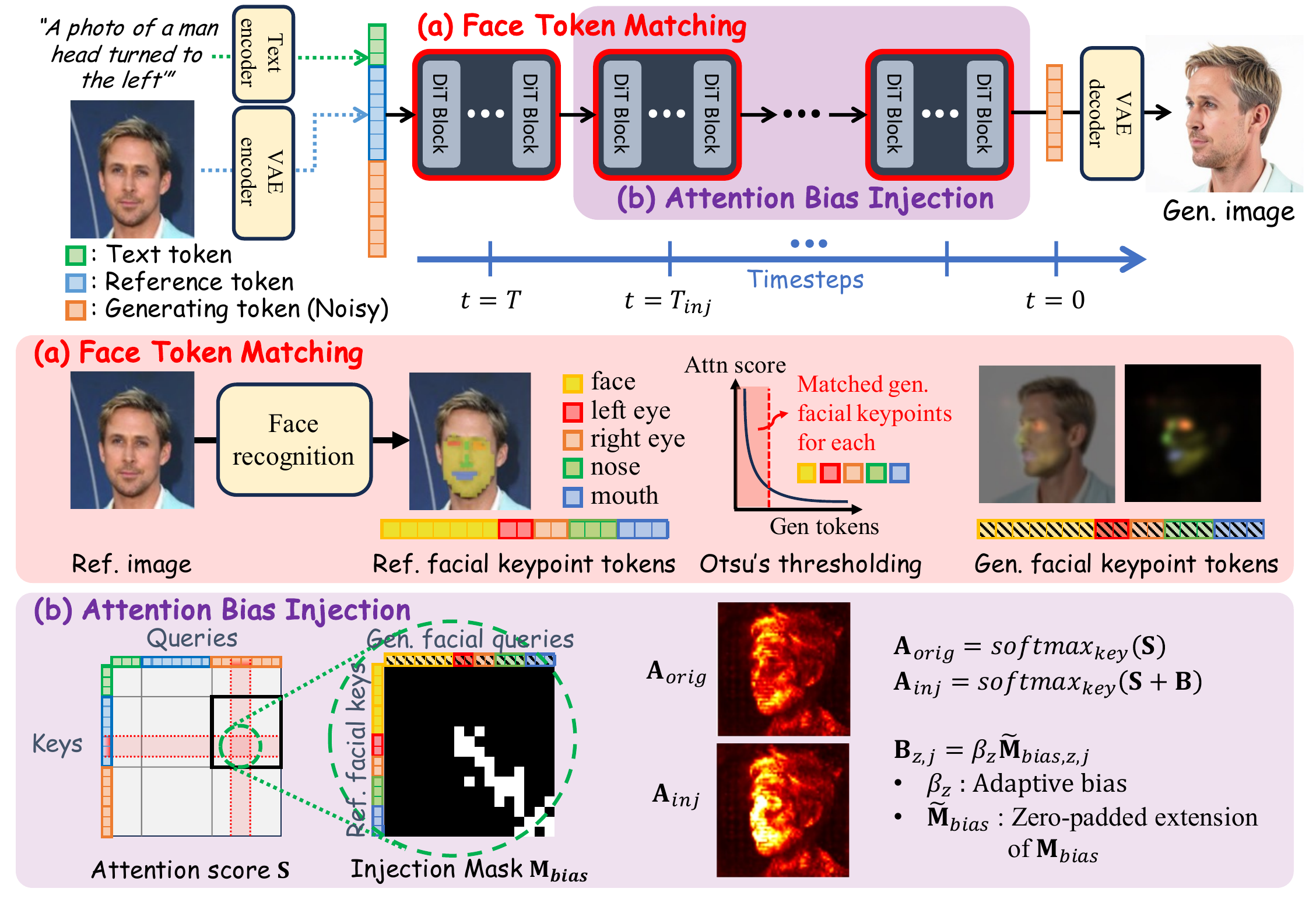}
    \caption{\textbf{Overall framework of FreeID.} Text, reference image, and generating tokens are concatenated as multimodal inputs to the IT2I model. FreeID enhances identity preservation performance through two key stages. \textbf{(a)} We detect facial keypoints in the reference image and match them to corresponding generating tokens through attention analysis, without requiring VAE decoding. \textbf{(b)} We identify the reference tokens most attended to by each facial keypoint generation token, construct an injection mask, and apply adaptive bias to amplify attention weights. This process increases attention scores for identity-critical facial features (see Sec.~\ref{sec:IT2I_doesnt_know}), resulting in improved identity preservation.}
    \vspace{-0.4cm}
    \label{fig:overall_framework}
\end{figure*}

Based on Sec.~\ref{sec:IT2I_knows} and~\ref{sec:IT2I_doesnt_know}, we propose \textbf{FreeID}, a training-free method to enhance identity preservation in IT2I models. As illustrated in Fig. ~\ref{fig:overall_framework}, FreeID consists of two components: face token matching (Sec.~\ref{sec:Face token matching}) for identifying face tokens, and attention bias injection (Sec.~\ref{sec:Attention bias injection}) for strengthening identity consistency.

\subsection{Face token matching}
\label{sec:Face token matching}

As observed in Sec.~\ref{sec:IT2I_knows}, generation tokens in IT2I models already attend to corresponding regions of the reference image. We exploit this property to identify key facial identity tokens.

Let $\mathbf{S}\in\mathbb{R}^{N_Z\times N}$ be the pre-softmax logits from generation-token queries to the full key sequence $[T,I,Z]$. We compute $\mathbf{A}=\operatorname{softmax}_{\mathrm{key}}(\mathbf{S})$ and denote its reference-token slice by $\mathbf{A}^{I}=\mathbf{A}_{:,\mathcal{I}}\in\mathbb{R}^{N_Z\times N_I}$. A face recognition model detects $K$ semantic facial keypoints in the reference image, and each keypoint category $k$ is mapped to reference token indices $\mathcal{R}_k$. For each keypoint, we aggregate the attention received by its reference tokens:
\begin{equation}
\mathbf{M}_k = \sum_{i \in \mathcal{R}_k} \mathbf{A}^{I}_{:, i}.
\end{equation}
The response map $\mathbf{M}_k$ is reshaped to the generation-token grid and thresholded by Otsu's method~\citep{otsu1979threshold} to obtain keypoint-aligned generation tokens at each denoising step (ablated against fixed thresholds in Appendix~\ref{supp:otsu}).

\subsection{Attention bias injection}
\label{sec:Attention bias injection}

Although generation tokens attend to the corresponding reference regions, their attention strength is often insufficient for identity preservation. We therefore amplify only the most relevant face-related links, since globally amplifying reference tokens can introduce artifacts such as color distortion (Fig.~\ref{fig:ablation_token}).

For each keypoint-aligned generation token, we sort its reference attention weights and retain only the top-ranked reference tokens whose cumulative mass reaches $r=0.8$ of its total reference attention. This yields a binary mask $\mathbf{M}_{\text{bias}}\in\{0,1\}^{N_Z\times N_I}$. We then inject an adaptive bias matrix $\mathbf{B}$ with nonzero entries restricted by its zero-padded extension $\widetilde{\mathbf{M}}_{\text{bias}}\in\{0,1\}^{N_Z\times N}$:
\begin{equation}
\mathbf{A}_{\text{inj}} = \operatorname{softmax}_{\mathrm{key}}(\mathbf{S}+\mathbf{B}).
\end{equation}
Here, $\mathbf{B}_{z,j}=\beta_z\widetilde{\mathbf{M}}_{\text{bias},z,j}$, where the token-wise intensity $\beta_z$ is adaptively selected to avoid over-amplification.
As illustrated in Fig.~\ref{fig:overall_framework} (top), FreeID applies attention bias across denoising steps. At the first step, no bias is applied, as the initial attention is used to identify face-aligned generation tokens. From the second step onward, the bias is applied to the face tokens identified in the previous step, which are then updated using the current attention.
Attention manipulation has been used for text-driven editing~\citep{hertz2022prompt} and layout control via additive logit modulation~\citep{kim2023dense}, but with user-specified targets on text-token attention; our bias instead acts on reference attention at model-found correspondences.
We detail the adaptive bias regulation in Sec.~\ref{sec:Adaptive bias selection}.

\subsection{Adaptive bias selection}
\label{sec:Adaptive bias selection}

To prevent image degradation from excessive bias injection, we regulate $\beta_z$ by bounding the attention-output drift caused by the injected bias. For a generation token $z$, let $\Omega_z$ be the selected key positions activated by $\widetilde{\mathbf{M}}_{\text{bias}}$, and let $p_\Omega^{(0)}(z)$ be their baseline attention probability.
When the selected logits are increased by $\beta_z$ and all other logits are unchanged, the selected probability mass becomes:
\begin{equation}
    p_\Omega^{(\beta_z)}(z)
    =
    \frac{e^{\beta_z}p_\Omega^{(0)}(z)}
    {e^{\beta_z}p_\Omega^{(0)}(z)+(1-p_\Omega^{(0)}(z))}.
\end{equation}
Let $\Delta p_z=p_\Omega^{(\beta_z)}(z)-p_\Omega^{(0)}(z)$. Under the two-group view of selected keys versus their complement, the resulting attention-output perturbation is bounded by:
\begin{equation}
    \|\Delta \mathbf{o}_z\|
    = \Delta p_z \cdot \|\mathbf{v}_\Omega - \mathbf{v}_{\bar{\Omega}}\|
    \le \tau,
    \label{eq:threshold}
\end{equation}
where $||\cdot||$ denotes the unscaled $L_2$ norm over the attention head dimension ($d_h$), and $\mathbf{v}_\Omega$ and $\mathbf{v}_{\bar{\Omega}}$ are the expected context values of the selected keys and their complement, respectively. We obtain the maximum $\beta_z$ by solving Eq.~\ref{eq:threshold} independently for each localized region and denoising step. This adaptive rule improves identity preservation while limiting image degradation. Detailed derivation of Eq.~\ref{eq:threshold} and maximum $\beta_z$ is in the Appendix~\ref{app:proof_attention_drift}.

\section{Experiments}
\subsection{Experimental setup}
We evaluate FreeID on three IT2I backbones: FLUX.2-dev~\citep{black2025flux2}, FLUX.2-klein~\citep{black2025flux2}, and LongCat-Image-Edit-Turbo~\citep{team2025longcat}.
We conducted our experiments using the CelebA-HQ~\citep{karras2017progressive} dataset and a self-curated dataset sourced from publicly available portrait images on Unsplash~\citep{unsplash}.
We measure InsightFace~\citep{insightface} and AdaFace~\citep{kim2022adaface} for face similarity, 
CLIP-IQA~\citep{wang2023exploring} for image quality, and CLIP-T~\citep{radford2021learning} for text alignment.
Additional details are provided in the Appendix~\ref{supp:implementation}. FreeID adds 15.5\% latency on average with no additional memory (Appendix~\ref{supp:limitations}).

\subsection{Main results}
\label{subsec:mainresults}

\paragraph{Qualitative results.}
\begin{figure*}[t]
  \centering
     \includegraphics[width=0.95\linewidth]{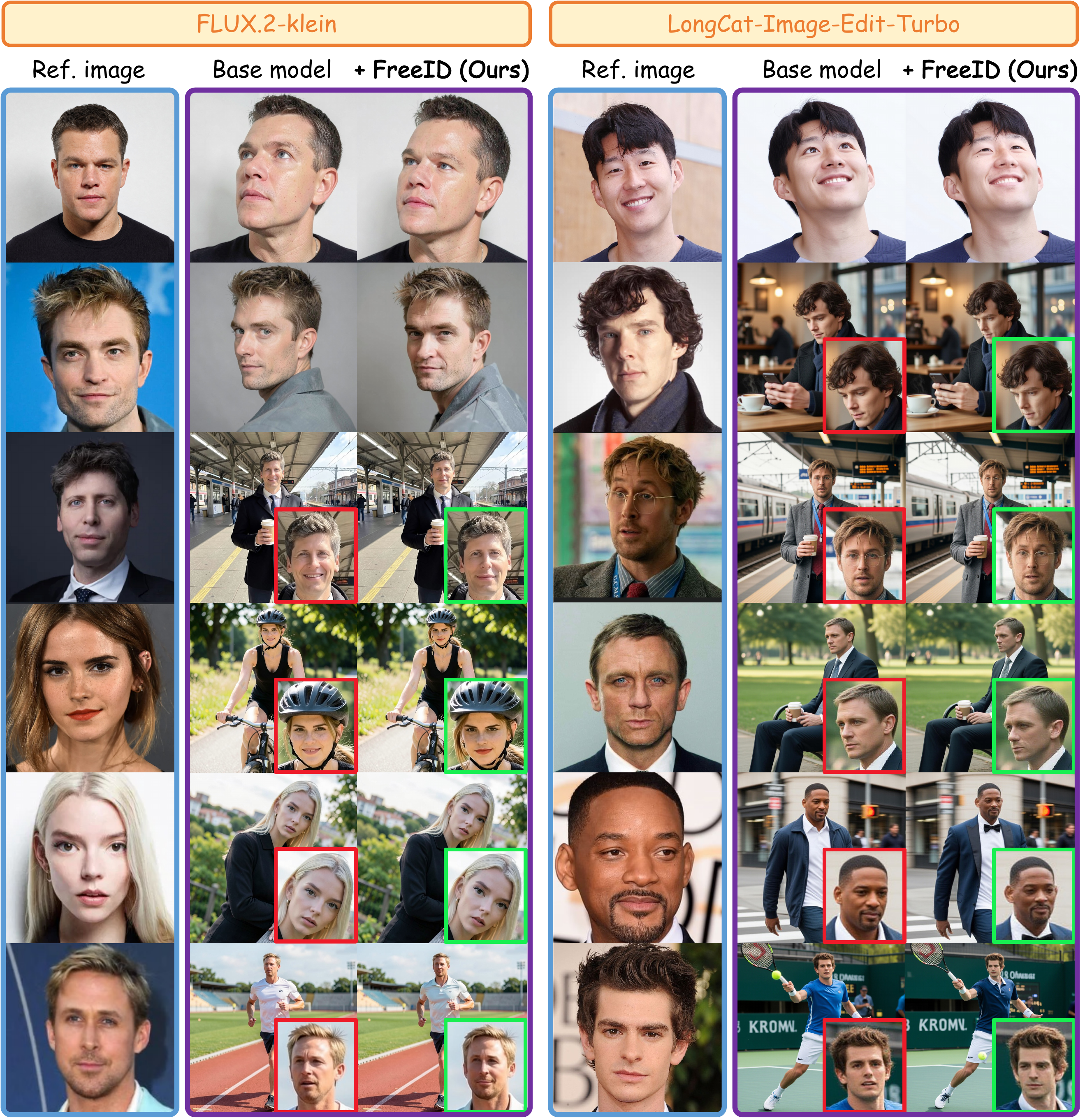}
     \caption{\textbf{Qualitative comparison on IT2I backbones.} FreeID improves identity preservation over the original IT2I models in challenging settings, including viewpoint changes and small face scales.
     }
    \label{fig:qualitative_results}
    \vspace{-0.3cm}
\end{figure*}

Fig.~\ref{fig:qualitative_results} compares the IT2I backbones with their FreeID-enhanced counterparts. Generated faces without FreeID can drift from the reference identity, particularly when the viewpoint differs from the reference image or the face is at a small scale.
FreeID better preserves facial characteristics such as face shape, eye region, nose structure, and other local facial details under limited facial resolution or substantial view transformation. Importantly,
the generated images still preserve the backbone's ability to model lighting, background, and scene layout, while following prompt-specified changes in expression, viewpoint, and context. 

\paragraph{Quantitative results.}
Tab.~\ref{tab:main_results} reports face similarity, image quality, and text-image alignment on Unsplash and CelebA across three IT2I backbones.
FreeID consistently improves InsightFace and AdaFace over the corresponding host models on both datasets, showing that inference-time attention calibration strengthens identity preservation without additional training or model-specific fine-tuning.
Meanwhile, CLIP-T remains nearly unchanged, and CLIP-IQA decreases modestly or even increases, suggesting that text alignment and overall generation quality are largely preserved.

\paragraph{Controlled comparison on the same backbone.} On the same FLUX.2 backbones, FreeID outperforms per-subject fine-tuning (DreamBooth) and training-free token replacement (Personalize Anything): on FLUX.2-dev, InsightFace reaches 0.749 versus 0.588 and 0.322 (Table~\ref{tab:supp_baseline_comparison}), comparable to DreamO (0.758, FLUX.1) without identity-specific training. On an expanded set of 200 Unsplash identities, the improvement persists (+15.8\%, 95\% CI strictly positive) and holds across viewpoint, face scale, reference resolution, and demographic subgroups (Appendix~\ref{supp:robustness}).

\begin{table*}[t!]
  \centering
  \caption{\textbf{Quantitative comparison.} We evaluate the effectiveness of FreeID across three different IT2I models.
  ``+ FreeID'' denotes the application of our method to each host model. We report the 95\% confidence intervals (CI) for the improvements over each host model in Appendix~\ref{app:statistical_significance}, and comparisons with personalization methods under the same backbones in Table~\ref{tab:supp_baseline_comparison}.
  }
  \label{tab:main_results}
  \vspace{2mm}
    \begin{footnotesize}
    \begin{tabular}{lllll}
      \toprule
      \multirow{2}{*}{Model} & \multicolumn{2}{c}{Face similarity} & \multicolumn{1}{c}{Image quality} & \multicolumn{1}{c}{Text alignment} \\
      \cmidrule(lr){2-3} \cmidrule(lr){4-5}
      & InsightFace ($\uparrow$) & AdaFace ($\uparrow$) & CLIP-IQA ($\uparrow$) & CLIP-T ($\uparrow$) \\
      \midrule
      \multicolumn{5}{c}{\textbf{Dataset: Unsplash}} \\
      \midrule
      \rowcolor{gray!20} FLUX.2-klein & 0.478 & 0.446 & 0.655 & 0.236 \\
      + \textbf{FreeID} & \statUp{0.537}{12.3} & \statUp{0.504}{13.0} & \statUp{0.656}{0.2} & \statEqual{0.236}{0.0} \\
      \midrule
      \rowcolor{gray!20} FLUX.2-dev               & 0.709 & 0.670 & 0.652 & 0.234 \\
      + \textbf{FreeID}          & \statUp{0.749}{5.6} & \statUp{0.710}{6.0} & \statDown{0.651}{-0.2} & \statEqual{0.234}{0.0} \\
      \midrule
      \rowcolor{gray!20} LongCat-Image-Edit-Turbo & 0.633 & 0.589 & 0.664 & 0.236 \\
      + \textbf{FreeID}          & \statUp{0.665}{5.1} & \statUp{0.624}{5.9} & \statEqual{0.664}{0.0} & \statEqual{0.236}{0.0} \\
      \midrule
      \multicolumn{5}{c}{\textbf{Dataset: CelebA}} \\
      \midrule
      \rowcolor{gray!20} FLUX.2-klein & 0.417 & 0.401 & 0.670 & 0.231 \\
      + \textbf{FreeID} & \statUp{0.485}{16.3} & \statUp{0.470}{17.2} & \statEqual{0.670}{0.0} & \statDown{0.230}{-0.4} \\
      \midrule
      \rowcolor{gray!20} FLUX.2-dev   & 0.639 & 0.621 & 0.676 & 0.230 \\
      + \textbf{FreeID}          & \statUp{0.678}{6.1} & \statUp{0.663}{6.8} & \statUp{0.677}{0.1} & \statDown{0.229}{-0.4} \\
      \midrule
      \rowcolor{gray!20} LongCat-Image-Edit-Turbo & 0.511 & 0.494 & 0.700 & 0.233 \\
      + \textbf{FreeID}          & \statUp{0.546}{6.8} & \statUp{0.529}{7.1} & \statDown{0.698}{-0.3} & \statDown{0.232}{-0.4} \\
      \bottomrule
    \end{tabular}
    \end{footnotesize}
\end{table*}

\begin{wraptable}{r}{0.4\linewidth}
  \centering
  \vspace{-\intextsep}
  \caption{Preference rates for facial identity preservation.}
  \label{tab:user_study}
  \vspace{-.1cm}
  \begin{small}
  \begin{tabular}{lc}
    \toprule
    \textbf{Model} & \textbf{Pref. (\%)} \\
    \midrule
    \rowcolor{gray!20} FLUX.2-klein & 9.94 \\
    + \textbf{FreeID} & 90.06 \\
    \midrule
    \rowcolor{gray!20} FLUX.2-dev & 18.75 \\
    + \textbf{FreeID} & 81.25 \\
    \midrule
    \rowcolor{gray!20} LongCat & 12.74 \\
    + \textbf{FreeID} & 87.26 \\
    \bottomrule
  \end{tabular}
  \end{small}
  \vspace{-\intextsep}
\end{wraptable}

\paragraph{User study.}
We conduct a user study with 114 participants to evaluate perceived identity preservation across the original IT2I backbones. Participants are shown paired results from an original backbone and its FreeID-enhanced counterpart, selecting the image that better preserves the identity of the reference person. As shown in Tab.~\ref{tab:user_study}, FreeID receives substantially higher preference than the corresponding baseline across all evaluated backbones. This complements the quantitative results, as perceived identity depends on subtle facial cues that face-similarity metrics may fail to fully capture.

\subsection{Ablation studies}
\label{sec:ablation}
\begin{figure}[!t]
    \centering
    \begin{minipage}[t]{0.56\textwidth}
        \vspace{0pt}
        \centering
        \resizebox{\linewidth}{!}{
            \setlength{\tabcolsep}{4pt}
            \begin{normalsize}
            \begin{tabular}{ccc}
                Ref. image & All tokens & \textbf{Face only} \\
                \raisebox{-0.5\height}{\includegraphics[width=2.3cm]{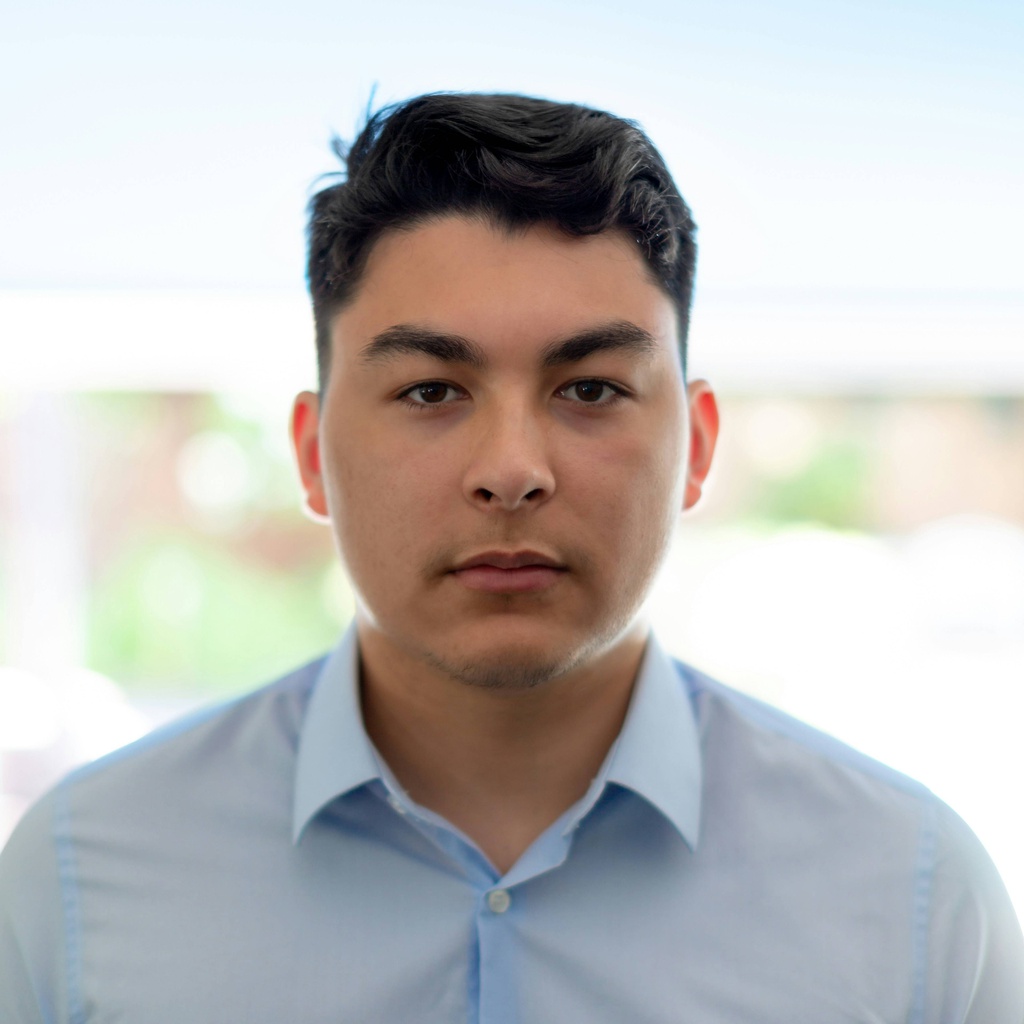}} &
                \raisebox{-0.5\height}{
                    \begin{overpic}[width=2.3cm]{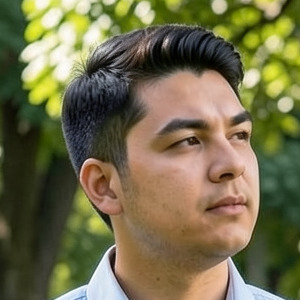}
                        \put(3,85){\color{red}\fontsize{9}{10}\selectfont \textbf{\sffamily 0.54}}
                    \end{overpic}
                } &
                \raisebox{-0.5\height}{
                    \begin{overpic}[width=2.3cm]{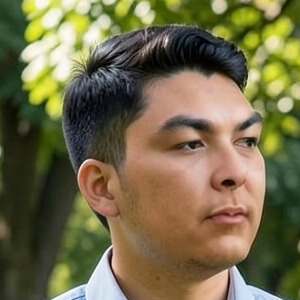}
                        \put(3,85){\contour{black}{\color{red}\fontsize{9}{10}\selectfont \textbf{\sffamily 0.58}}}
                    \end{overpic}
                } \\
                \multicolumn{3}{c}{\parbox{8cm}{\centering \smallskip \small \textit{"A man standing in a park, looking slightly to the side, ..."}}} \\[3ex]
                
                Ref. image & $r=\textbf{0.8}$ & $r=1.0$ \\
                \raisebox{-0.5\height}{\includegraphics[width=2.3cm]{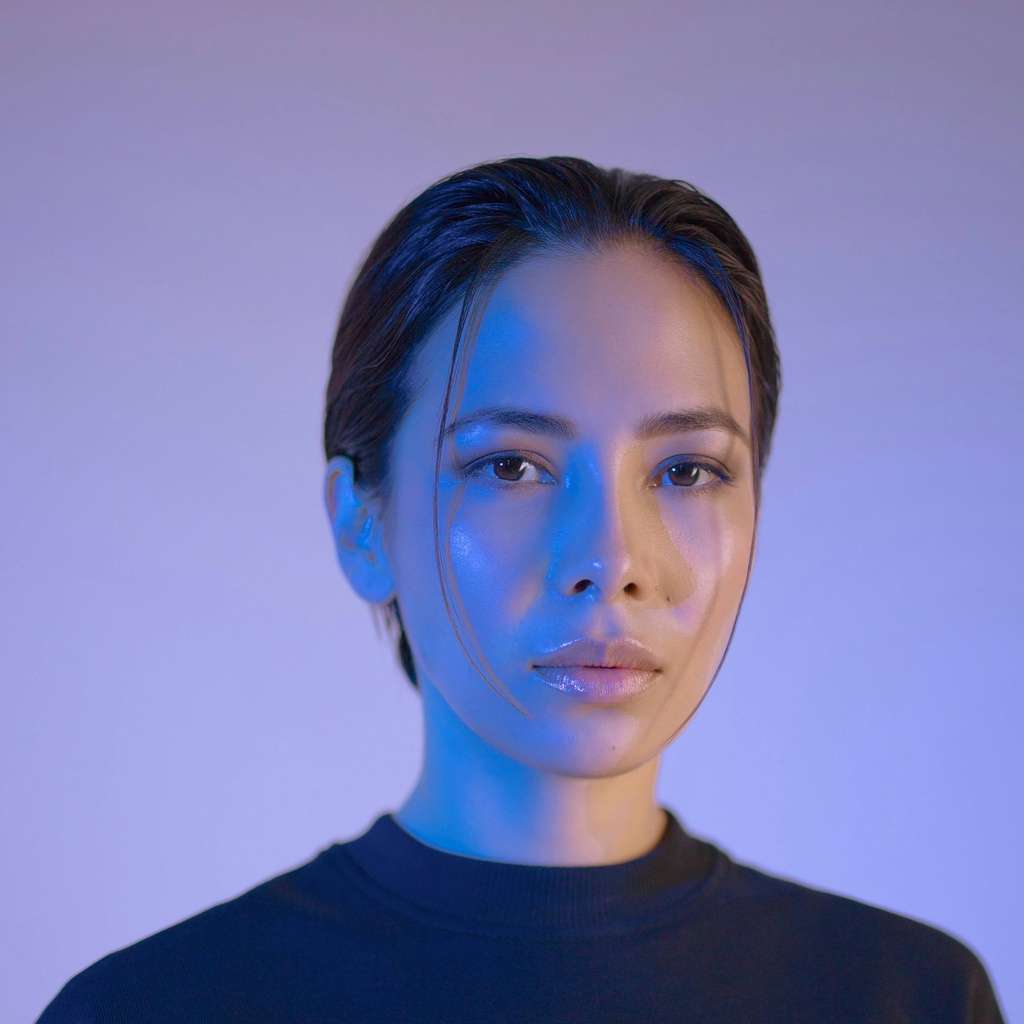}} & 
                \raisebox{-0.5\height}{
                    \begin{overpic}[width=2.3cm]{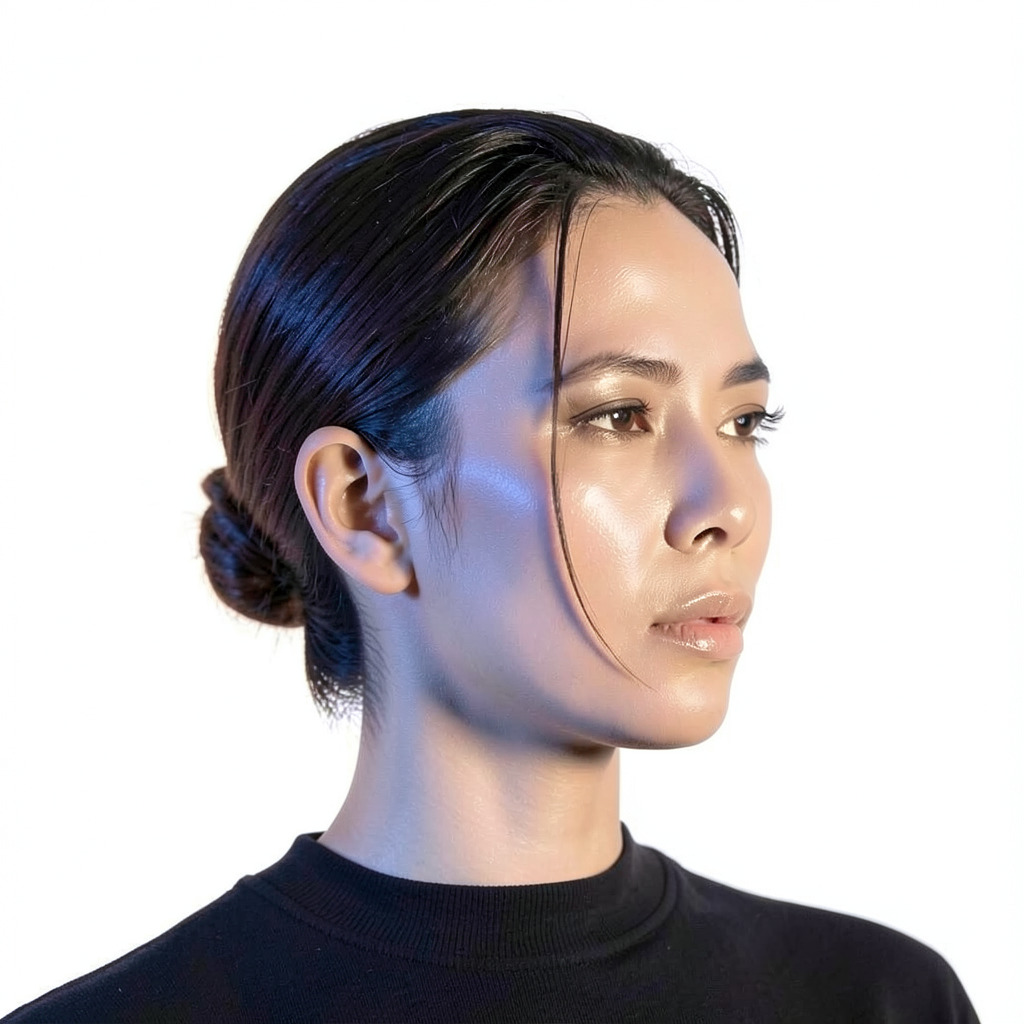}
                        \put(3,85){\contour{black}{\color{red}\fontsize{9}{10}\selectfont \textbf{\sffamily 0.70}}}
                    \end{overpic}
                } &
                \raisebox{-0.5\height}{
                    \begin{overpic}[width=2.3cm]{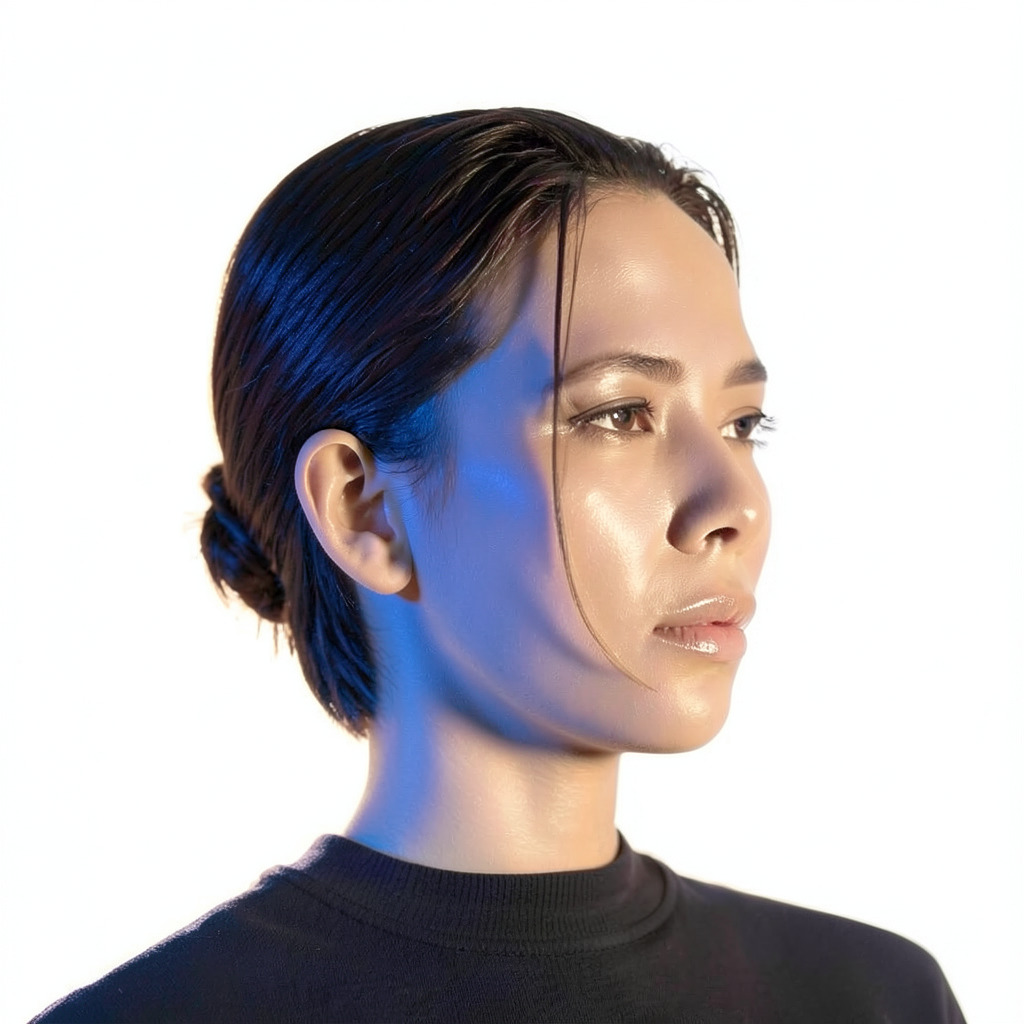}
                        \put(3,85){\color{red}\fontsize{9}{10}\selectfont \textbf{\sffamily 0.47}}
                    \end{overpic}
                } \\
                \multicolumn{3}{c}{\parbox{8cm}{\centering \smallskip \small \textit{"close-up of the same person, head turned to the right, ..."}}} \\[2ex]
            \end{tabular}
            \end{normalsize}
        }
        \vspace{-0.3cm}
        \caption{\textbf{Case studies for attention tokens.} \textbf{(top)} Applying bias to all gen. tokens degrades identity resemblance, whereas targeting only face tokens resolves this. Generated images are cropped for visualization. \textbf{(bottom)} Amplifying all ref. tokens ($r=1.0$) causes color contamination, which is mitigated by thresholding ($r=0.8$). Red numbers represent the InsightFace values.}
        \label{fig:ablation_token}
    \end{minipage}
    \hfill
    \begin{minipage}[t]{0.4\textwidth}
        \vspace{-3pt}
        \centering
        \begin{tikzpicture}
            
            \begin{axis}[
                name=plot1, 
                title={\footnotesize FLUX.2-klein},
                title style={yshift=-1.5ex, font=\scriptsize\bfseries},
                width=0.95\linewidth,
                height=6.5cm,
                ylabel={CLIP-IQA ($\uparrow$)},
                label style={font=\scriptsize},
                yticklabel style={text width=1.5em, align=right},
                tick label style={font=\tiny},
                xmin=0.46, xmax=0.6,
                ymin=0.62, ymax=0.665,
                legend style={at={(0.57,0.03)}, anchor=south west, font=\scriptsize, fill opacity=0.8, text opacity=1, nodes={inner sep=1pt}}, legend cell align=left
            ]
            
            \addlegendimage{only marks, red, mark=*, mark size=1.5pt}
            \addlegendentry{adaptive $\beta$}
            \addlegendimage{only marks, blue, mark=triangle*, mark size=1.5pt}
            \addlegendentry{fixed $\beta$}

            \addplot [smooth, solid, red, thick, restrict expr to domain={\coordindex}{0:2}, forget plot] table [x=x, y=y] {\dataflux};
            \addplot [smooth, solid, red!40, thick, restrict expr to domain={\coordindex}{2:4}, forget plot] table [x=x, y=y] {\dataflux};
            
            \addplot[
                only marks, mark=*, mark size=2pt, red, forget plot,
                visualization depends on=\thisrow{dx} \as \shiftx,
                visualization depends on=\thisrow{dy} \as \shifty,
                nodes near coords={\tiny \pgfplotspointmeta},
                point meta=explicit symbolic,
                every node near coord/.append style={xshift=\shiftx pt, yshift=\shifty pt, anchor=center, inner sep=1pt},
                restrict expr to domain={\coordindex}{0:2}
            ] table [x=x, y=y, meta=tau] {\dataflux};
            
            \addplot[
                only marks, mark=*, mark size=2pt, red!40, forget plot,
                visualization depends on=\thisrow{dx} \as \shiftx,
                visualization depends on=\thisrow{dy} \as \shifty,
                nodes near coords={\tiny \pgfplotspointmeta},
                point meta=explicit symbolic,
                every node near coord/.append style={xshift=\shiftx pt, yshift=\shifty pt, anchor=center, inner sep=1pt},
                restrict expr to domain={\coordindex}{3:4}
            ] table [x=x, y=y, meta=tau] {\dataflux};

            \addplot [smooth, solid, blue, thick, restrict expr to domain={\coordindex}{0:2}, forget plot] table [x=x, y=y] {\datafluxconst};
            \addplot [smooth, solid, blue!40, thick, restrict expr to domain={\coordindex}{2:5}, forget plot] table [x=x, y=y] {\datafluxconst};
            
            \addplot[
                only marks, mark=triangle*, mark size=2pt, blue, forget plot,
                visualization depends on=\thisrow{dx} \as \shiftx,
                visualization depends on=\thisrow{dy} \as \shifty,
                nodes near coords={\tiny \pgfplotspointmeta},
                point meta=explicit symbolic,
                every node near coord/.append style={xshift=\shiftx pt, yshift=\shifty pt, anchor=center, inner sep=1pt},
                restrict expr to domain={\coordindex}{0:2}
            ] table [x=x, y=y, meta=tau] {\datafluxconst};
            
            \addplot[
                only marks, mark=triangle*, mark size=2pt, blue!40, forget plot,
                visualization depends on=\thisrow{dx} \as \shiftx,
                visualization depends on=\thisrow{dy} \as \shifty,
                nodes near coords={\tiny \pgfplotspointmeta},
                point meta=explicit symbolic,
                every node near coord/.append style={xshift=\shiftx pt, yshift=\shifty pt, anchor=center, inner sep=1pt},
                restrict expr to domain={\coordindex}{3:5}
            ] table [x=x, y=y, meta=tau] {\datafluxconst};

            \node[align=left, anchor=north west, font=\sffamily\scriptsize] at (rel axis cs:0.63, 0.98) {We seek\\top \& right};
            \end{axis}

        \end{tikzpicture}
        \vspace{-0.03cm}
        \caption{\textbf{Effect of adaptive bias}. By limiting attention output perturbation $\tau$, adaptive bias \textcolor{red}{(red)} achieves a better Pareto front—improving face similarity with less quality drop compared to fixed bias $\beta$ \textcolor{blue}{(blue)}. However, excessively large bias degrades face similarity and image quality in both settings.}
        \label{fig:ablation_bias}
    \end{minipage}
    \vspace{-0.3cm}
\end{figure}

\paragraph{Which generation tokens should be biased?}
As shown in Fig.~\ref{fig:ablation_token} (top), applying the attention bias to all generation tokens degrades identity preservation.
This setting allows identity-oriented reference guidance to affect non-face regions, which reduces the spatial locality of the intervention and can distort local appearance.
Unlike region-agnostic reference-attention enhancement~\citep{shin2025large}, restricting the bias to face-aligned generation tokens concentrates calibration where identity is needed, leaving non-face regions to the generative prior.

\paragraph{How many reference tokens should be amplified?}
We selectively amplify top-ranked reference tokens up to a cumulative attention mass $r$. Fig.~\ref{fig:ablation_token} (bottom) compares our cumulative thresholding strategy with full reference-token amplification.
When all reference tokens are amplified ($r=1.0$), the selected generation tokens increase their dependence not only on identity-critical facial tokens but also on low-relevance long-tail reference tokens, such as background, hair, clothing, and color-related regions.
This can introduce artifacts such as face color contamination.
By setting the threshold, we discard these noisy tokens and concentrate attention bias solely on identity-critical features, preserving both identity fidelity and image quality.

\paragraph{Effect of adaptive bias value.}
Fig.~\ref{fig:ablation_bias} shows the trade-off between face similarity and overall image quality according to the upper bound $\tau$. While increasing $\tau$ initially boosts identity preservation with negligible cost to image quality, an excessively high $\tau$ over-perturbs the latent space, ultimately degrading both metrics.
A first-order approximation of the cumulative perturbation across blocks and steps motivates $\tau \approx 1.5 / (N_{\text{blocks}} N_{\text{steps}})$, which closely follows the empirically selected $\tau$ for all three backbones (Appendix~\ref{subsec:caldriftbound}, Table~\ref{tab:tau_calibration}) and serves as a starting point for new architectures. Editability is also largely preserved at the default $\tau$: the VLM-judged edit success rate remains comparable (95.3\% with FreeID vs. 95.5\% without), while noticeable degradation in expression controllability occurs only at larger $\tau$ values (Appendix~\ref{supp:editability}).


\pgfplotstableread{
    tau x y dx dy
    $\tau$=0 0.478 0.655 4 6
    $\tau$=0.02 0.537 0.656 0 6
    $\tau$=0.05 0.558 0.653 4 -5
    $\tau$=0.1 0.536 0.65 0 -5
}\dataflux

\pgfplotstableread{
    tau x y dx dy
    $\tau$=0 0.633 0.664 2 4
    $\tau$=0.01 0.665 0.664 0 5
    $\tau$=0.02 0.669 0.662 8 0
    $\tau$=0.05 0.662 0.659 -2 5
}\datalongcat

\pgfplotstableread{
    tau x y dx dy
    $\beta$=0 0.478 0.655 -4 -6
    $\beta$=1 0.516 0.648 -1 -6
    $\beta$=2 0.549 0.644 -7 -4
    $\beta$=3 0.548 0.639 -9 -1
    $\beta$=4 0.513 0.627 -3 6
}\datafluxconst

\pgfplotstableread{
    tau x y dx dy
    $\beta$=0 0.633 0.664 -3 -5
    $\beta$=0.5 0.666 0.666 0 -5
    $\beta$=1 0.682 0.665 0 5
    $\beta$=2 0.692 0.663 1 5
    $\beta$=3 0.678 0.656 -1 4
}\datalongcatconst

\begin{wraptable}{r}{0.43\textwidth}
  \centering
  \vspace{-0.5cm}
  \caption{\textbf{Generalization across diverse generation tasks.} We evaluate the versatility of FreeID by applying it as a purely inference-time strategy to both T2I-based personalization/customization frameworks and I2V models. 
  }
  \vspace{-0.1cm}
  \label{tab:generalization_t2ipersonalization_results}
  \begin{footnotesize}
  \resizebox{\linewidth}{!}{
  \begin{tabular}{clcc}
    \toprule
    \multicolumn{2}{c}{Model} & InsightFace ($\uparrow$) & AdaFace ($\uparrow$) \\
    \midrule
    \multirow{4}{*}{\rotatebox{90}{T2I}} & \cellcolor{gray!20} PuLID & \cellcolor{gray!20} 0.721 & \cellcolor{gray!20} 0.677 \\
    & + \textbf{FreeID} & \textbf{0.735} & \textbf{0.685} \\
    & \cellcolor{gray!20} DreamO & \cellcolor{gray!20} 0.758 & \cellcolor{gray!20} 0.736 \\
    & + \textbf{FreeID} & \textbf{0.804} & \textbf{0.786} \\
    \midrule
    \multirow{4}{*}{\rotatebox{90}{I2V}} & \cellcolor{gray!20} Wan2.2 & \cellcolor{gray!20} 0.752 & \cellcolor{gray!20} 0.723 \\
    & + \textbf{FreeID} & \textbf{0.780} & \textbf{0.755} \\
    & \cellcolor{gray!20} Hunyuan-I2V & \cellcolor{gray!20} 0.786 & \cellcolor{gray!20} 0.768 \\
    & + \textbf{FreeID} & \textbf{0.839} & \textbf{0.826} \\
    \bottomrule
  \end{tabular}
  }
  \end{footnotesize}
  \vspace{-1em}
\end{wraptable}

\subsection{Generalization}
\label{sec:Generalization}

\paragraph{Compatibility with existing T2I-based personalization methods.}
We evaluate FreeID on PuLID~\citep{guo2024pulid} and DreamO~\citep{mou2025dreamo}, strong image personalization/customization methods with dedicated identity-conditioning mechanisms.
As shown in Tab.~\ref{tab:generalization_t2ipersonalization_results}, FreeID improves both, reaching 0.804 with DreamO, showing that it complements rather than competes with learned identity modules.

\paragraph{Extension to image-to-video generation.}
We also apply FreeID to image-to-video (I2V) models~\citep{wan2025wanopenadvancedlargescale, kong2024hunyuanvideo}, where identity preservation is evaluated across generated frames from a reference image and text instruction.
FreeID calibrates reference-attention links during inference while keeping the video model weights fixed.

\section{Conclusion}

We introduced FreeID, a training-free framework for improving identity preservation in image-conditioned text-to-image models. We showed that generation tokens exhibit fine-grained semantic alignment with reference regions, but their attention is not sufficiently concentrated on identity-critical facial features, especially under challenging viewpoint changes or small-face generation. FreeID closes this gap by matching facial keypoints to face-aligned generation tokens and selectively strengthening their connections to identity-relevant reference tokens, with the bias magnitude bounded by the induced attention-output drift.
Experiments across multiple IT2I backbones show consistent gains in identity similarity, which carry over to learned personalization and I2V pipelines.


\section*{Acknowledgement}
This work was supported in part by Institute of Information \& communications Technology Planning \& Evaluation (IITP) grants funded by the Korea government(MSIT) [No.RS-2021-II211343, Artificial Intelligence Graduate School Program (Seoul National University) / No.RS-2025-02314125, Effective Human-Machine Teaming With Multimodal Hazy Oracle Models], the National Research Foundation of Korea(NRF) grant funded by the Korea government(MSIT) (No. RS-2025-02263628), the BK21 FOUR program of the Education and Research Program for Future ICT Pioneers, Seoul National University and Samsung Electronics MX Division. 

\subsection*{AI use statement}

In this work, we used generative AI tools to assist with parts of mathematical proof writing, method implementation, and translation. We have not used generative AI tools for other applicable tasks requiring disclosure, and the remaining required-disclosure tasks are not applicable to this work. Additionally, we used generative AI tools to summarize and analyze existing literature. We have reviewed all AI-assisted work: mathematical derivations were manually verified by the authors, AI-assisted code was tested for correctness, translations were reviewed against the original text, and literature summaries were cross-checked with the original sources. We take responsibility for the final content of this work, including text, claims, and artifacts produced with the aid of generative AI.




\subsection*{Ethics statement}

Our work focuses on identity-preserving image generation, which may raise concerns
regarding privacy and potential misuse of generated content. We use publicly
available datasets and images solely for research and evaluation purposes.
Our user study was conducted with informed participation and collected only
responses necessary for evaluating perceived identity preservation. We encourage
responsible use of the proposed method and do not intend it for deceptive or
harmful applications.



\subsection*{Reproducibility statement}
We provide detailed derivations of our method in Appendix~\ref{app:proof_attention_drift} and implementation
details, model configurations, and hyperparameters in Appendix~\ref{supp:implementation}.
The evaluation protocol, metrics, and prompts used in our experiments are also
documented in the appendix. These details are provided to facilitate
reproduction of the reported results.





\appendix
\renewcommand{\thetable}{A\arabic{table}}
\renewcommand{\thefigure}{A\arabic{figure}}
\renewcommand{\theequation}{A\arabic{equation}}
\setcounter{table}{0}
\setcounter{figure}{0}
\setcounter{equation}{0}

\newpage

\section*{Appendix}
\section{Proofs}
\label{app:proof_attention_drift}

\paragraph{Derivation of Eq.~\ref{eq:threshold}.}
We derive Eq.~\ref{eq:threshold} for a fixed denoising step, layer, head, and generation token $z$; these indices are omitted for clarity. Let $s_j$ be the pre-softmax attention logit from query $z$ to key $j$, and let $\mathbf{v}_j$ be the corresponding value vector. Let $\Omega_z$ denote the selected key positions activated by $\widetilde{\mathbf{M}}_{\text{bias}}$, and let $\bar{\Omega}_z$ be its complement.

The baseline attention weight is
\begin{equation}
a_j^{(0)}
=
\frac{\exp(s_j)}
{\sum_k \exp(s_k)}.
\end{equation}
We define the baseline probability mass assigned to the selected positions as
\begin{equation}
p_\Omega^{(0)}(z)
=
\sum_{j\in\Omega_z} a_j^{(0)}.
\end{equation}
When a non-negative bias $\beta_z$ is added uniformly to all selected logits, the new attention weight becomes
\begin{equation}
a_j^{(\beta_z)}
=
\frac{\exp(s_j+\beta_z\mathbf{1}[j\in\Omega_z])}
{\sum_k \exp(s_k+\beta_z\mathbf{1}[k\in\Omega_z])}.
\end{equation}
Therefore, the updated probability mass on $\Omega_z$ is
\begin{equation}
p_\Omega^{(\beta_z)}(z)
=
\sum_{j\in\Omega_z} a_j^{(\beta_z)}
=
\frac{e^{\beta_z}p_\Omega^{(0)}(z)}
{e^{\beta_z}p_\Omega^{(0)}(z)+(1-p_\Omega^{(0)}(z))}.
\end{equation}

Next, define the expected context values of the selected keys and their complement as
\begin{equation}
\mathbf{v}_\Omega
=
\frac{1}{p_\Omega^{(0)}(z)}
\sum_{j\in\Omega_z} a_j^{(0)}\mathbf{v}_j,
\qquad
\mathbf{v}_{\bar{\Omega}}
=
\frac{1}{1-p_\Omega^{(0)}(z)}
\sum_{j\notin\Omega_z} a_j^{(0)}\mathbf{v}_j.
\end{equation}
Since the same bias $\beta_z$ is added to every logit in $\Omega_z$, the relative attention distribution within $\Omega_z$ is unchanged. The same holds for its complement. Thus, the attention outputs before and after bias injection can be written as
\begin{equation}
\mathbf{o}_z^{(0)}
=
p_\Omega^{(0)}(z)\mathbf{v}_\Omega
+
(1-p_\Omega^{(0)}(z))\mathbf{v}_{\bar{\Omega}},
\end{equation}
and
\begin{equation}
\mathbf{o}_z^{(\beta_z)}
=
p_\Omega^{(\beta_z)}(z)\mathbf{v}_\Omega
+
(1-p_\Omega^{(\beta_z)}(z))\mathbf{v}_{\bar{\Omega}}.
\end{equation}
Subtracting the two outputs gives
\begin{equation}
\Delta\mathbf{o}_z
=
\mathbf{o}_z^{(\beta_z)}-\mathbf{o}_z^{(0)}
=
\Delta p_z
\left(
\mathbf{v}_\Omega-\mathbf{v}_{\bar{\Omega}}
\right),
\end{equation}
where $\Delta p_z=p_\Omega^{(\beta_z)}(z)-p_\Omega^{(0)}(z)$. Since $\beta_z\ge 0$, we have $\Delta p_z\ge 0$, and therefore
\begin{equation}
\|\Delta\mathbf{o}_z\|
=
\Delta p_z
\cdot
\|\mathbf{v}_\Omega-\mathbf{v}_{\bar{\Omega}}\|.
\end{equation}
By constraining this perturbation to be no larger than $\tau$, we obtain
\begin{equation}
\|\Delta\mathbf{o}_z\|
=
\Delta p_z
\cdot
\|\mathbf{v}_\Omega-\mathbf{v}_{\bar{\Omega}}\|
\le
\tau,
\end{equation}
which proves Eq.~\ref{eq:threshold}.
\hfill$\square$

\paragraph{Closed-form bias limit.}
Let $D_z=\|\mathbf{v}_\Omega-\mathbf{v}_{\bar{\Omega}}\|$. The drift constraint requires $\Delta p_z \le \tau/D_z$. For numerical stability, we use a small $\epsilon>0$, set $p=\operatorname{clip}(p_\Omega^{(0)}(z),\epsilon,1-\epsilon)$, and choose
\begin{equation}
\delta_z
=
\min\left(
\frac{\tau}{D_z+\epsilon},
1-p-\epsilon
\right).
\end{equation}
Setting $p_\Omega^{(\beta_z)}(z)=p+\delta_z$ and solving for $\beta_z$ yields
\begin{equation}
\beta_{\max,z}
=
\log
\frac{(p+\delta_z)(1-p)}
{p(1-p-\delta_z)}.
\end{equation}
In practice, we use this value independently for each localized region and denoising step.

\section{Implementation details}
\label{supp:implementation}
 
\subsection{Model setup}
 
\paragraph{FLUX.2-dev.}
FLUX.2-dev~\citep{black2025flux2} is a 32-billion-parameter flow matching Diffusion Transformer (DiT) model, capable of both text-to-image generation and image editing from single or multiple reference images. Its internal architecture employs DoubleStreamBlock and SingleStreamBlock structures to process visual and textual tokens jointly, and it replaces the traditional CLIP/T5 text encoder combination with a high-parameter LLM for superior prompt comprehension and spatial reasoning. We used \texttt{FLUX.2-dev-bnb-4bit}, where the text encoder and DiT were quantized to 4-bit. We ran inference in 28 steps.

\paragraph{FLUX.2-klein.}
FLUX.2-klein~\citep{black2025flux2} is a step-distilled version of FLUX.2. It unifies text-to-image generation, single-reference image editing, and multi-reference composition in a single architecture, delivering state-of-the-art quality with fast inference. It comes in 4B and 9B parameter variants, and we used \texttt{FLUX.2-klein-4B}. We ran inference in 4 steps.

\paragraph{LongCat-Image-Edit-Turbo.}
LongCat-Image-Edit-Turbo~\citep{team2025longcat} is an image editing model built on top of a DiT-based architecture. It supports a wide range of editing tasks including global editing, local editing, text modification, and reference-guided editing. The Turbo variant is a distilled version of the base LongCat-Image-Edit model, achieving approximately 10× speedup. The model architecture is divided into MM-DiT and Single-DiT blocks, and our method is applied to the Single-DiT blocks. We ran inference in 8 steps.
 
\subsection{FreeID setup}
\label{supp:freeid_setup}
\paragraph{Keypoint detection.}
We use \texttt{face\_recognition} Python library to detect facial keypoint.
Specifically, we detect $K=4$ semantic facial keypoints: left eye, right eye, nose, and mouth. These keypoints are selected based on cognitive research on face recognition~\citep{valentine1991unified}, which emphasizes the importance of internal facial features for identity perception.

\paragraph{Attention masking.}
For computational efficiency, we extract the facial keypoint mask $M_{\text{bias}}$ solely from a single intermediate layer and share it across all layers. Specifically, we use the middle block: Block 10 for FLUX.2-klein and LongCat-Image-Edit-Turbo (out of 20 blocks), and Block 24 for FLUX.2-dev (out of 48 blocks).
 
\paragraph{Cumulative attention mass.}
For all main experiments, cumulative attention mass threshold is set to $r = 0.8$.



\subsection{Calibration of the Drift Bound}
\label{subsec:caldriftbound}

The parameter $\tau$ specifies the maximum attention output drift permitted by each intervention. For a fixed value of $\tau$, Eq.~(\ref{eq:threshold}) defines the constraint
\[
    \lVert \Delta o_z \rVert \leq \tau,
\]
and Eqs.~(A11) and (A12) give the corresponding maximum admissible bias $\beta_{\max,z}$ in closed form. Thus, the derivation determines the bias magnitude for a prescribed drift bound, while the choice of $\tau$ controls the overall strength of the intervention.

An architecture aware initial value can be obtained from the number of times the intervention is applied during generation. Let $N_{\mathrm{blocks}}$ and $N_{\mathrm{steps}}$ denote the number of transformer blocks and inference steps, respectively. Under a first order additive approximation, the cumulative perturbation scale is proportional to
\[
    \sum_{t=1}^{N_{\mathrm{steps}}}
    \sum_{b=1}^{N_{\mathrm{blocks}}}
    \lVert \Delta o_{b,t} \rVert
    \leq
    N_{\mathrm{blocks}}N_{\mathrm{steps}}\tau.
\]
Maintaining a comparable cumulative perturbation budget across architectures therefore gives the inverse scaling rule
\begin{equation}
    \tau \approx
    \frac{1.5}
    {N_{\mathrm{blocks}}N_{\mathrm{steps}}}.
    \label{eq:tau_scaling}
\end{equation}

Table~\ref{tab:tau_calibration} compares this estimate with the values selected empirically for the three evaluated backbones. The estimates closely follow the selected values despite substantial differences in model depth and sampling length.

\begin{table}[t]
    \centering
    \small
    \caption{Empirically selected drift bounds and estimates obtained from Eq.~(\ref{eq:tau_scaling}).}
    \label{tab:tau_calibration}
    \begin{tabular}{lccccc}
        \toprule
        Model &
        $N_{\mathrm{blocks}}$ &
        $N_{\mathrm{steps}}$ &
        $N_{\mathrm{blocks}}N_{\mathrm{steps}}$ &
        Selected $\tau$ &
        Estimated $\tau$ \\
        \midrule
        FLUX.2-klein
        & 20 & 4  & 80
        & $2.0 \times 10^{-2}$
        & $1.88 \times 10^{-2}$ \\
        LongCat-Image-Edit-Turbo
        & 20 & 8  & 160
        & $1.0 \times 10^{-2}$
        & $9.38 \times 10^{-3}$ \\
        FLUX.2-dev
        & 48 & 28 & 1344
        & $1.0 \times 10^{-3}$
        & $1.12 \times 10^{-3}$ \\
        \bottomrule
    \end{tabular}%
\end{table}

The additive approximation provides an initialization rule rather than a bound on the final generated sample. Individual perturbations propagate through nonlinear transformer blocks and denoising dynamics, and their effects need not accumulate uniformly. Eq.~\ref{eq:tau_scaling} is therefore used as an architecture aware starting point, after which $\tau$ may be adjusted for the desired balance between identity preservation and image quality.

\subsection{Evaluation protocol}
\label{supp:datasets}
We evaluate on two datasets, a self-curated Unsplash dataset and CelebA-HQ, each consisting of 25 reference identities. Using 10 prompts per identity, we generate 250 images for each dataset and configuration, and report metrics averaged over the full evaluation set. All images are generated at a resolution of $1024 \times 1024$ on a single NVIDIA A100 80GB GPU. Table~\ref{tab:supp_eval_encoder_prompts} shows the list of prompts. The prompts cover four types of edits that commonly challenge identity preservation, and the same prompts are used for every identity, model, and method. The view-angle and framing prompts target cross-view generation and small faces, the two settings this paper focuses on, and the expression and action prompts check that the model still follows edits beyond the reference.

\begin{table}[!t]
\centering
{\small
\begin{tabular}{p{\dimexpr 0.05\linewidth} p{\dimexpr 0.6\linewidth}}
\hline
\multicolumn{2}{l}{\textbf{Prompts}}                                                                                      \\ \hline
\multicolumn{2}{l}{\textit{Expression}} \\
1  & A photo of the same person laughing with joy.
 \\
2  & A photo of the same person with a serious expression. \\
\multicolumn{2}{l}{\textit{Action}} \\
3  & A photo of the same person talking on a phone, outdoor. \\
4  &A photo of the same person drinking coffee in a cafe. \\
5  & A photo of the same person kicking a soccer ball on a green field. \\
\multicolumn{2}{l}{\textit{View Angle}} \\
6  & A portrait photo of the same person, side profile view.\\
7  & A portrait photo of the same person, three-quarter view. \\
8  & A portrait photo of the same person, bird's-eye view looking down. \\
\multicolumn{2}{l}{\textit{Framing}} \\
9  & A full body photo of the same person standing on a street. \\
10 & A full body photo of the same person sitting on a park bench. \\
\hline
\end{tabular}
}
\caption{Prompts used in evaluation of image synthesis.}
\label{tab:supp_eval_encoder_prompts}
\end{table}

\subsection{Evaluation metrics}
 
\paragraph{InsightFace.}
InsightFace~\citep{insightface} is an open-source face analysis toolkit that provides face detection, alignment, and recognition. It extracts face embeddings using a deep neural network. Face similarity is then computed as the cosine similarity between two such embedding vectors, where faces with similar identity will have embeddings that are closer together in the embedding space. In the context of this paper, InsightFace cosine similarity is computed between the reference image and each generated image to quantify how well the subject's identity has been preserved.

\paragraph{AdaFace.}
AdaFace~\citep{kim2022adaface} utilizes loss function that assigns different levels of importance to training samples based on their image quality, approximating quality via feature norms to form an adaptive margin. This makes AdaFace particularly robust on low-quality images such as those captured under poor lighting or at low resolution. Like InsightFace, it is used here as a face embedding model, and identity preservation is measured as the cosine similarity between reference and generated face embeddings.
 

\paragraph{CLIP-IQA.}
CLIP-IQA~\citep{wang2023exploring} utilizes the pre-trained CLIP model to evaluate image quality and abstract perceptions without requiring task-specific fine-tuning. By adopting an antonym prompt pairing strategy (e.g., "Good photo" vs. "Bad photo") and discarding positional embeddings for input flexibility, it measures the semantic alignment between images and text prompts. This approach effectively captures both technical attributes, such as sharpness, and high-level aesthetic tones. Demonstrating a strong correlation with human judgment, we implement CLIP-IQA via PyIQA~\footnote{\label{pyiqa}\url{https://github.com/chaofengc/IQA-PyTorch}} using its default configurations.
 
\paragraph{CLIP-T.}
CLIP-T (CLIP Text similarity)~\citep{radford2021learning} measures the semantic alignment between a generated image and its conditioning text prompt. It embeds both the image and the text into CLIP's shared multimodal embedding space and computes their cosine similarity. It serves as a lightweight proxy for text-image consistency, ensuring that identity-focused attention bias does not cause the model to ignore the prompt during generation.

\subsection{Statistical significance}
\label{app:statistical_significance}
Table~\ref{tab:CI_main} summarizes the mean paired differences and their 95\% confidence intervals for the results in Table~\ref{tab:main_results}.

\begin{table*}[h]
  \centering
  \caption{Paired differences and the corresponding 95\% confidence intervals of Table~\ref{tab:main_results}.}
  \label{tab:CI_main}
  \vspace{2mm}
  \begin{small}
  \begin{tabular}{lcccc}
    \toprule
    \multirow{2}{*}{Model} & \multicolumn{2}{c}{Face Similarity ($\Delta$)} & \multicolumn{1}{c}{Image Quality} & \multicolumn{1}{c}{Text Alignment ($\Delta$)} \\
    \cmidrule(lr){2-3} \cmidrule(lr){4-5}
    & InsightFace ($\uparrow$) & AdaFace ($\uparrow$) & CLIP-IQA ($\uparrow$) & CLIP-T ($\uparrow$) \\
    \midrule
    \multicolumn{5}{c}{\textbf{Dataset: Unsplash}} \\
    \midrule
    \textbf{FLUX.2-klein + FreeID} & \tightcell{0.059}{0.0041} & \tightcell{0.058}{0.0042} & \tightcell{0.00043}{0.0015} & \tightcell{-0.00016}{0.00061} \\
    \midrule
    \textbf{FLUX.2-dev + FreeID} & \tightcell{0.040}{0.0045} & \tightcell{0.040}{0.0050} & \tightcell{-0.00073}{0.0012} & \tightcell{-0.00036}{0.00040} \\
    \midrule
    \textbf{LongCat-Turbo + FreeID} & \tightcell{0.032}{0.0031} & \tightcell{0.035}{0.0033} & \tightcell{-0.00018}{0.0011} & \tightcell{-0.00039}{0.00034} \\
    \midrule
    \multicolumn{5}{c}{\textbf{Dataset: CelebA-HQ}} \\
    \midrule
    \textbf{FLUX.2-klein + FreeID} & \tightcell{0.068}{0.0091} & \tightcell{0.069}{0.0095} & \tightcell{0.0011}{0.0018} & \tightcell{-0.00071}{0.00088} \\
    \midrule
    \textbf{FLUX.2-dev + FreeID} & \tightcell{0.039}{0.0068} & \tightcell{0.042}{0.0081} & \tightcell{0.00015}{0.0014} & \tightcell{-0.0012}{0.00062} \\
    \midrule
    \textbf{LongCat-Turbo + FreeID} & \tightcell{0.035}{0.0068} & \tightcell{0.035}{0.0063} & \tightcell{-0.0017}{0.0011} & \tightcell{-0.00033}{0.00051} \\
    \bottomrule
  \end{tabular}
  \end{small}
\end{table*}

\subsection{Settings for generalization experiments}
\label{supp:settings_generalization}

\paragraph{Evaluation.}

For existing text-to-image personalization and customization methods, we evaluate FreeID on PuLID~\citep{guo2024pulid} and DreamO~\citep{mou2025dreamo}.
The evaluation uses the same reference identities and prompt set described in Sec.~\ref{supp:datasets}.
These methods already inject reference identity through model-specific learned conditioning mechanisms, providing strong baselines for testing complementary identity gains.
For fair comparison, the original model weights, reference images, prompts, denoising settings, and random seeds are kept fixed between each baseline and its FreeID-enhanced variant.
The results show that FreeID improves face-similarity metrics on both methods, indicating that our identity-focused intervention can extend beyond native IT2I models without additional training or fine-tuning.


For Image-to-Video (I2V) evaluation, we utilize the prompts listed in Tab.~\ref{tab:supp_eval_i2v_prompts}, specifically focusing on demanding scenarios where identity preservation is inherently challenging. These cases include significant variations in facial expressions and viewing angles.

\begin{table}[t]
\centering
{\footnotesize
\begin{tabular}{p{\dimexpr 0.05\linewidth} p{\dimexpr 0.85\linewidth}}
\hline
\multicolumn{2}{l}{\textbf{Prompts used in I2V model evaluation}}                                                                                      \\ \hline
\multicolumn{2}{l}{\textit{Expression}} \\
1  & A video of the same person squinting their eyes hard and furrowing their brow against a bright light. \\
2  & A video of the same person puffing out their cheeks and blowing air out slowly. \\
\multicolumn{2}{l}{\textit{Action}} \\
3  & A video of the same person quickly turning their head to look back over their shoulder. \\
4  & A video of the same person brushing their hair upward, temporarily covering their forehead and eyes with their hand. \\
5  & A video of the same person sliding a pair of large sunglasses down over their face. \\
\multicolumn{2}{l}{\textit{View Angle}} \\
6  & A portrait video of the same person as the camera quickly pans from a direct side profile to a front view. \\
7  & A portrait video of the same person raising their chin to look directly up at the camera from a low angle. \\
8  & A video of the same person looking down at their phone, captured from a steep high angle. \\
\multicolumn{2}{l}{\textit{Framing}} \\
9  & A full body video of the same person doing a single, continuous spin in place. \\
10 & A full body video of the same person walking closely past a thick street pillar that momentarily obscures their body and face. \\
\hline
\end{tabular}
}
\caption{Prompts used in evaluation of I2V models with FreeID. The prompts are organized into four categories to assess identity preservation across diverse generation scenarios: expression changes, action sequences, viewpoint variations, and framing/composition changes. Each prompt uses the phrase ``the same person'' to emphasize identity preservation.}
\label{tab:supp_eval_i2v_prompts}
\end{table}

\section{Additional qualitative results}
\label{supp:quali}
\begin{figure*}[!t]
  \centering
  \includegraphics[width=0.85\linewidth]{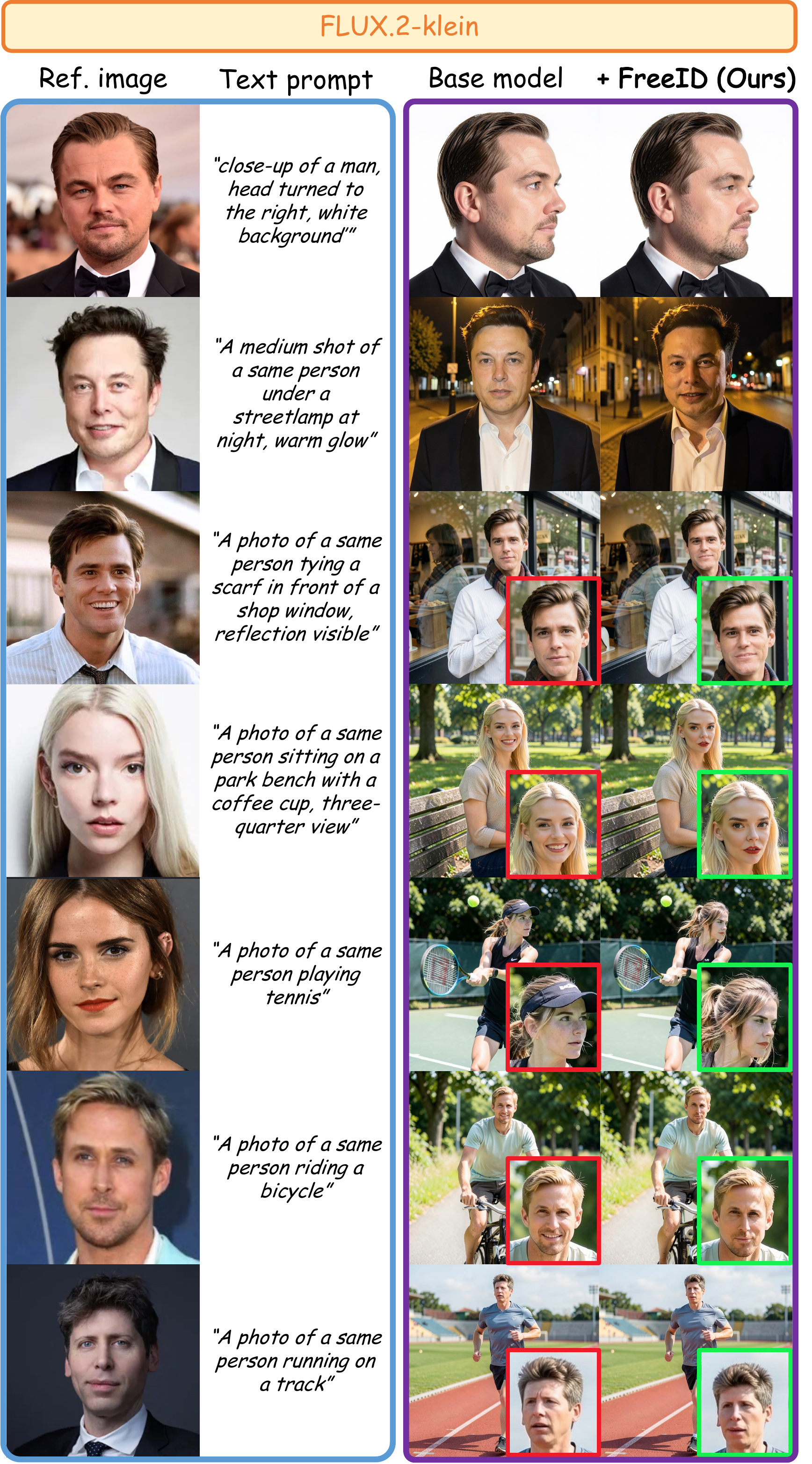}
  \caption{\textbf{Qualitative comparisons on FLUX.2-klein.}}
  \label{fig:supple_quali_klein_1}
\end{figure*}

\begin{figure*}[!t]
  \centering
  \includegraphics[width=0.85\linewidth]{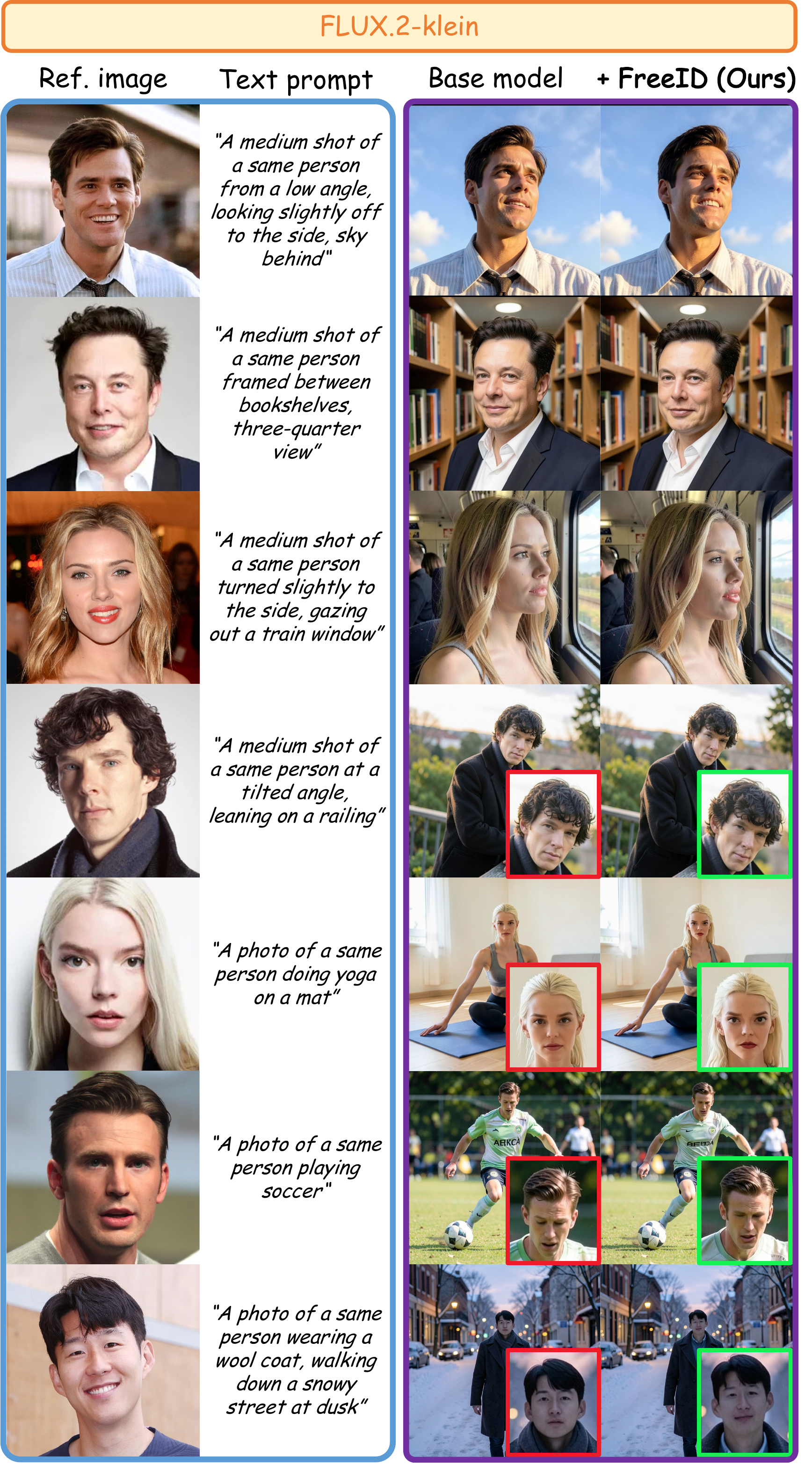}
  \caption{\textbf{Qualitative comparisons on FLUX.2-klein.}}
  \label{fig:supple_quali_klein_2}
\end{figure*}

\begin{figure*}[!t]
  \centering
  \includegraphics[width=0.85\linewidth]{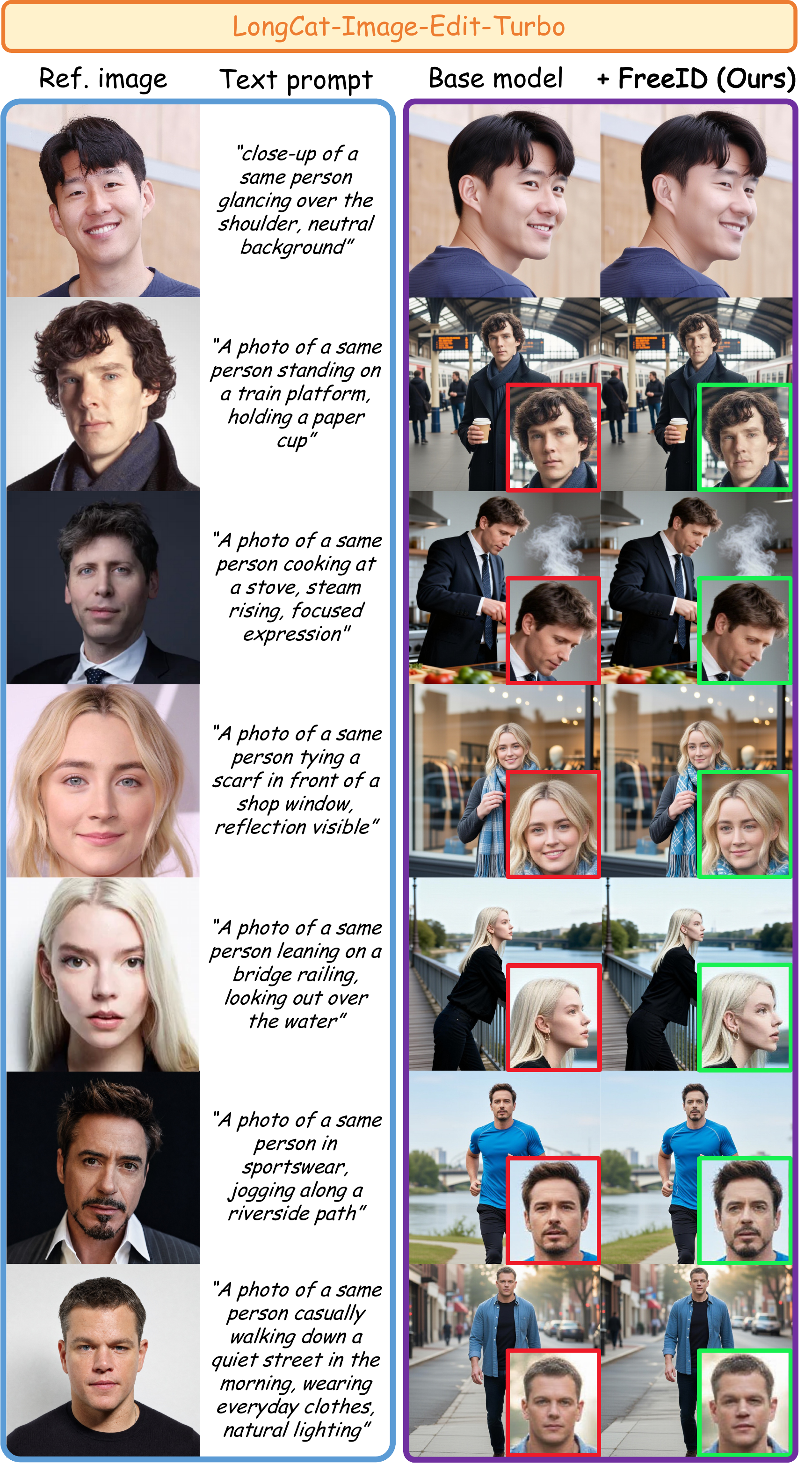}
  \caption{\textbf{Qualitative comparisons on LongCat-Image-Edit-Turbo.}}
  \label{fig:supple_quali_longcat_1}
\end{figure*}

\begin{figure*}[!t]
  \centering
  \includegraphics[width=0.90\linewidth]{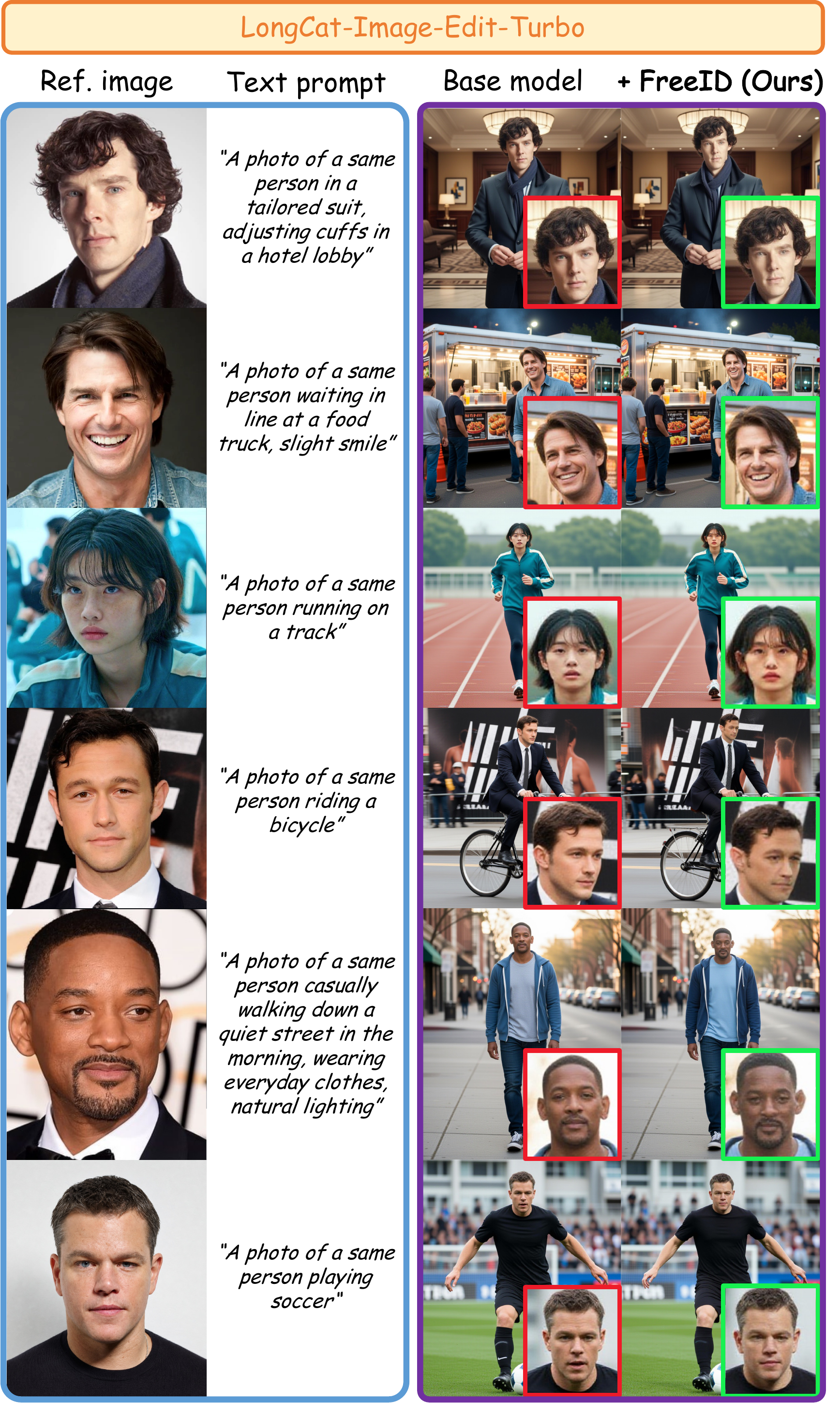}
  \caption{\textbf{Qualitative comparisons on LongCat-Image-Edit-Turbo.}}
  \label{fig:supple_quali_longcat_2}
\end{figure*}

\begin{figure*}[!t]
  \centering
  \includegraphics[width=0.97\linewidth]{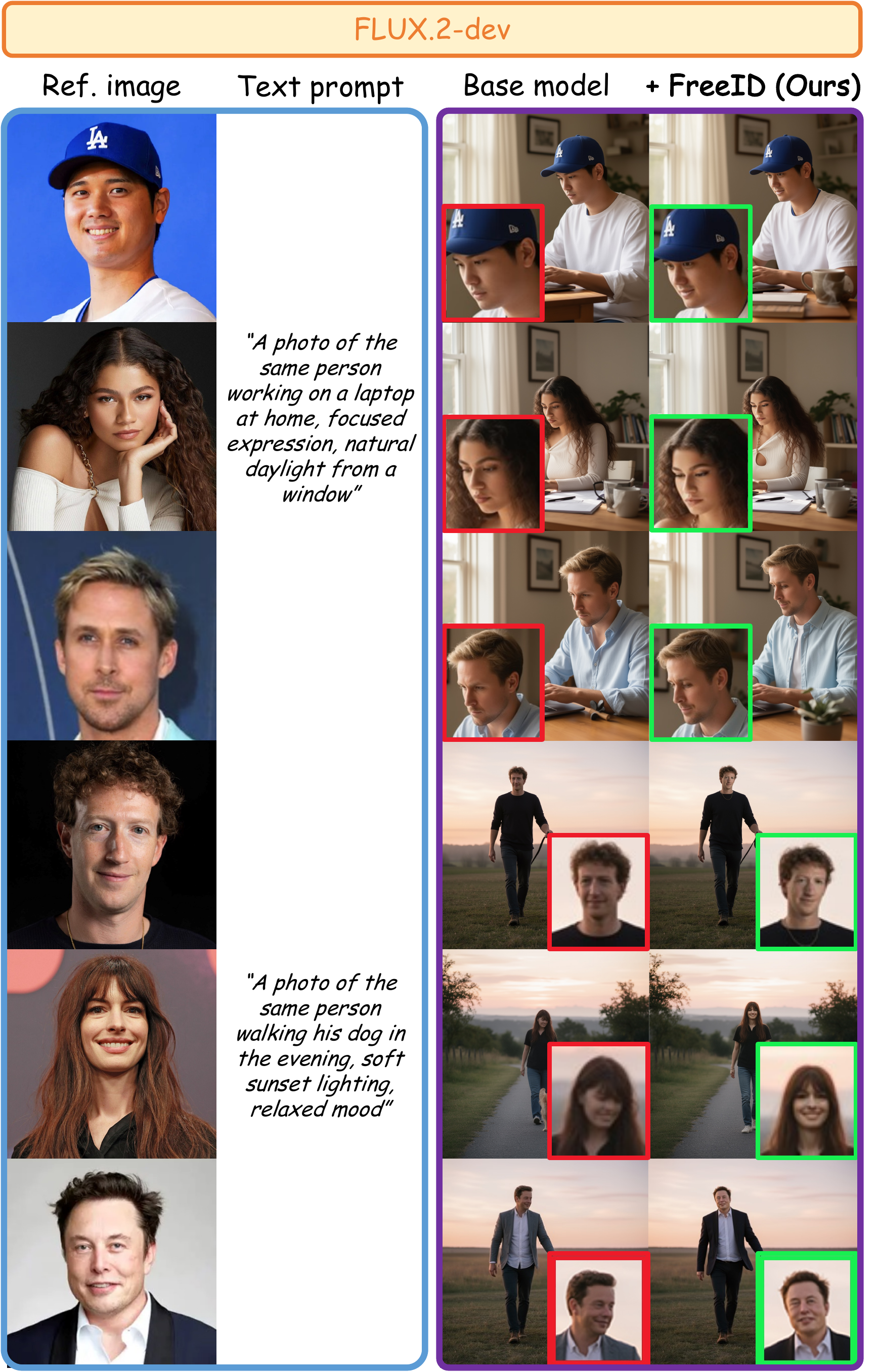}
  \caption{\textbf{Qualitative comparisons on FLUX.2-dev.}}
  \label{fig:supple_quali_dev}
\end{figure*}

We provide additional qualitative comparisons on FLUX.2-klein~\citep{black2025flux2}, FLUX.2-dev~\citep{black2025flux2}, and LongCat-Image-Edit-Turbo~\citep{team2025longcat} in Fig.~\ref{fig:supple_quali_klein_1},~\ref{fig:supple_quali_klein_2}, ~\ref{fig:supple_quali_longcat_1},~\ref{fig:supple_quali_longcat_2}, and ~\ref{fig:supple_quali_dev}.

\clearpage
\section{Additional experiments}

\subsection{Comparison with Identity-Preservation Baselines}
\label{supp:baseline_comparison}

We further compare FreeID with representative identity-preservation and
subject-driven generation methods under the same evaluation protocol used
for our main Unsplash experiments (summarized in Sec.~\ref{subsec:mainresults}).
Specifically, we use the same 25 reference identities and 10 prompts per
identity, resulting in 250 generations for each evaluated configuration.
All methods are evaluated using the same identity-similarity, image-quality,
and text-alignment metrics.

Table~\ref{tab:supp_baseline_comparison} reports two types of comparisons.
First, where implementation compatibility permits, we provide
\emph{same-backbone comparisons} on FLUX.2-klein and FLUX.2-dev.
In particular, we compare FreeID with DreamBooth~\citep{ruiz2023dreambooth}
and Personalize Anything~\citep{feng2026personalize} using the same
FLUX.2 backbone.
These comparisons control for backbone capability and therefore more
directly isolate the effect of the personalization method.
Second, we report representative identity-preservation and unified
image-generation systems using their released native backbones.
Since these methods differ in backbone architecture, training procedure,
and identity-conditioning mechanism, these rows provide
\emph{system-level context} rather than a controlled method-level comparison.

\begin{table*}[t]
  \centering
  \caption{
  \textbf{Comparison with identity-preservation baselines on the Unsplash
  evaluation set.}
  All configurations are evaluated using the same 25 reference identities
  and 10 prompts per identity.
  The upper two blocks provide controlled same-backbone comparisons on
  FLUX.2-klein and FLUX.2-dev.
  The remaining methods use their released native backbones and are shown
  as system-level context; their results should therefore not be interpreted
  as isolating the effect of a single method from differences in backbone
  capability.
  }
  \label{tab:supp_baseline_comparison}
  \vspace{2mm}
  \begin{footnotesize}
  \begin{tabular}{llccc}
    \toprule
    Method & Backbone
    & InsightFace ($\uparrow$)
    & CLIP-IQA ($\uparrow$)
    & CLIP-T ($\uparrow$) \\
    \midrule

    \multicolumn{5}{c}{\textbf{Controlled comparison: FLUX.2-klein}} \\
    \midrule
    Personalize Anything
        & FLUX.2-klein & 0.244 & 0.671 & 0.233 \\
    DreamBooth
        & FLUX.2-klein & 0.508 & 0.542 & 0.234 \\
    \textbf{FLUX.2-klein + FreeID}
        & FLUX.2-klein & \textbf{0.537} & 0.656 & \textbf{0.236} \\

    \midrule
    \multicolumn{5}{c}{\textbf{Controlled comparison: FLUX.2-dev}} \\
    \midrule
    Personalize Anything
        & FLUX.2-dev & 0.322 & 0.610 & \textbf{0.237} \\
    DreamBooth
        & FLUX.2-dev & 0.588 & 0.534 & 0.227 \\
    \textbf{FLUX.2-dev + FreeID}
        & FLUX.2-dev & \textbf{0.749} & \textbf{0.651} & 0.234 \\

    \midrule
    \multicolumn{5}{c}{\textbf{System-level comparison with native backbones}} \\
    \midrule
    FlashFace
        & SD1.5 & 0.300 & 0.720 & 0.221 \\
    PhotoMaker
        & SDXL & 0.377 & 0.689 & 0.221 \\
    IP-Adapter + Face
        & SDXL & 0.359 & 0.597 & 0.196 \\
    InstantID
        & SDXL & 0.759 & 0.651 & 0.224 \\
    OmniGen
        & OmniGen & 0.484 & 0.551 & 0.222 \\
    OmniGen2~\citep{wu2025omnigen2}
        & OmniGen2 & 0.394 & 0.573 & \textbf{0.237} \\
    PuLID
        & FLUX.1 & 0.721 & 0.637 & 0.234 \\
    DreamO
        & FLUX.1 & 0.758 & 0.688 & 0.229 \\
    DreamBooth
        & FLUX.1 & 0.540 & 0.574 & 0.211 \\
    Diptych Prompting~\citep{shin2025large}
        & FLUX.1 & 0.216 & 0.560 & 0.232 \\
    Personalize Anything
        & FLUX.1 & 0.122 & 0.655 & 0.226 \\
    \bottomrule
  \end{tabular}
  \end{footnotesize}
\end{table*}

The controlled comparisons show that FreeID achieves higher identity
similarity than both DreamBooth and Personalize Anything on the same
FLUX.2-klein and FLUX.2-dev backbones.
For FLUX.2-klein, FreeID obtains an InsightFace similarity of 0.537,
compared with 0.508 for DreamBooth and 0.244 for Personalize Anything.
The same trend is more pronounced on FLUX.2-dev, where FreeID obtains
0.749, compared with 0.588 and 0.322, respectively.
These results indicate that the observed identity-preservation gains cannot
be attributed solely to the choice of a stronger FLUX.2 backbone.

The native-backbone comparisons provide a broader view of existing
identity-preservation systems.
Several methods employ dedicated face encoders, learned identity
representations, or other method-specific conditioning mechanisms, whereas
FreeID operates without per-subject optimization or an additionally trained
identity-conditioning module.
For instance, InstantID attains the highest InsightFace score by relying on a face encoder and ControlNet trained on tens of millions of face images; FLUX.2-dev + FreeID reaches comparable identity similarity (0.749 vs. 0.759) with higher CLIP-T (0.234 vs. 0.224) and no training.
Because these configurations use different backbones, we do not interpret
their numerical differences as a controlled ranking of the underlying
methods.
Instead, they provide system-level context for the identity preservation,
image quality, and text alignment achieved by FreeID relative to existing
approaches.

\subsection{Robustness across Reference Conditions and Demographic Groups}
\label{supp:robustness}

We further evaluate the robustness of FreeID on an expanded set of 200
Unsplash reference identities using FLUX.2-klein.
For each reference, we use the same 10 prompts, resulting in 2,000 paired
baseline--FreeID generations.
For statistical analysis, we first average each metric across the 10 prompts
for each reference identity and then compute the paired difference between
FreeID and the baseline across identities.
Thus, $N$ in the following subgroup analyses denotes the number of unique
reference identities rather than the number of generated images.



\paragraph{Robustness across reference conditions.}
We next stratify the expanded evaluation by viewpoint and face scale, and
additionally evaluate performance under degraded reference-image resolution.
As shown in Table~\ref{tab:supp_robustness_conditions}, FreeID improves
InsightFace similarity in every evaluated condition.
The gains are retained for side-view references and small faces, two settings
in which identity preservation is particularly challenging.
The improvement is also pronounced for low-resolution references:
InsightFace increases from 0.236 to 0.333 ($+41.1\%$).
For all reference-condition subgroups, the 95\% confidence interval of the
paired InsightFace improvement remains strictly positive.

\begin{table*}[t]
    \centering
    \caption{
    \textbf{Robustness across reference conditions.}
    $N$ denotes the number of unique reference identities in each subgroup.
    Confidence intervals are computed from per-identity paired differences
    after averaging each metric over the 10 prompts associated with that
    identity.
    }
    \label{tab:supp_robustness_conditions}
    \vspace{1mm}
    \begin{footnotesize}
    \resizebox{\linewidth}{!}{
    \begin{tabular}{lllccc}
        \toprule
        Attribute & Group & Method
        & InsightFace ($\uparrow$)
        & CLIP-IQA ($\uparrow$)
        & CLIP-T ($\uparrow$) \\
        \midrule

        \multirow{6}{*}{Viewpoint}
        & \multirow{3}{*}{Side view ($N=19$)}
        & Baseline
        & 0.367 & 0.598 & 0.231 \\
        &
        & + \textbf{FreeID}
        & \textbf{0.428 (+16.6\%)}
        & 0.595 (-0.5\%)
        & 0.232 (+0.2\%) \\
        &
        & $\Delta$ (95\% CI)
        & \textbf{+0.0609 [+0.0499,+0.0725]}
        & -0.0029 [-0.0054,+0.0001]
        & +0.0005 [-0.0002,+0.0013] \\

        \cmidrule(lr){2-6}

        & \multirow{3}{*}{Front view ($N=181$)}
        & Baseline
        & 0.485 & 0.573 & 0.226 \\
        &
        & + \textbf{FreeID}
        & \textbf{0.562 (+15.9\%)}
        & 0.571 (-0.3\%)
        & 0.226 (-0.1\%) \\
        &
        & $\Delta$ (95\% CI)
        & \textbf{+0.0770 [+0.0720,+0.0820]}
        & -0.0016 [-0.0025,-0.0007]
        & -0.0003 [-0.0007,-0.0000] \\

        \midrule

        \multirow{6}{*}{Face scale}
        & \multirow{3}{*}{Small ($N=64$)}
        & Baseline
        & 0.444 & 0.552 & 0.226 \\
        &
        & + \textbf{FreeID}
        & \textbf{0.521 (+17.3\%)}
        & 0.551 (-0.2\%)
        & 0.225 (-0.4\%) \\
        &
        & $\Delta$ (95\% CI)
        & \textbf{+0.0769 [+0.0692,+0.0847]}
        & -0.0010 [-0.0025,+0.0006]
        & -0.0009 [-0.0014,-0.0003] \\

        \cmidrule(lr){2-6}

        & \multirow{3}{*}{Large ($N=136$)}
        & Baseline
        & 0.469 & 0.589 & 0.227 \\
        &
        & + \textbf{FreeID}
        & \textbf{0.544 (+15.9\%)}
        & 0.587 (-0.4\%)
        & 0.227 (+0.0\%) \\
        &
        & $\Delta$ (95\% CI)
        & \textbf{+0.0747 [+0.0690,+0.0806]}
        & -0.0021 [-0.0032,-0.0011]
        & +0.0000 [-0.0003,+0.0004] \\

        \midrule

        \multirow{6}{*}{Reference resolution}
        & \multirow{3}{*}{LowRes ($N=200$)}
        & Baseline
        & 0.236 & 0.664 & 0.229 \\
        &
        & + \textbf{FreeID}
        & \textbf{0.333 (+41.1\%)}
        & 0.657 (-1.1\%)
        & 0.227 (-0.9\%) \\
        &
        & $\Delta$ (95\% CI)
        & \textbf{+0.0977 [+0.0902,+0.1050]}
        & -0.0074 [-0.0085,-0.0063]
        & -0.0017 [-0.0021,-0.0013] \\

        \cmidrule(lr){2-6}

        & \multirow{3}{*}{HighRes ($N=200$)}
        & Baseline
        & 0.478 & 0.585 & 0.228 \\
        &
        & + \textbf{FreeID}
        & \textbf{0.554 (+15.8\%)}
        & 0.583 (-0.3\%)
        & 0.227 (-0.1\%) \\
        &
        & $\Delta$ (95\% CI)
        & \textbf{+0.0754 [+0.0708,+0.0801]}
        & -0.0017 [-0.0026,-0.0009]
        & -0.0003 [-0.0006,+0.0000] \\

        \bottomrule
    \end{tabular}
    }
    \end{footnotesize}
\end{table*}

\paragraph{Demographic subgroup analysis.}
We additionally stratify the expanded evaluation by the demographic
attributes used in our evaluation.
Table~\ref{tab:supp_robustness_demographics} reports results across
race/ethnicity, gender, and age subgroups.
FreeID improves average InsightFace similarity in every evaluated subgroup,
and all corresponding 95\% confidence intervals for the paired identity
improvement remain strictly above zero.
The magnitude of the gain varies across subgroups, while changes in CLIP-IQA
and CLIP-T remain small in absolute value.
These results provide evidence that the identity-preservation improvement is
observed across the evaluated demographic subgroups rather than being
concentrated in a single subgroup.

\begin{table*}[t]
    \centering
    \caption{
    \textbf{Performance across demographic subgroups.}
    $N$ denotes the number of unique reference identities in each subgroup.
    Confidence intervals are computed from per-identity paired differences
    after averaging over the 10 prompts for each identity.
    }
    \label{tab:supp_robustness_demographics}
    \vspace{1mm}
    \begin{scriptsize}
    \resizebox{\linewidth}{!}{
    \begin{tabular}{lllccc}
        \toprule
        Attribute & Group & Method
        & InsightFace ($\uparrow$)
        & CLIP-IQA ($\uparrow$)
        & CLIP-T ($\uparrow$) \\
        \midrule

        \multirow{9}{*}{Race/ethnicity}
        & \multirow{3}{*}{Asian ($N=62$)}
        & Baseline
        & 0.479 & 0.560 & 0.225 \\
        &
        & + \textbf{FreeID}
        & \textbf{0.552 (+15.3\%)}
        & 0.559 (-0.2\%)
        & 0.224 (-0.3\%) \\
        &
        & $\Delta$ (95\% CI)
        & \textbf{+0.0731 [+0.0653,+0.0805]}
        & -0.0010 [-0.0025,+0.0005]
        & -0.0006 [-0.0011,-0.0001] \\

        \cmidrule(lr){2-6}

        & \multirow{3}{*}{Black ($N=43$)}
        & Baseline
        & 0.483 & 0.576 & 0.223 \\
        &
        & + \textbf{FreeID}
        & \textbf{0.565 (+17.0\%)}
        & 0.574 (-0.3\%)
        & 0.222 (-0.4\%) \\
        &
        & $\Delta$ (95\% CI)
        & \textbf{+0.0820 [+0.0718,+0.0922]}
        & -0.0018 [-0.0042,+0.0005]
        & -0.0008 [-0.0014,-0.0001] \\

        \cmidrule(lr){2-6}

        & \multirow{3}{*}{Other/unspecified ($N=95$)}
        & Baseline
        & 0.442 & 0.589 & 0.230 \\
        &
        & + \textbf{FreeID}
        & \textbf{0.516 (+16.7\%)}
        & 0.587 (-0.4\%)
        & 0.230 (+0.1\%) \\
        &
        & $\Delta$ (95\% CI)
        & \textbf{+0.0740 [+0.0672,+0.0814]}
        & -0.0022 [-0.0033,-0.0011]
        & +0.0002 [-0.0003,+0.0006] \\

        \midrule

        \multirow{6}{*}{Gender}
        & \multirow{3}{*}{Man ($N=106$)}
        & Baseline
        & 0.483 & 0.584 & 0.226 \\
        &
        & + \textbf{FreeID}
        & \textbf{0.552 (+14.2\%)}
        & 0.583 (-0.2\%)
        & 0.226 (-0.1\%) \\
        &
        & $\Delta$ (95\% CI)
        & \textbf{+0.0686 [+0.0626,+0.0746]}
        & -0.0013 [-0.0025,-0.0000]
        & -0.0002 [-0.0006,+0.0002] \\

        \cmidrule(lr){2-6}

        & \multirow{3}{*}{Woman ($N=94$)}
        & Baseline
        & 0.440 & 0.571 & 0.228 \\
        &
        & + \textbf{FreeID}
        & \textbf{0.523 (+18.9\%)}
        & 0.569 (-0.4\%)
        & 0.228 (-0.1\%) \\
        &
        & $\Delta$ (95\% CI)
        & \textbf{+0.0832 [+0.0763,+0.0903]}
        & -0.0023 [-0.0035,-0.0010]
        & -0.0003 [-0.0008,+0.0001] \\

        \midrule

        \multirow{12}{*}{Age}
        & \multirow{3}{*}{Child ($N=30$)}
        & Baseline
        & 0.507 & 0.576 & 0.220 \\
        &
        & + \textbf{FreeID}
        & \textbf{0.590 (+16.3\%)}
        & 0.572 (-0.7\%)
        & 0.220 (-0.1\%) \\
        &
        & $\Delta$ (95\% CI)
        & \textbf{+0.0825 [+0.0719,+0.0938]}
        & -0.0041 [-0.0067,-0.0014]
        & -0.0003 [-0.0012,+0.0006] \\

        \cmidrule(lr){2-6}

        & \multirow{3}{*}{Young ($N=76$)}
        & Baseline
        & 0.442 & 0.578 & 0.233 \\
        &
        & + \textbf{FreeID}
        & \textbf{0.517 (+16.9\%)}
        & 0.577 (-0.2\%)
        & 0.233 (+0.1\%) \\
        &
        & $\Delta$ (95\% CI)
        & \textbf{+0.0748 [+0.0673,+0.0823]}
        & -0.0013 [-0.0026,-0.0001]
        & +0.0002 [-0.0002,+0.0006] \\

        \cmidrule(lr){2-6}

        & \multirow{3}{*}{Middle aged ($N=69$)}
        & Baseline
        & 0.451 & 0.565 & 0.227 \\
        &
        & + \textbf{FreeID}
        & \textbf{0.521 (+15.4\%)}
        & 0.564 (-0.1\%)
        & 0.226 (-0.3\%) \\
        &
        & $\Delta$ (95\% CI)
        & \textbf{+0.0695 [+0.0615,+0.0776]}
        & -0.0007 [-0.0020,+0.0007]
        & -0.0006 [-0.0012,-0.0001] \\

        \cmidrule(lr){2-6}

        & \multirow{3}{*}{Older ($N=25$)}
        & Baseline
        & 0.485 & 0.608 & 0.222 \\
        &
        & + \textbf{FreeID}
        & \textbf{0.570 (+17.6\%)}
        & 0.605 (-0.5\%)
        & 0.222 (-0.2\%) \\
        &
        & $\Delta$ (95\% CI)
        & \textbf{+0.0853 [+0.0718,+0.1007]}
        & -0.0032 [-0.0061,-0.0005]
        & -0.0005 [-0.0013,+0.0002] \\

        \bottomrule
    \end{tabular}
    }
    \end{scriptsize}
\end{table*}

\paragraph{Face-keypoint detection failures.}
Finally, we inspect the external face-keypoint detector on all 200 reference
images.
We observe four complete detection failures and two additional cases with
visibly misaligned keypoints.
These observations identify the external keypoint detector as a remaining
failure mode of the current implementation, particularly for reference images
in which reliable facial landmarks cannot be obtained.

\subsection{Identity preservation in closed-source IT2I models}
\label{supp:closed_source}

\begin{figure*}[h]
    \centering
    \includegraphics[width=0.8\linewidth]{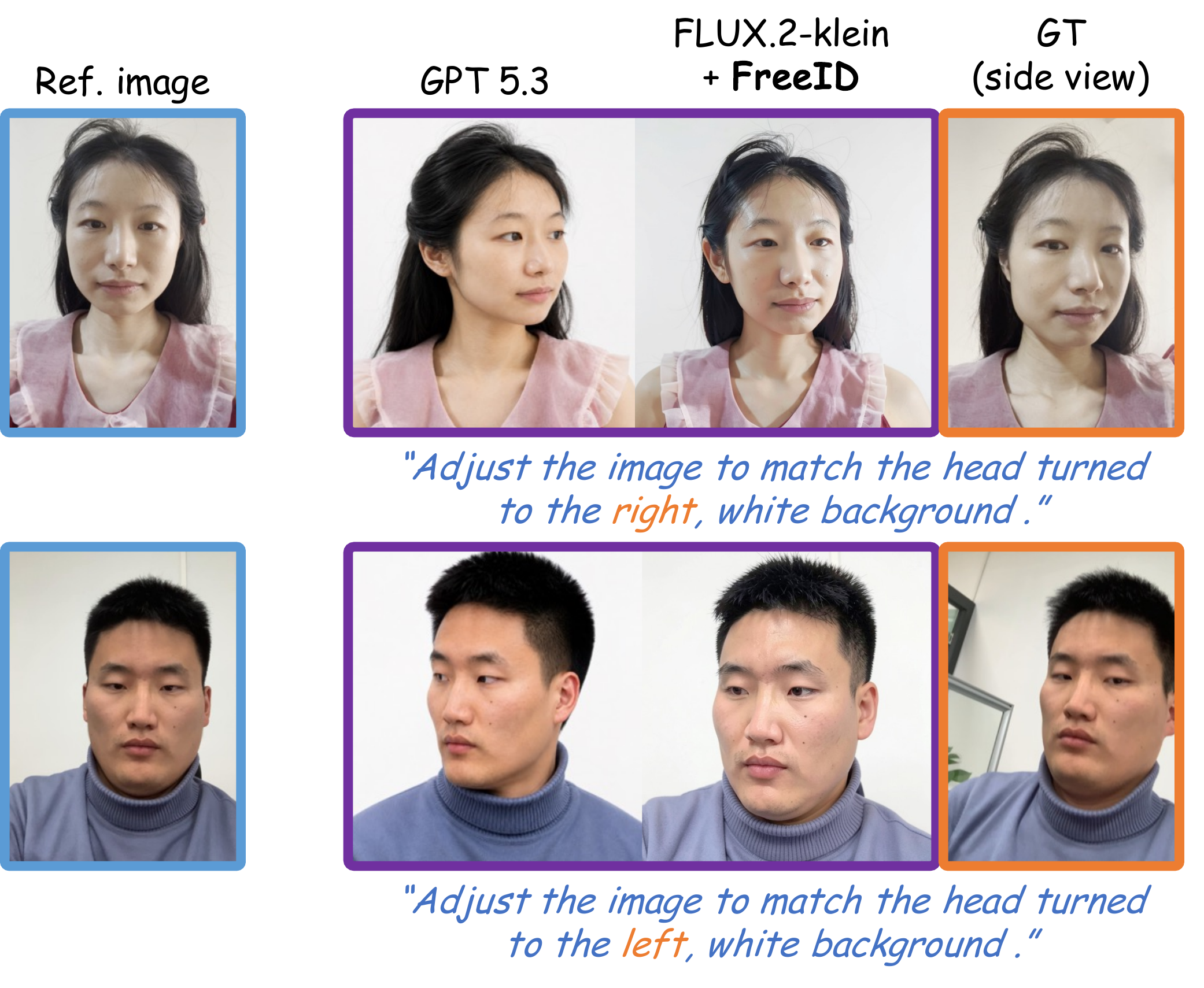}
    \caption{\textbf{Cross-view generation on non-celebrity subjects.}
    Comparison of identity preservation between GPT-5.3 and FLUX.2-klein 
    + FreeID for non-celebrity individuals. While GPT-5.3 produces visually plausible results, it exhibits subtle identity drift and fails to preserve fine-grained facial details during side-view generation, whereas FLUX.2-klein + FreeID maintains robust identity consistency, producing side-view images that closely 
    resemble the reference identity.}
    \vspace{-0.3cm}
    \label{fig:supp_closed_it2i}
\end{figure*}

We evaluate FreeID on open-source IT2I models including FLUX.2-dev~\citep{black2025flux2}, FLUX.2-klein, and LongCat-Image-Edit-Turbo~\citep{team2025longcat}. We also conduct inference experiments on closed-source IT2I models (e.g., GPT-5.3 by OpenAI, Nanobanana by Google) to assess their identity preservation capabilities.

\paragraph{Celebrity generation.}
For celebrity subjects, closed-source IT2I models demonstrate superior performance in cross-view generation. We attribute this to the reasoning capabilities of their underlying large language model (LLM) backbone, which leverages extensive knowledge about public figures to infer plausible alternate viewpoints. This LLM-based reasoning enables implicit identity preservation across diverse poses.

\paragraph{Non-celebrity generation.}
In contrast, for non-celebrity subjects, closed-source models produce visually plausible results but exhibit subtle identity drift. As shown in Fig.~\ref{fig:supp_closed_it2i}, GPT-5.3 struggles to preserve fine-grained identity details during cross-view generation of ordinary individuals. The generated side-view images exhibit noticeable identity drift and lack visual fidelity compared to the reference image.

In this setting, FLUX.2-klein + FreeID preserves the reference identity more reliably than the closed-source model.
The generated side views more closely resemble the reference subject, suggesting stronger fine-grained identity preservation for non-celebrity subjects.

\paragraph{Implications.}
These results reveal a critical limitation: closed-source IT2I models alone cannot fully solve the identity preservation problem, particularly for non-celebrity subjects where external knowledge cannot compensate for weak identity grounding. This underscores the importance of explicit identity mechanisms like FreeID, which enhance identity preservation across diverse subject types without relying on external knowledge or reasoning.

\subsection{Multi-person personalization}

\begin{figure*}[t]
    \centering
    \includegraphics[width=0.9\linewidth]{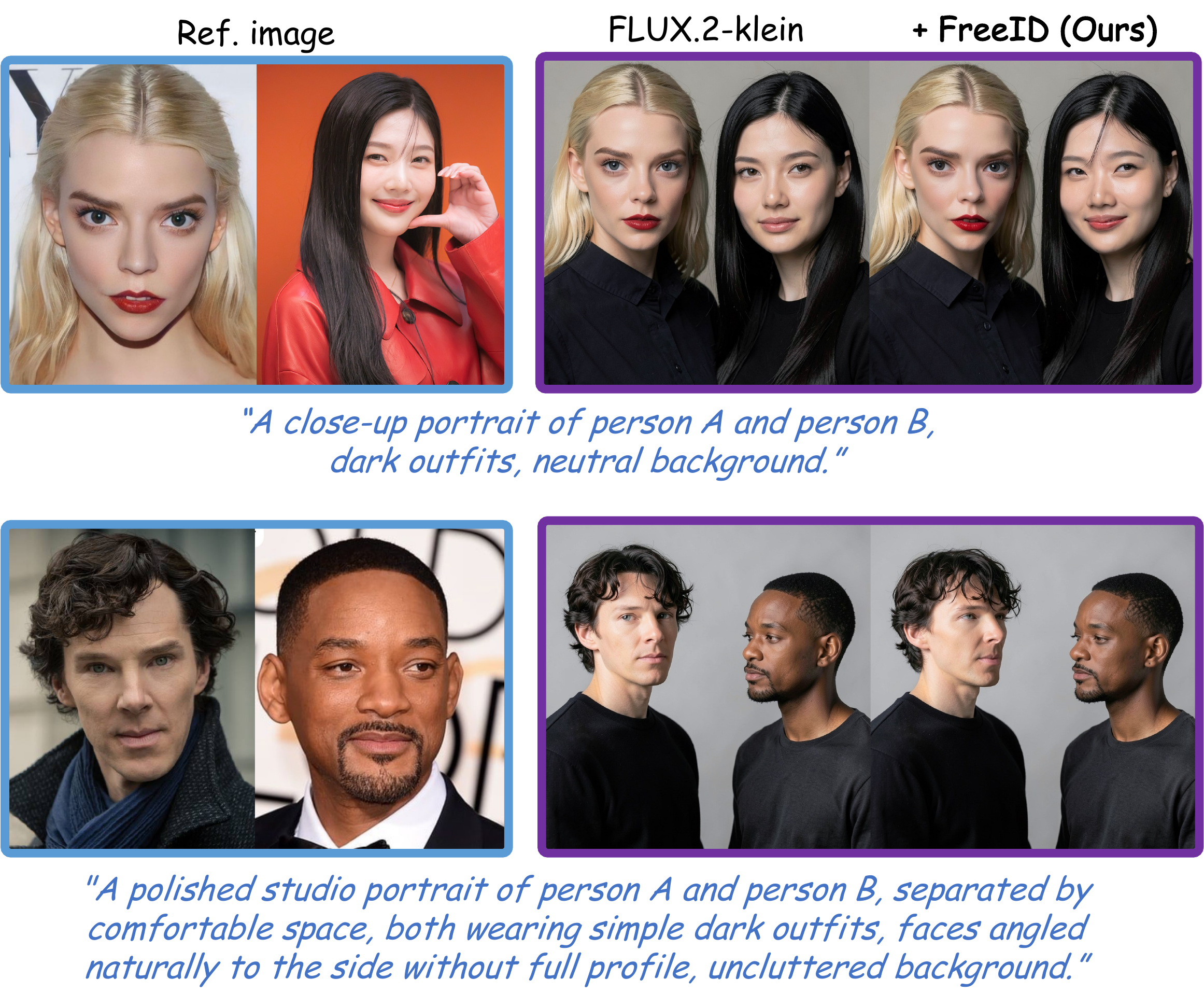}
    \caption{\textbf{Multi-person personalization results.}
    We compare FLUX.2-klein and FLUX.2-klein + FreeID on prompts involving two people.
    For FreeID, identity-to-person assignment is explicitly applied so that each reference identity is calibrated toward the corresponding generated person.
    FreeID better preserves identity-relevant facial characteristics for multiple reference subjects, while the baseline can weaken or mix identity cues across generated faces.}
    \label{fig:multi_person_qualitative_results}
\end{figure*}

We further provide qualitative results for multi-person personalization in Fig.~\ref{fig:multi_person_qualitative_results}.
Unlike the single-reference setting considered in the main experiments, this setting requires preserving multiple identities and assigning each reference identity to the intended generated person.
For this experiment, we use FLUX.2-klein and explicitly apply identity-to-person assignment, so that reference identity A is calibrated toward generated person A and reference identity B toward generated person B.

As shown in Fig.~\ref{fig:multi_person_qualitative_results}, the baseline preserves the overall scene and prompt structure, but can mix identity cues across subjects or weaken the resemblance of one of the generated faces.
With FreeID, the generated faces better retain identity-relevant facial characteristics for both reference subjects.
These examples suggest that the proposed attention calibration can be extended to prompts with multiple reference identities.

\subsection{Results for non-face subjects}

Our method is designed and evaluated for human faces, where identity differences are subtle and perceptually sensitive. As a preliminary test of whether the underlying insight, that generative models under-attend to identity-critical regions relative to peripheral ones, may also hold beyond faces, we extend our pipeline to non-face subjects by replacing facial landmarks with category-agnostic critical parts, obtained through CLIP/SAM-based localization and DINO feature clustering, and by measuring their contribution to DINO similarity.

Attention analysis on these pseudo-parts reveals the same qualitative tendency observed for faces: peripheral regions receive more attention than identity-critical regions (4.98 vs.\ 4.75 on average). The gap is smaller than in the face setting, which we attribute to non-face identity cues being distributed across multiple parts rather than concentrated in a small number of landmarks.

We evaluate this extension on three non-face subject types (pets, objects, and characters), using 5 references per type and 5 prompts per reference. As shown in Table~\ref{tab:nonface}, applying FreeID with pseudo-parts improves identity preservation (DINO similarity) over the FLUX.2-klein baseline, while maintaining comparable image quality (CLIP-IQA) and text alignment (CLIP-T). These results provide preliminary evidence that this mechanism may extend beyond human faces, which we leave for future work.

\begin{table}[h]
\centering
\caption{Quantitative evaluation of FreeID on non-face subjects (pets, objects, characters).}
\label{tab:nonface}
\begin{tabular}{lccc}
\toprule
Method & Identity (DINO $\uparrow$) & CLIP-IQA $\uparrow$ & CLIP-T $\uparrow$ \\
\midrule
FLUX.2-klein & 0.597 & 0.687 & 0.303 \\
+ FreeID     & 0.620 & 0.683 & 0.303 \\
\bottomrule
\end{tabular}
\end{table}

\subsection{Ablation study of Otsu's thresholding}
\label{supp:otsu}

Our pipeline binarizes keypoint response maps using Otsu's method to select which tokens receive the attention bias. We motivate this choice by the observation that face scale varies substantially across reference images, from close-up portraits to full-body compositions, and that the appropriate number of selected tokens should vary accordingly rather than follow a fixed rule.

To evaluate the sensitivity of our method to this design choice, we compare Otsu's thresholding against fixed top-percentile thresholds ranging from 1\% to 30\%, stratified by face scale. On average, Otsu adaptively selects 1.97\% of tokens for small faces and 12.20\% for large faces, consistent with the intuition that smaller faces concentrate identity information in fewer tokens. Table~\ref{tab:otsu} shows that no single fixed percentile performs well across both scales: Top-3\% is competitive for small faces but underperforms on large faces, while Top-10\% performs best for large faces but is suboptimal for small faces. Otsu's thresholding, by adapting to the response-map distribution of each individual reference image, achieves the best overall identity score, outperforming every fixed-percentile baseline while matching or exceeding them on CLIP-IQA and CLIP-T. This confirms that Otsu's thresholding is not an arbitrary design choice but a necessary component for handling the scale variation inherent to in-the-wild reference images.

\begin{table}[h]
\centering
\caption{Ablation of Otsu's thresholding against fixed top-percentile thresholds across face scales.}
\label{tab:otsu}
\begin{tabular}{lccccc}
\toprule
Threshold & Small & Large & Overall & CLIP-IQA $\uparrow$ & CLIP-T $\uparrow$ \\
\midrule
Otsu     & 0.461 & 0.665 & \textbf{0.584} & \textbf{0.652} & \textbf{0.234} \\
Top-1\%  & 0.403 & 0.592 & 0.517 & 0.496 & 0.232 \\
Top-3\%  & 0.450 & 0.655 & 0.573 & 0.649 & 0.234 \\
Top-5\%  & 0.424 & 0.670 & 0.572 & 0.644 & 0.233 \\
Top-10\% & 0.428 & 0.675 & 0.576 & 0.642 & 0.233 \\
Top-20\% & 0.407 & 0.659 & 0.558 & 0.637 & 0.230 \\
Top-30\% & 0.413 & 0.658 & 0.560 & 0.630 & 0.228 \\
\bottomrule
\end{tabular}
\end{table}

\subsection{Results for generalization experiments}
  \label{supp:generalization_quali}

\begin{figure*}[t]
  \centering
  \includegraphics[width=\linewidth]{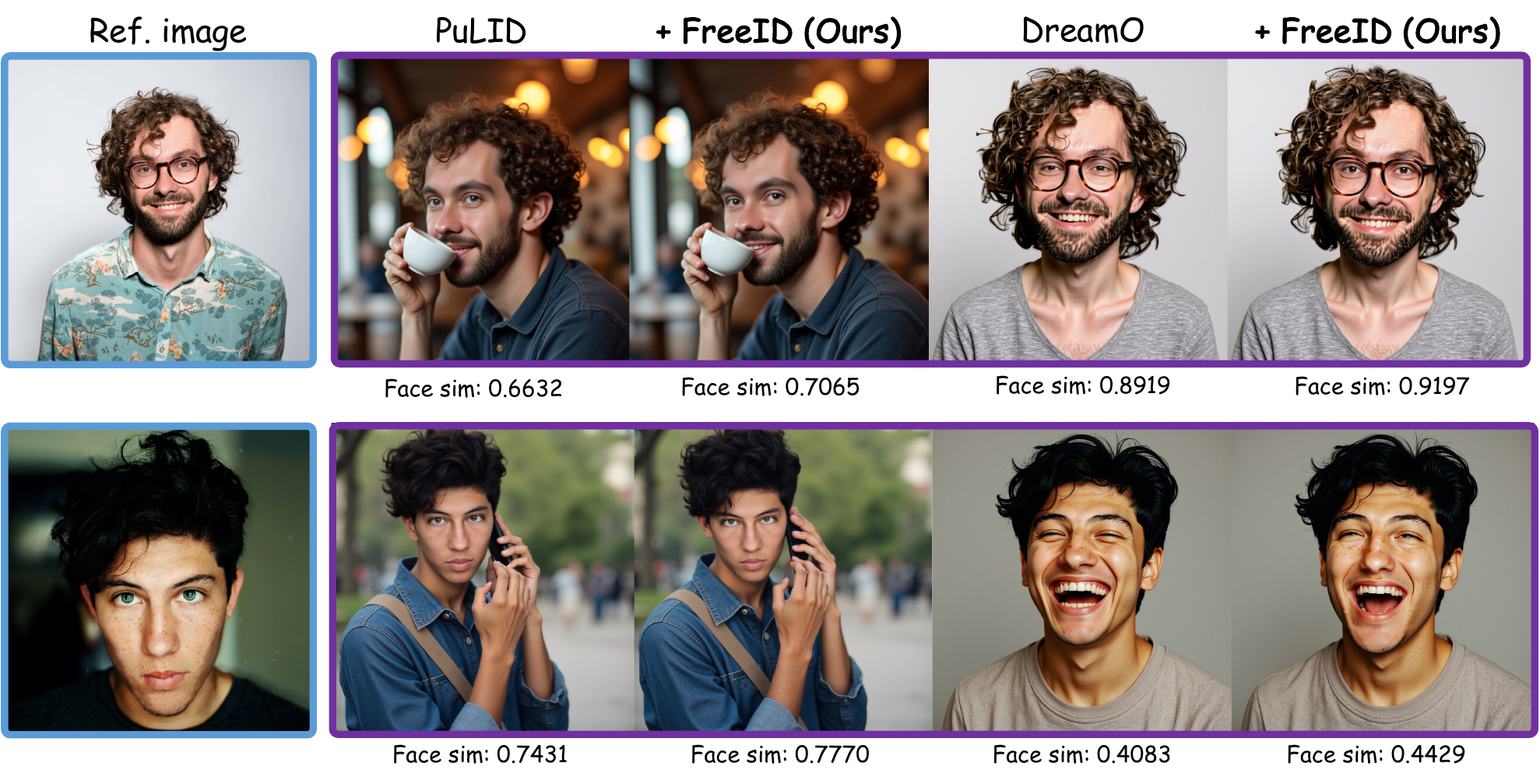}
    \caption{\textbf{Qualitative results on existing personalization and customization methods.}
    We compare PuLID and DreamO with and without FreeID.
    While both methods already preserve identity well, FreeID further improves fine-grained facial resemblance.
    Face-similarity scores are shown below each image.}
  \label{fig:supp_t2i}
\end{figure*}

  Fig.~\ref{fig:supp_t2i} shows qualitative results on PuLID~\citep{guo2024pulid} and DreamO~\citep{mou2025dreamo}.
  Both methods already achieve strong identity preservation, and FreeID further refines fine-grained facial resemblance, such as face shape, the
  eye region, and local facial details.
  These examples qualitatively support FreeID's complementary effect on existing personalization and customization pipelines.

  Tab.~\ref{tab:t2i_personalization_quality} provides the corresponding quantitative comparison on the same Unsplash dataset.
  FreeID improves both InsightFace and AdaFace scores for PuLID and DreamO, while CLIP-IQA and CLIP-T remain close to the corresponding baseline
  values.
  These results indicate that FreeID can be applied beyond the IT2I backbones studied in the main paper and can improve identity preservation on
  existing personalization and customization pipelines.

\begin{figure*}[t]
  \centering
  \includegraphics[width=0.8\linewidth]{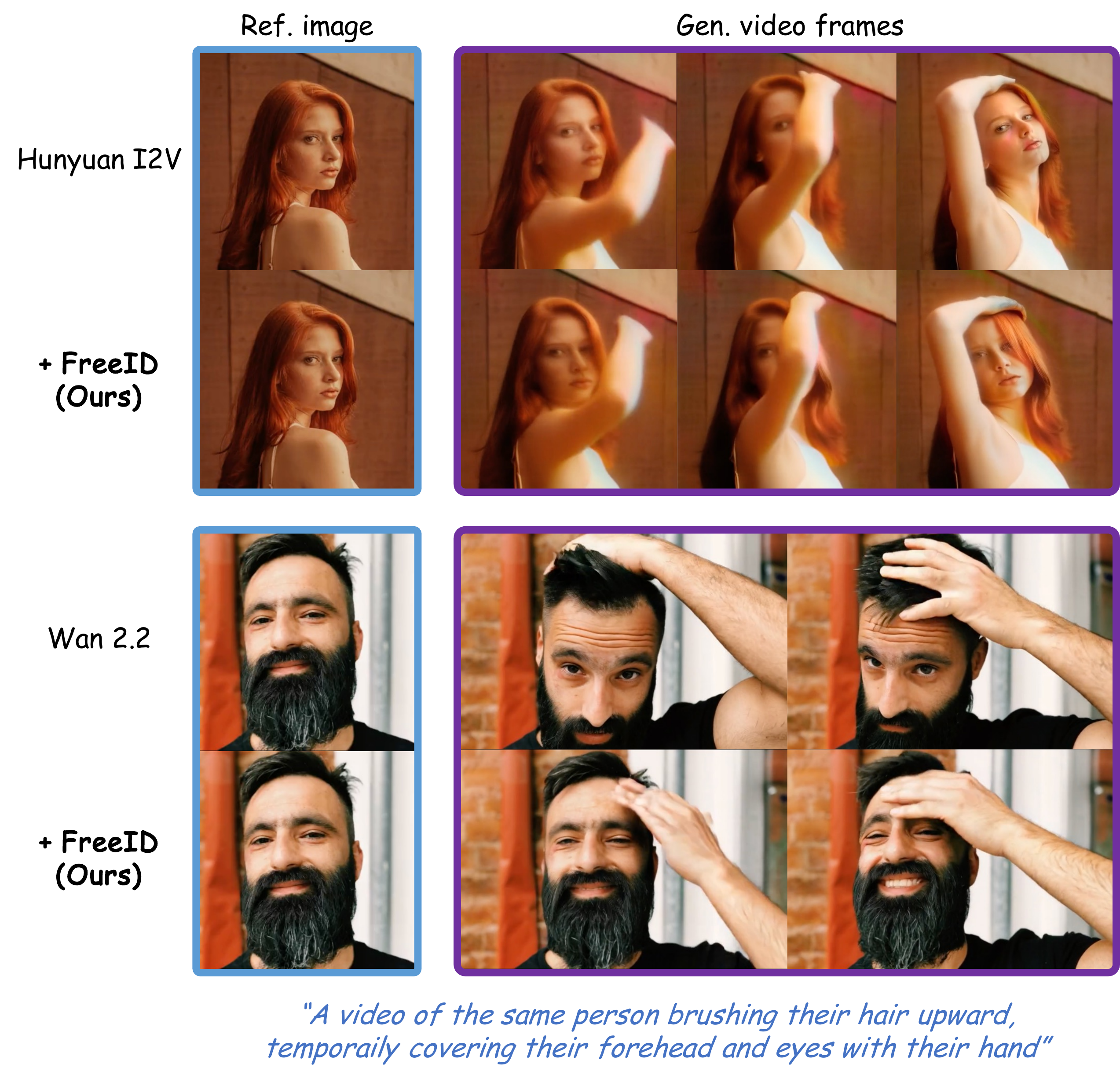}
  \caption{\textbf{Qualitative comparison between the Image-to-Video (I2V) model and FreeID.} During dynamic motion, the baseline I2V model often fails to preserve identity consistency with the reference image, whereas FreeID maintains stronger identity preservation throughout the generated video.}
  \label{fig:supp_i2v}
\end{figure*}

Fig.~\ref{fig:supp_i2v} provides qualitative comparisons for image-to-video generation.
While the baseline model often loses the subject's identity in later frames, FreeID maintains more consistent identity preservation throughout the temporal sequence.

  \begin{table*}[h]
    \centering
    \caption{
    Quantitative comparison on T2I personalization / customization methods.
    We report model-wise averages on the Unsplash.
    }
    \label{tab:t2i_personalization_quality}
    \vspace{2mm}
    \begin{footnotesize}
    \begin{tabular}{lcccc}
      \toprule
      \multirow{2}{*}{Model} & \multicolumn{2}{c}{Face similarity} & \multicolumn{1}{c}{Image quality} & \multicolumn{1}{c}{Text alignment} \\
      \cmidrule(lr){2-3} \cmidrule(lr){4-5}
      & InsightFace ($\uparrow$) & AdaFace ($\uparrow$) & CLIP-IQA ($\uparrow$) & CLIP-T ($\uparrow$) \\
      \midrule
      \multicolumn{5}{c}{\textbf{Dataset: Unsplash}} \\
      \midrule
      \rowcolor{gray!20} PuLID
      & 0.721 & 0.677 & 0.637 & 0.234 \\
      + \textbf{FreeID}
      & \statUp{0.735}{1.9}
      & \statUp{0.685}{1.1}
      & \statDown{0.634}{-0.5}
      & \statDown{0.233}{-0.4} \\
      \midrule
      \rowcolor{gray!20} DreamO
      & 0.758 & 0.736 & 0.688 & 0.229 \\
      + \textbf{FreeID}
      & \statUp{0.804}{6.1}
      & \statUp{0.786}{6.8}
      & \statDown{0.686}{-0.3}
      & \statDown{0.228}{-0.5} \\
      \bottomrule
    \end{tabular}
    \end{footnotesize}
    \vspace{-0.5cm}
  \end{table*}

\subsection{Qualitative comparison with token-replacement personalization}
\label{sec:token_replacement_comparison}

We further compare FreeID with Personalize Anything~\citep{feng2026personalize},
a training-free personalization method based on timestep-adaptive token replacement.
This qualitative comparison is not intended as a direct performance comparison:
Personalize Anything is evaluated with its publicly available FLUX.1-based implementation,
whereas FreeID is applied to FLUX.2-klein.
Instead, we use this comparison to illustrate the behavioral difference between
token replacement and attention calibration.

\begin{figure*}[t]
    \centering
    \includegraphics[width=0.7\linewidth]{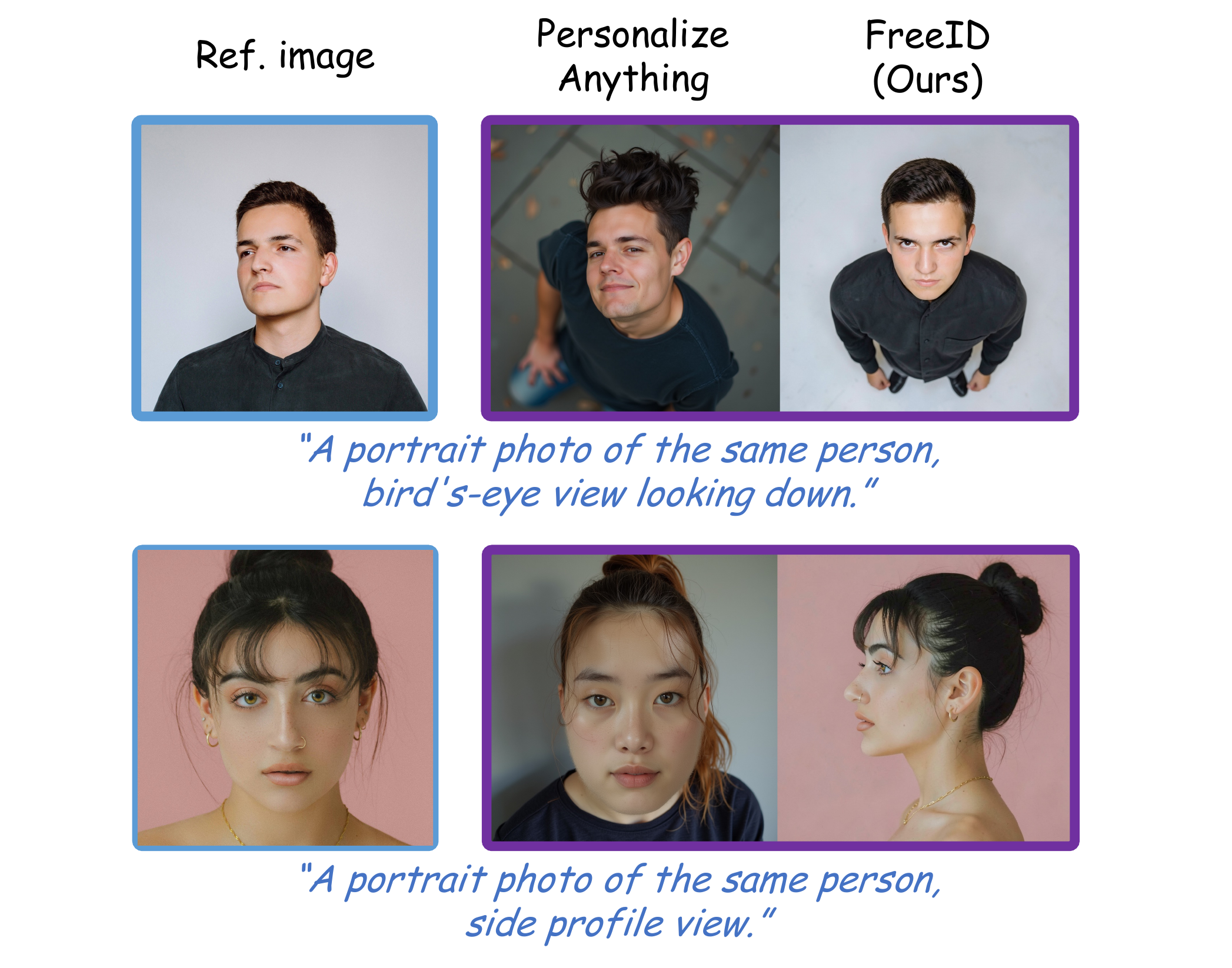}
    \caption{
    Qualitative comparison between FLUX.1 + Personalize Anything~\citep{feng2026personalize} and FLUX.2-klein + FreeID.
    This comparison is not a direct benchmark because the two methods use different FLUX backbones.
    Personalize Anything can preserve reference appearance strongly, but may remain over-anchored to the reference image, resulting in copy-paste-like behavior and weaker adherence to prompt-specified viewpoint changes.
    FreeID instead calibrates sparse reference-generation attention links, preserving identity while allowing more natural adaptation to the target scene.
    }
    \label{fig:supp_PA_compare}
\end{figure*}

As shown in Fig.~\ref{fig:supp_PA_compare}, token replacement can strongly preserve the reference appearance, but in cases requiring substantial viewpoint changes, the generated subject may remain overly tied to the reference image. This can lead to copy-paste-like behavior and weaker adherence to prompt-specified changes, such as bird's-eye or side-profile views. In contrast, FreeID does not replace generation tokens with reference tokens. It preserves the original denoising trajectory of the IT2I backbone and selectively strengthens sparse attention links between face-aligned generation queries and identity-relevant reference keys. This allows the model to preserve fine-grained identity cues while still relying on its native generative prior for natural pose, illumination, background, and scene composition.

\subsection{User study}
\label{supp:user_study}

\begin{figure*}[h]
  \centering
  \includegraphics[width=0.7\linewidth]{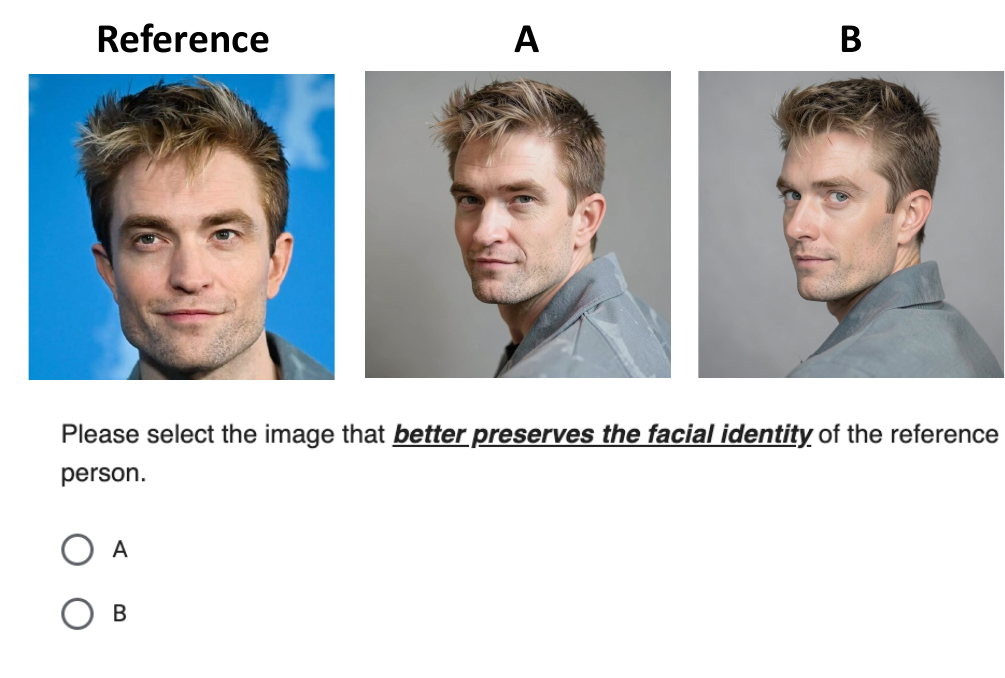}
  \caption{Example images from the user study for facial identity preservation}
  \label{fig:supp_user_study_example}
\end{figure*}

\paragraph{Study protocol.}
We conduct a user study with 114 participants and evaluate perceived identity preservation across three IT2I backbones. We evaluate 15 cases for FLUX.2-klein, 8 cases for FLUX.2-dev, and 15 cases for LongCat. We present illustrative examples from the user study in Fig.~\ref{fig:supp_user_study_example}.

\begin{wraptable}{r}{0.35\linewidth}
  \centering
  \vspace{-0.7cm}
  \caption{\textbf{User study statistical significance.}
  Two-sided binomial-test $p$-values.}
  \label{tab:user_study_stats}
  \vspace{1mm}
  \begin{small}
  \begin{tabular}{lc}
    \toprule
    \textbf{Backbone} & \textbf{$p$-value} \\
    \midrule
    FLUX.2-klein & $3.66{\times}10^{-276}$ \\
    FLUX.2-dev   & $3.48{\times}10^{-85}$ \\
    LongCat      & $1.60{\times}10^{-233}$ \\
    \bottomrule
  \end{tabular}
  \end{small}
  \vspace{-0.4cm}
\end{wraptable}

\paragraph{Statistical significance.}
We assess statistical significance using a two-sided binomial test for each IT2I backbone.
Each response is treated as a binary preference between the original backbone and its FreeID-enhanced counterpart, with the null hypothesis assuming equal preference probability, i.e., $\pi=0.5$.
As shown in Table~\ref{tab:user_study_stats}, all comparisons yield $p$-values below $10^{-4}$, indicating that the observed user preferences are statistically significant.

\subsection{Small faces in the generated image}
\label{supp:small_face}

Table~\ref{tab:supp_small_face} groups the 2,000 paired generations of Appendix~\ref{supp:robustness} by the share of the generated image covered by the face, assigning each pair by its baseline image. A face covering less than 1\% of the image spans fewer than about $6\times6$ generation tokens. FreeID improves identity in every group, and the gain is largest for small faces, where only a few tokens carry identity.

\begin{table}[t]
\centering
\caption{\textbf{Identity by face size in the generated image.} FLUX.2-klein on 200 Unsplash identities $\times$ 10 prompts. InsightFace similarity. 95\% confidence intervals are computed with an identity-level cluster bootstrap.}
\label{tab:supp_small_face}
\small
\begin{tabular}{lcccc}
\toprule
Face size in generated image & \# Images & Baseline & + \textbf{FreeID} & $\Delta$ [95\% CI] \\
\midrule
Small ($<$ 1\%)        & 479  & 0.387 & \textbf{0.504} (+30\%) & +0.117 [0.109, 0.126] \\
Medium (1--4\%)        & 122  & 0.521 & \textbf{0.602} (+16\%) & +0.082 [0.069, 0.094] \\
Large ($\geq$ 4\%)     & 1399 & 0.550 & \textbf{0.619} (+13\%) & +0.069 [0.065, 0.072] \\
\midrule
Overall                & 2000 & 0.509 & \textbf{0.591} (+16\%) & +0.081 \\
\bottomrule
\end{tabular}
\end{table}

\subsection{Cross-view generation without sample selection}
\label{supp:cross_view}

Table~\ref{tab:supp_cross_view} groups the same 2,000 paired generations by the head-yaw difference between the generated face and the reference, measured with a head-pose estimator. FreeID improves identity at every degree of view change and scores higher than the baseline in 89--94\% of pairs in every group. The gain is largest under large view changes. Cross-view similarity is low for the baseline (about 0.35), and high similarity comes mostly from same-view, large faces.
 
\begin{figure*}[t]
  \centering
  \includegraphics[width=\linewidth]{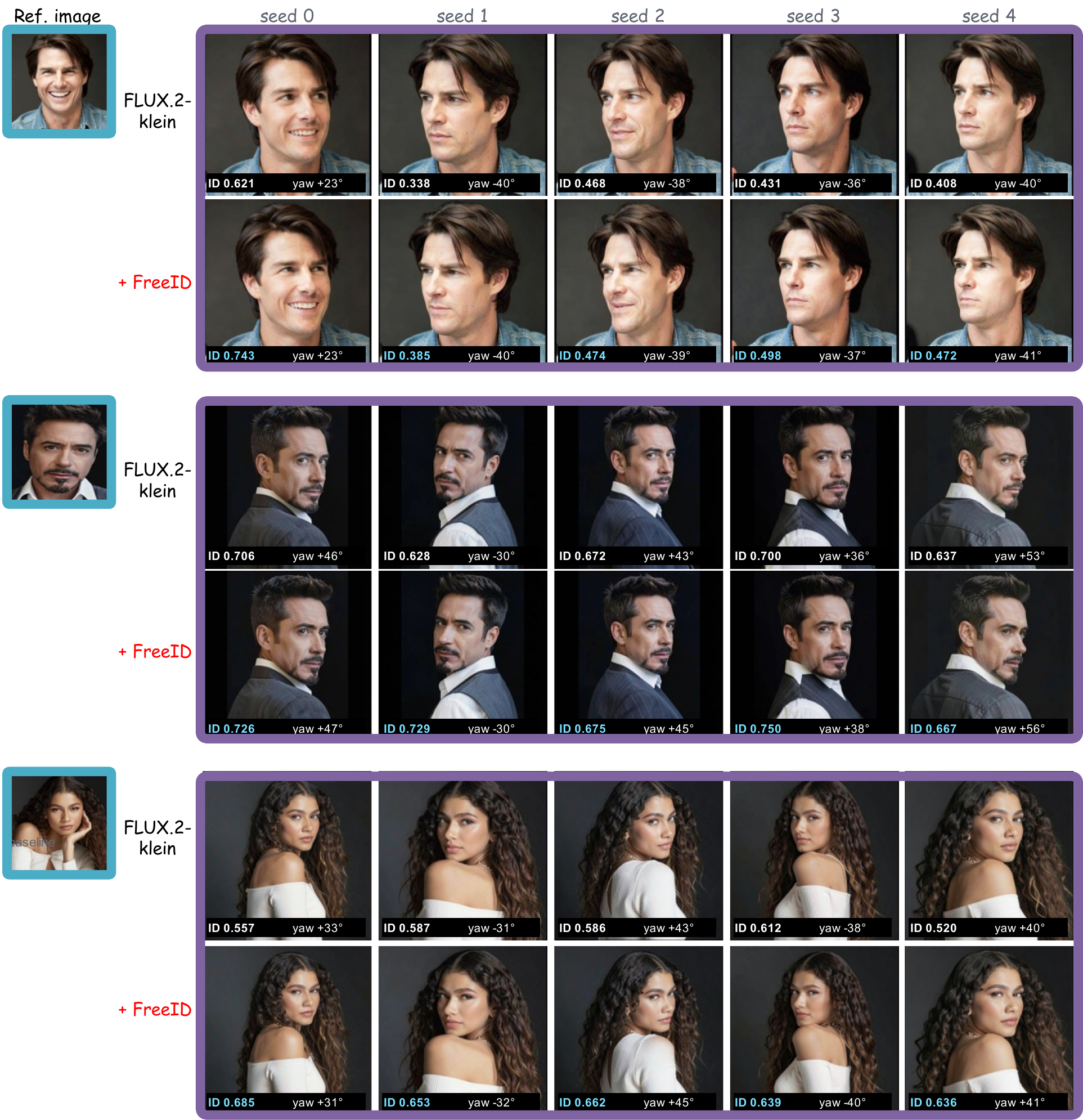}
  \caption{\textbf{Uncurated comparisons on FLUX.2-klein (three subjects × five seeds)}, annotated with InsightFace similarity and measured head yaw. FreeID improves identity in every pair, while the head yaw stays close to the baseline.}
  \label{fig:supp_uncurated}
\end{figure*}

Fig.~\ref{fig:supp_uncurated} shows uncurated cross-view results for three subjects and five seeds. FreeID improves identity in every pair, while the head yaw stays close to the baseline.

\begin{table}[t]
\centering
\caption{\textbf{Identity by view change.} FLUX.2-klein on 200 Unsplash identities $\times$ 10 prompts. View change is the head-yaw difference between the generated face and the reference. InsightFace similarity. 95\% confidence intervals are computed with an identity-level cluster bootstrap.}
\label{tab:supp_cross_view}
\small
\begin{tabular}{lcccc}
\toprule
View change (yaw) & \# Images & Baseline & + \textbf{FreeID} & $\Delta$ [95\% CI] \\
\midrule
$<$ 15$^\circ$ (same view)        & 1349 & 0.567 & \textbf{0.642} (+13\%) & +0.075 [0.072, 0.079] \\
15--30$^\circ$                    & 229  & 0.467 & \textbf{0.550} (+18\%) & +0.083 [0.073, 0.093] \\
30--45$^\circ$                    & 125  & 0.349 & \textbf{0.474} (+36\%) & +0.126 [0.110, 0.144] \\
$\geq$ 45$^\circ$ (cross-view)    & 297  & 0.347 & \textbf{0.436} (+25\%) & +0.088 [0.079, 0.098] \\
\bottomrule
\end{tabular}
\end{table}

\subsection{Identity--editability trade-off}
\label{supp:editability}

Fig.~\ref{fig:ablation_bias} shows the trade-off between identity and image quality as $\tau$ varies. Table~\ref{tab:supp_editability} measures editability over the same sweep, on 175 identities $\times$ 10 prompts with FLUX.2-klein. Edit success is the rate at which Qwen3-VL-8B judges the prompted edit (expression, action, viewpoint, or composition) as applied. Smile kept is how much of the baseline's smile remains for the ``laughing'' prompt, measured by mouth opening. Head turn is how far the head actually turns for the side-profile and three-quarter prompts.

At the default $\tau$, identity improves by 16\%, while edit success, smile, and head turn stay close to the baseline. CLIP-T is nearly unchanged at every $\tau$ (0.2255--0.2263). For 65 references with open-mouth smiles, the ``serious expression'' prompt closes the mouth as well as the baseline at every $\tau$. At larger $\tau$, the trade-off between identity and expression becomes visible, and $\tau$ controls this balance.

\begin{table}[t]
\centering
\caption{\textbf{Identity and editability across $\tau$.} FLUX.2-klein on 175 identities $\times$ 10 prompts per $\tau$.}
\label{tab:supp_editability}
\small
\begin{tabular}{ccccc}
\toprule
$\tau$ & InsightFace ($\uparrow$) & Edit success ($\uparrow$) & Smile kept ($\uparrow$) & Head turn \\
\midrule
0 (baseline)          & 0.509 & 95.5\% & 100\% & 45.1$^\circ$ \\
0.005                 & 0.554 (+9\%)  & 95.5\% & 99\% & 44.7$^\circ$ \\
0.01                  & 0.573 (+13\%) & 95.4\% & 98\% & 44.6$^\circ$ \\
\textbf{0.02 (default)} & \textbf{0.592 (+16\%)} & \textbf{95.3\%} & \textbf{96\%} & \textbf{44.6$^\circ$} \\
0.05                  & 0.610 (+20\%) & 94.7\% & 93\% & 44.6$^\circ$ \\
0.1                   & 0.614 (+21\%) & 94.4\% & 86\% & 44.4$^\circ$ \\
0.2                   & 0.585 (+15\%) & 94.2\% & 70\% & 43.6$^\circ$ \\
\bottomrule
\end{tabular}
\end{table}

\begingroup

\paragraph{Expression and Pose Controllability.}
Our evaluation (Appendix~\ref{supp:robustness})
includes two expression-related prompts
(\textit{laughing with joy} and \textit{serious expression}),
for which we separately report statistics across
200 identities (400 images). We further extended
the evaluation to 40 distinct identities with
10 expression-related prompts each (400 images).

\begin{table*}[t!]
    \centering
    \caption{{\textbf{Identity preservation under facial expression changes.}}
    Results on the expression-related subset of the original evaluation
    and an extended expression-focused evaluation.
    ``+ FreeID'' denotes the application of our method to the host model.}
    \label{tab:expression_results}
    \vspace{2mm}
    \begin{footnotesize}
    \begin{tabular}{llllll}
        \toprule
        \multirow{2}{*}{Evaluation}
        & \multirow{2}{*}{Method}
        & \multicolumn{2}{c}{Face similarity}
        & Image quality
        & Text alignment \\
        \cmidrule(lr){3-4}
        \cmidrule(lr){5-5}
        \cmidrule(lr){6-6}
        & & InsightFace ($\uparrow$)
        & AdaFace ($\uparrow$)
        & CLIP-IQA ($\uparrow$)
        & CLIP-T ($\uparrow$) \\
        \midrule
        \rowcolor{gray!20}
        \multirow{2}{*}{Original (400)}
        & Baseline
        & 0.553 & 0.524 & 0.532 & 0.225 \\
        & + \textbf{FreeID}
        & \textbf{0.626 (+13.2\%)}
        & \textbf{0.602 (+14.9\%)}
        & 0.523 (-1.7\%)
        & 0.222 (-1.3\%) \\
        \midrule
        \rowcolor{gray!20}
        \multirow{2}{*}{Extended (400)}
        & Baseline
        & 0.710 & 0.704 & 0.552 & 0.207 \\
        & + \textbf{FreeID}
        & \textbf{0.752 (+5.9\%)}
        & \textbf{0.745 (+5.9\%)}
        & 0.552 (0.0\%)
        & 0.203 (-1.6\%) \\
        \bottomrule
    \end{tabular}
    \end{footnotesize}
\end{table*}

\begin{figure*}[t]
  \centering
  \includegraphics[width=\linewidth]{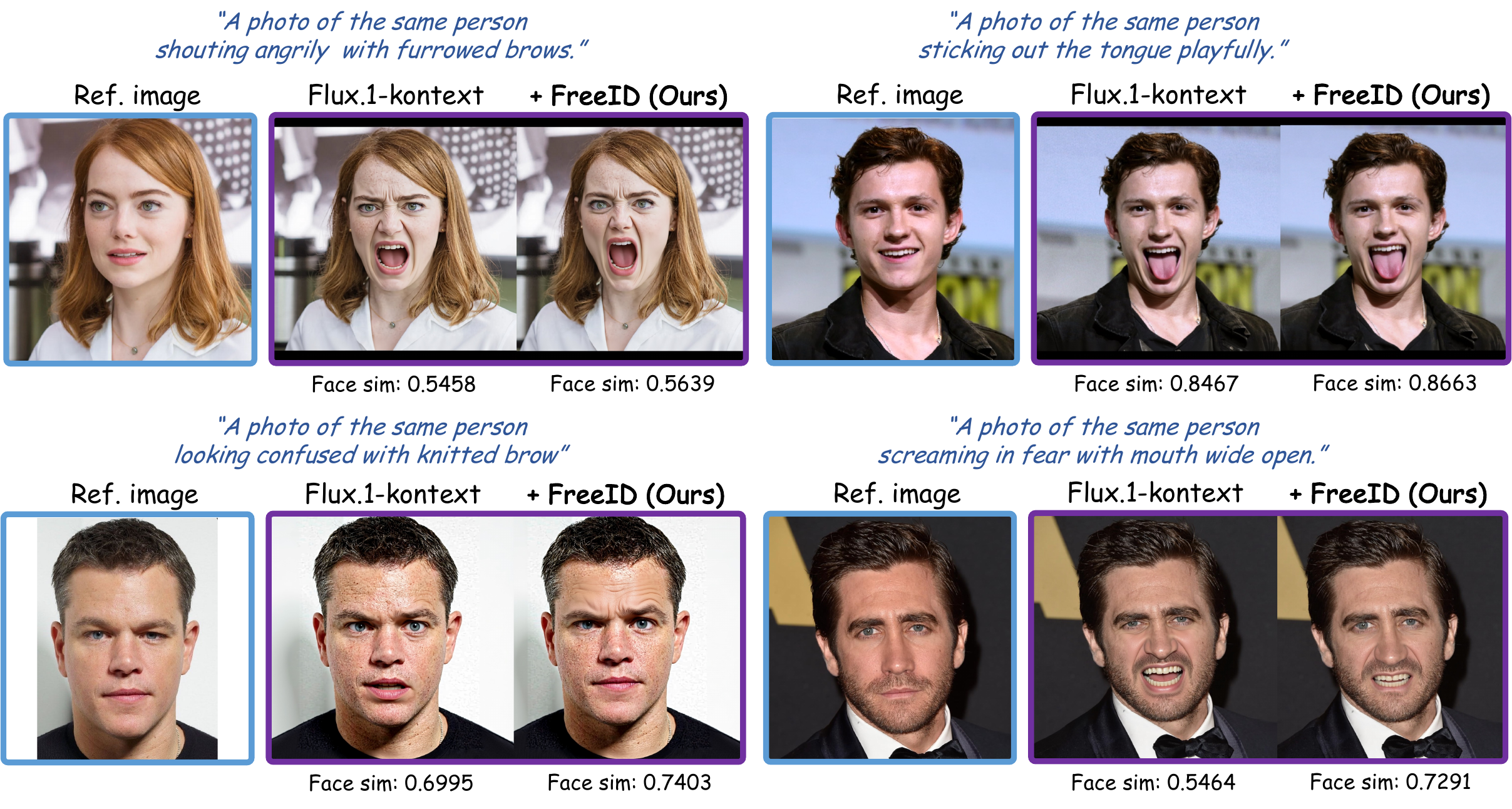}
  \caption{\textbf{Qualitative comparisons of facial expression changes on FLUX.1-Kontext.}
  FreeID preserves facial identity while following text instructions
  specifying different facial expressions from the reference image.}
  \label{fig:expression_results}
  \vspace{-0.3cm}
\end{figure*}

As shown in Table~\ref{tab:expression_results},
FreeID consistently improves identity preservation
under expression changes, while largely
maintaining image quality and text alignment.
Our adaptive bias selection (Sec.~\ref{sec:Adaptive bias selection})
explicitly bounds attention-output perturbations
through $\tau$, limiting excessive reference
conditioning that could restrict expression
or pose variations.

The additional qualitative results in
Fig.~\ref{fig:expression_results}
demonstrate that FreeID follows instructions
to change facial expressions while preserving
identity. Furthermore, Fig.~5 and
Figs.~A1--A5 illustrate successful identity
preservation under diverse viewpoint and pose
changes. Together, these results provide
further evidence that FreeID improves identity
preservation while retaining flexibility in
facial expressions and poses.

\endgroup

\begingroup

\subsection{Effectiveness on Weaker Base Models}
\label{app:weaker_backbones}

To further evaluate FreeID across image-conditioned generation models with varying identity preservation capabilities, we conducted additional experiments on OmniGen v1~\citep{xiao2025omnigen} and UNO (FLUX.1-dev-based)~\citep{wu2025less}, with UNO exhibiting substantially weaker baseline identity preservation than the backbones evaluated in the main paper. We used the same evaluation protocol with 250 generated images per dataset and model.

\begin{table*}[t!]
    \centering
    \caption{\textbf{Evaluation on weaker IT2I backbones.}
    Identity preservation, image quality, and text
    alignment on OmniGen v1 and UNO.
    ``+ FreeID'' denotes the application of our
    method to each base model.}
    \label{tab:weaker_backbones}
    \vspace{2mm}
    \begin{footnotesize}
    \begin{tabular}{lllll}
        \toprule
        \multirow{2}{*}{Model}
        & \multicolumn{2}{c}{Face similarity}
        & Image quality
        & Text alignment \\
        \cmidrule(lr){2-3}
        \cmidrule(lr){4-4}
        \cmidrule(lr){5-5}
        & InsightFace ($\uparrow$)
        & AdaFace ($\uparrow$)
        & CLIP-IQA ($\uparrow$)
        & CLIP-T ($\uparrow$) \\
        \midrule
        \multicolumn{5}{c}{\textbf{Dataset: Unsplash}} \\
        \midrule
        \rowcolor{gray!20}
        OmniGen v1
        & 0.564 & 0.553 & 0.580 & 0.224 \\
        + \textbf{FreeID}
        & \textbf{0.623 (+10.5\%)}
        & \textbf{0.621 (+12.3\%)}
        & 0.579 (-0.1\%)
        & 0.221 (-1.5\%) \\
        \midrule
        \rowcolor{gray!20}
        UNO
        & 0.344 & 0.317 & 0.514 & 0.223 \\
        + \textbf{FreeID}
        & \textbf{0.590 (+71.2\%)}
        & \textbf{0.571 (+80.2\%)}
        & 0.508 (-1.1\%)
        & 0.218 (-2.4\%) \\
        \midrule
        \multicolumn{5}{c}{\textbf{Dataset: CelebA-HQ}} \\
        \midrule
        \rowcolor{gray!20}
        OmniGen v1
        & 0.520 & 0.509 & 0.431 & 0.213 \\
        + \textbf{FreeID}
        & \textbf{0.578 (+11.1\%)}
        & \textbf{0.570 (+11.8\%)}
        & 0.398 (-7.7\%)
        & 0.210 (-1.6\%) \\
        \midrule
        \rowcolor{gray!20}
        UNO
        & 0.302 & 0.287 & 0.488 & 0.220 \\
        + \textbf{FreeID}
        & \textbf{0.550 (+82.5\%)}
        & \textbf{0.546 (+90.3\%)}
        & 0.485 (-0.6\%)
        & 0.214 (-2.6\%) \\
        \bottomrule
    \end{tabular}
    \end{footnotesize}
\end{table*}

As shown in Table~\ref{tab:weaker_backbones},
FreeID consistently improves identity preservation
on both weaker backbones, with particularly
substantial gains on UNO, which exhibits lower
baseline identity similarity. These results suggest
that FreeID can provide larger improvements
when the base model has limited identity
preservation capabilities, supporting its
generalizability across diverse IT2I architectures
and model generations. Qualitative comparisons in
Fig.~\ref{fig:weaker_backbones}
further illustrate improved identity preservation
on both weaker backbones.

\begin{figure*}[t]
    \centering
    \includegraphics[width=\linewidth]{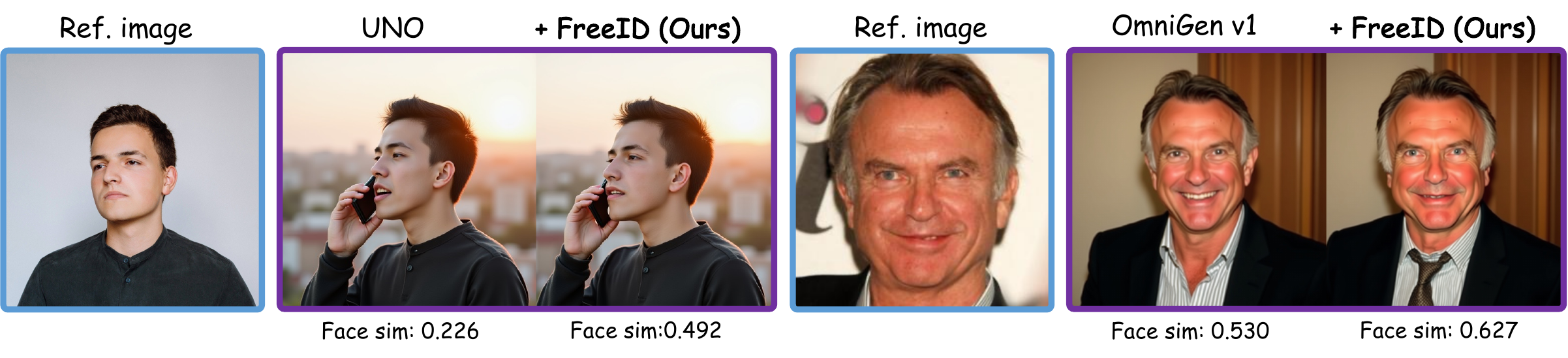}
    \caption{\textbf{Qualitative comparisons on weaker IT2I backbones.}
    Comparison of OmniGen v1 and UNO with and without FreeID.
    FreeID improves identity preservation even on backbones
    with relatively weak baseline identity preservation capabilities.}
    \label{fig:weaker_backbones}
\end{figure*}

\endgroup

\begingroup
\subsection{Evaluation on Multi-Identity Benchmarks}
\label{app:multiid_bench}

We evaluate FreeID on MultiID-Bench~\citep{xu2026withanyone} and MultiHuman-TestBench~\citep{borse2026multihuman}.
On MultiID-Bench (Table~\ref{tab:multiid_bench}), FreeID improves Sim(GT) and Sim(Ref) for FLUX.2-klein, UMO~\citep{cheng2025umo}, and InfiniteYou~\citep{jiang2025infiniteyou}, while CLIP-I and CLIP-T remain close to the baseline values.
On MultiHuman-TestBench (Table~\ref{tab:multihuman}), FreeID improves ID similarity for all three methods, while HPS remains close to the baseline values.

\begin{table}[h]

\centering
\caption{\textbf{Evaluation on MultiID-Bench.} 433 cases: 206 single-person, 194 two-person, 19 three-person, and 14 four-person. Bold marks the higher identity similarity in each pair. Sim(GT) and Sim(Ref) are ArcFace cosine similarities between the generated face and the ground-truth face or the reference face, respectively.}
\label{tab:multiid_bench}
\begin{tabular}{lcccc}
\toprule
Method & Sim(GT) ($\uparrow$) & Sim(Ref) ($\uparrow$) & CLIP-I ($\uparrow$) & CLIP-T ($\uparrow$) \\
\midrule
\rowcolor{gray!20}
FLUX.2-klein & 0.219 & 0.309 & 0.749 & 0.329 \\
+ \textbf{FreeID} & \textbf{0.281} & \textbf{0.401} & 0.757 & 0.328 \\
\rowcolor{gray!20}
UMO & 0.309 & 0.472 & 0.745 & 0.317 \\
+ \textbf{FreeID} & \textbf{0.342} & \textbf{0.528} & 0.749 & 0.317 \\
\rowcolor{gray!20}
InfiniteYou & 0.270 & 0.396 & 0.721 & 0.331 \\
+ \textbf{FreeID} & \textbf{0.274} & \textbf{0.403} & 0.722 & 0.331 \\
\bottomrule
\end{tabular}
\end{table}

\begin{table}[h]

\centering
\caption{\textbf{Evaluation on MultiHuman-TestBench.} Results are averaged over a fixed 500-case subset with 100 cases each for one to five people. The single-person group contains 100 Simple cases; each remaining group contains 80 Simple and 20 Complex cases. Bold marks the higher ID similarity in each pair. ID similarity is the ArcFace cosine similarity between reference and generated faces. HPS is the Human Preference Score.}
\label{tab:multihuman}
\begin{tabular}{lcc}
\toprule
Method & ID similarity ($\uparrow$) & HPS ($\uparrow$) \\
\midrule
\rowcolor{gray!20}
FLUX.2-klein & 0.270 & 0.305 \\
+ \textbf{FreeID} & \textbf{0.323} & 0.304 \\
\rowcolor{gray!20}
UMO & 0.282 & 0.261 \\
+ \textbf{FreeID} & \textbf{0.323} & 0.259 \\
\rowcolor{gray!20}
InfiniteYou & 0.189 & 0.312 \\
+ \textbf{FreeID} & \textbf{0.191} & 0.312 \\
\bottomrule
\end{tabular}
\end{table}

\subsection{Evaluation of Additional Models on Unsplash and CelebA-HQ}
\label{app:additional_models}

We apply FreeID to the image editing models Qwen-Image-Edit~\citep{wu2025qwen} and FLUX.1-Kontext~\citep{labs2025flux}, and to the adapter-based methods InfiniteYou~\citep{jiang2025infiniteyou} and UMO~\citep{cheng2025umo}, using the same setup as Table~\ref{tab:main_results}.
As shown in Table~\ref{tab:additional_models}, FreeID improves InsightFace and AdaFace for all four on both datasets without additional training.

\begin{table}[h]

\centering
\caption{\textbf{Evaluation on additional models.} Each dataset contains 25 reference identities with 10 prompts per identity (250 images per configuration). Bold marks the higher face similarity in each pair.}
\label{tab:additional_models}
\begin{tabular}{lcccc}
\toprule
Model & InsightFace ($\uparrow$) & AdaFace ($\uparrow$) & CLIP-IQA ($\uparrow$) & CLIP-T ($\uparrow$) \\
\midrule
\multicolumn{5}{c}{\textbf{Dataset: Unsplash}} \\
\midrule
\rowcolor{gray!20}
Qwen-Image-Edit & 0.658 & 0.640 & 0.540 & 0.234 \\
+ \textbf{FreeID} & \textbf{0.717} & \textbf{0.702} & 0.533 & 0.233 \\
\rowcolor{gray!20}
FLUX.1-Kontext & 0.754 & 0.744 & 0.666 & 0.231 \\
+ \textbf{FreeID} & \textbf{0.802} & \textbf{0.794} & 0.658 & 0.232 \\
\rowcolor{gray!20}
InfiniteYou & 0.644 & 0.626 & 0.522 & 0.241 \\
+ \textbf{FreeID} & \textbf{0.650} & \textbf{0.633} & 0.522 & 0.241 \\
\rowcolor{gray!20}
UMO & 0.616 & 0.583 & 0.552 & 0.218 \\
+ \textbf{FreeID} & \textbf{0.670} & \textbf{0.637} & 0.551 & 0.218 \\
\midrule
\multicolumn{5}{c}{\textbf{Dataset: CelebA-HQ}} \\
\midrule
\rowcolor{gray!20}
Qwen-Image-Edit & 0.557 & 0.536 & 0.485 & 0.234 \\
+ \textbf{FreeID} & \textbf{0.667} & \textbf{0.645} & 0.474 & 0.234 \\
\rowcolor{gray!20}
FLUX.1-Kontext & 0.738 & 0.737 & 0.461 & 0.224 \\
+ \textbf{FreeID} & \textbf{0.807} & \textbf{0.808} & 0.440 & 0.224 \\
\rowcolor{gray!20}
InfiniteYou & 0.590 & 0.580 & 0.533 & 0.233 \\
+ \textbf{FreeID} & \textbf{0.595} & \textbf{0.586} & 0.533 & 0.232 \\
\rowcolor{gray!20}
UMO & 0.593 & 0.574 & 0.538 & 0.216 \\
+ \textbf{FreeID} & \textbf{0.642} & \textbf{0.623} & 0.536 & 0.216 \\
\bottomrule
\end{tabular}
\end{table}

\endgroup

\section{Additional analysis and visualization}
\label{supp:analysis}
 
\subsection{Adaptive bias selection visualization}
\label{supp:bias_vis}
 
\begin{figure*}[h]
    \centering
    \includegraphics[width=0.95\linewidth]{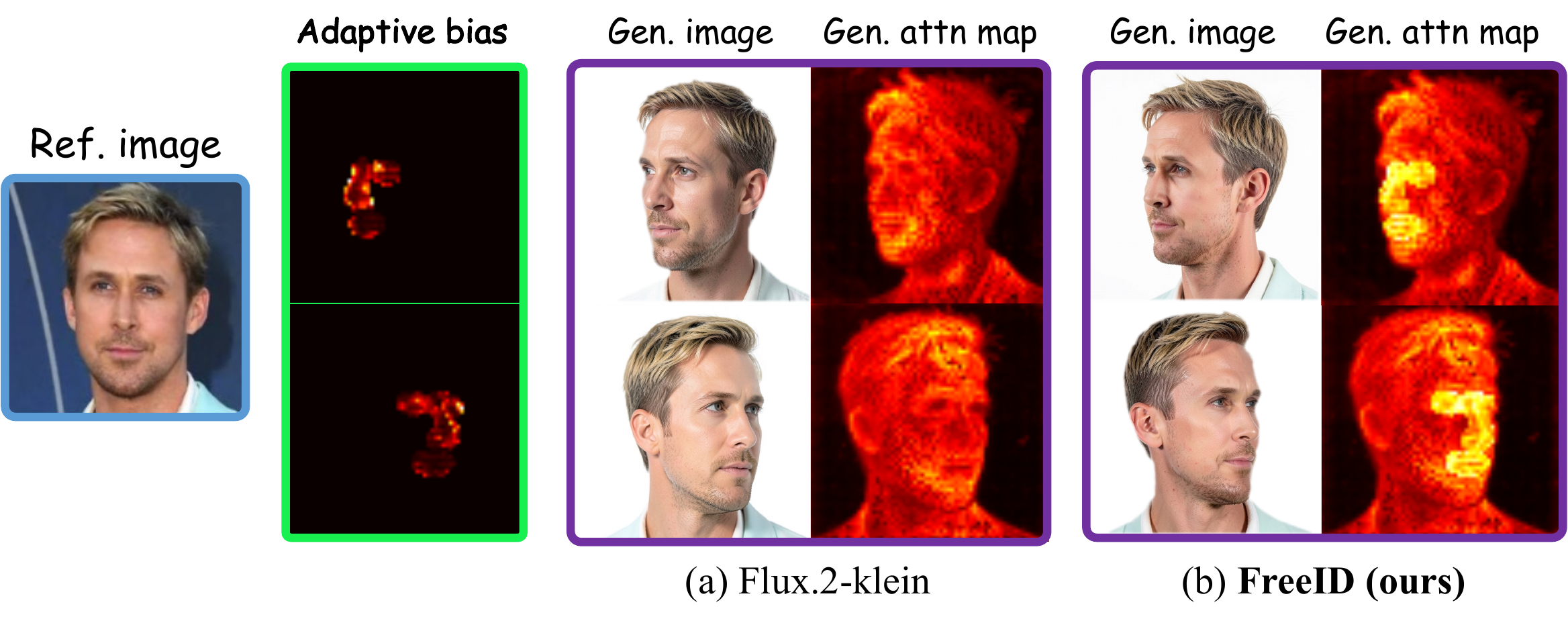}
    \caption{\textbf{Adaptive attention bias visualization.} The base IT2I model often focuses on peripheral regions such as clothing and hair, whereas FreeID selectively strengthens attention to identity-relevant facial keypoints while preserving the underlying generation behavior.}
    \vspace{-0.3cm}
    \label{fig:supp_adaptive_bias}
\end{figure*}

Fig.~\ref{fig:supp_adaptive_bias} visualizes how the adaptive attention bias changes the generation-side attention map. As shown in Fig.~\ref{fig:supp_adaptive_bias}(a), the attention is often dominated by peripheral regions such as clothing and hair, while identity-critical facial keypoints such as the eyes, nose, and mouth receive relatively weaker attention. This attention imbalance weakens identity preservation, especially for fine-grained facial details.

As shown in Fig.~\ref{fig:supp_adaptive_bias}(b), FreeID addresses this imbalance by applying adaptive bias only to selected generated tokens associated with identity-relevant facial keypoints. The bias magnitude is adaptively determined for each token by bounding the attention-output drift caused by bias injection. This adaptive bias allows FreeID to strengthen identity-relevant facial attention while limiting excessive perturbation of the attention output, thereby preserving the overall generation behavior of the underlying IT2I backbone.

\subsection{Attention pattern analysis}
\label{supp:attention_analysis}
\subsubsection{Analysis protocol}
We provide additional details on the attention pattern analysis reported in Sec.~\ref{sec:analysis}.
We evaluate 10 reference images from the Unsplash subset with 5 prompts, resulting in 50 samples in total. For each generated image, we construct three disjoint masks at the token resolution:\emph{face}, \emph{peripheral}, and \emph{background} as visualized in ~\ref{fig:supp_attn_analysis}. The face region is obtained with InsightFace~\citep{insightface}, peripheral region as the SAM~\citep{kirillov2023segment} person mask minus the face, and background as the complement.

Let $Z$ denote the generation tokens and $I$ denote the reference-image tokens.
We first compute the attention map $\mathbf{A}=\operatorname{softmax}_{\mathrm{key}}(\mathbf{S})$ over the full key sequence $[T,I,Z]$, and use its reference-token slice $\mathbf{A}^{I}\in\mathbb{R}^{N_Z\times N_I}$. For each generation token $z$, we define the \emph{reference-attention mass} and \emph{reference-attention entropy} as
\[
A_z = \sum_{i\in I} \mathbf{A}^{I}_{z,i},
\qquad
H_z = -\sum_{i\in I} q_{z,i}\log q_{z,i},
\quad
q_{z,i} = \frac{\mathbf{A}^{I}_{z,i}}{\sum_{j\in I}\mathbf{A}^{I}_{z,j}}.
\]
Here, $A_z$ measures how much of the generation token's attention is assigned to reference tokens, while $H_z$ measures how selectively this reference attention is distributed over reference tokens.

Since absolute attention magnitudes vary across samples, we normalize the reference-attention mass and entropy as
\[
\tilde{A}_z = \frac{A_z}{\bar{A}},
\qquad
\tilde{H}_z = \frac{H_z}{\log N_I},
\]
where $\bar{A}$ is the mean of $A_z$ over all generation tokens in the sample.

For each sample $s$ and region $\rho$, we compute the region-level means $\tilde{A}^{(s)}_{\rho}$ and $\tilde{H}^{(s)}_{\rho}$ by averaging over generation tokens inside the region.
We then average these region-level values across all samples, yielding the per-sample-normalized, region-averaged quantities.

\subsubsection{Analysis results}

\begin{figure*}[t]
    \centering
    \includegraphics[width=\linewidth]{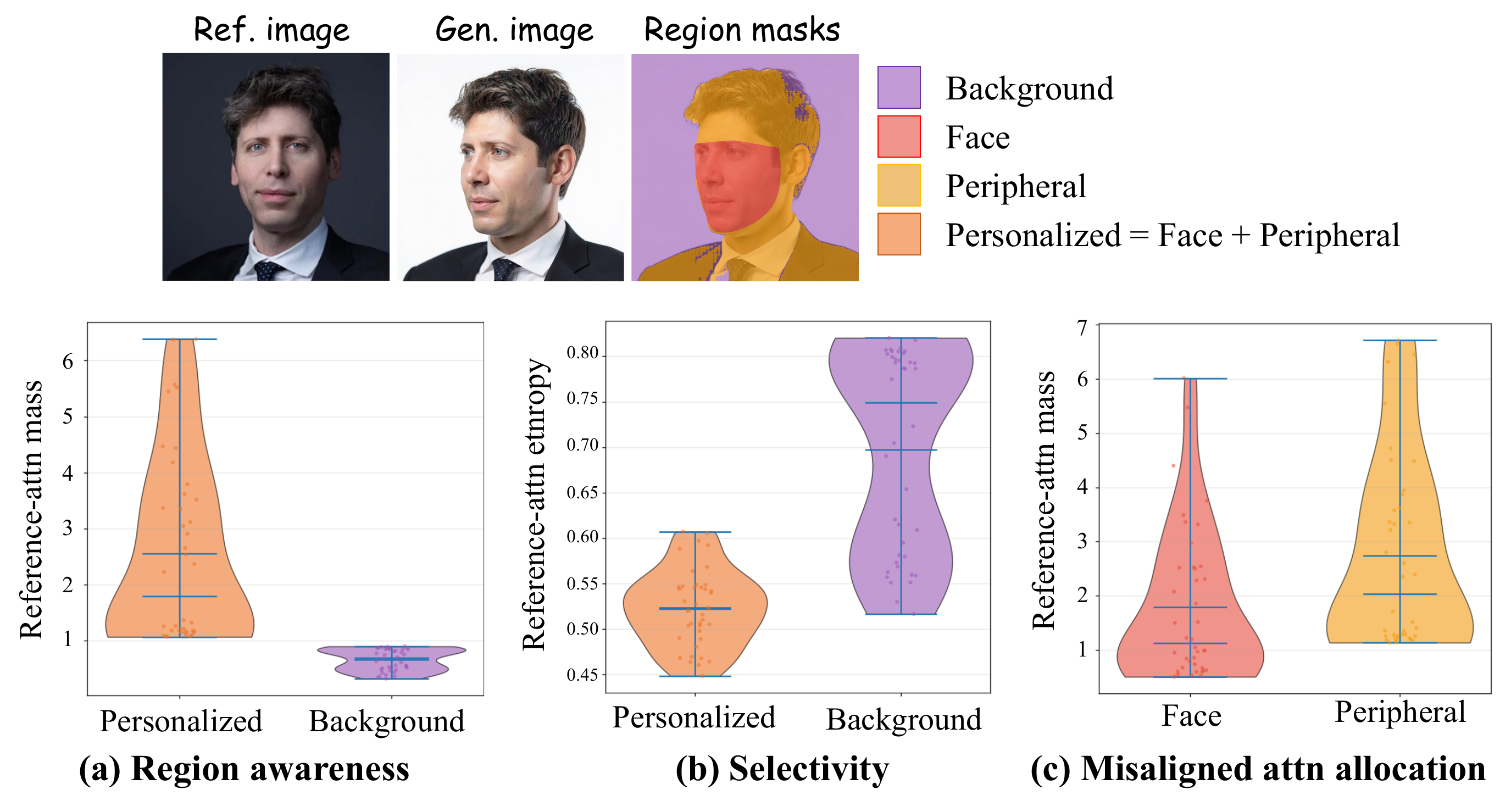}
    \caption{\textbf{Reference-attention patterns across regions.}
        (a) Personalized tokens draw $\sim$$4\times$ more reference-attention mass than background tokens.
        (b) Personalized tokens also have lower reference-attention entropy, concentrating on a smaller set of reference tokens.
        (c) Within the personalized region, the peripheral receives more reference attention than the face, revealing a misalignment with identity-defining structure.}
    \vspace{-0.3cm}
    \label{fig:supp_attn_analysis}
\end{figure*}

Across the 50 samples, three consistent patterns emerge, visualized in Fig.~\ref{fig:supp_attn_analysis}.

\noindent\textbf{(a) Personalized regions rely more on the reference.}
The reference-attention mass $\tilde{A}$ is higher in the personalized region than in the background ($\tilde{A}_{\text{pers}} = 2.56$ vs.\ $\tilde{A}_{\text{bg}} = 0.66$, $\sim$$4\times$ ratio). This indicates that personalized tokens draw a much larger share of their attention from reference-image tokens than background tokens do, confirming that personalization is carried predominantly by the reference-attention pathway rather than text- or self-attention.

\noindent\textbf{(b) The reliance is selectively distributed.}
The reference-attention entropy $\tilde{H}$ is lower in the personalized region than in the background ($\tilde{H}_{\text{pers}} = 0.52$ vs.\ $\tilde{H}_{\text{bg}} = 0.70$). Beyond merely attending more to the reference, personalized tokens concentrate that attention on a smaller subset of reference tokens, suggesting an explicit token-to-token correspondence between the generated subject and the reference identity.

\noindent\textbf{(c) Within the personalized region, the allocation is misaligned with identity.}
Decomposing the personalized region into face and peripheral region reveals that the peripheral region receives noticeably more reference attention than the face ($\tilde{A}_{\text{peri}} = 2.73$ vs.\ $\tilde{A}_{\text{face}} = 1.78$). This is misaligned with identity-defining structure: the face, which carries the strongest identity cues, ends up with the smaller share of reference attention. This imbalance motivates the face-targeted attention reweighting introduced in Sec.~\ref{sec:method}.

\subsection{Attention allocation under view change}
\label{supp:attn_view}

We test whether the imbalance of Sec.~\ref{sec:IT2I_doesnt_know} is linked to cross-view failure, on 1,750 paired generations (175 identities $\times$ 10 prompts, same seeds, FLUX.2-klein). The face share is how much of the generated face's attention to the reference image goes to the reference face, measured at the matching block and averaged over the steps where the bias is applied.

Beyond 45$^\circ$, the baseline's face share drops, and FreeID raises it above the same-view baseline level (Table~\ref{tab:supp_attn_view}). Table~\ref{tab:supp_attn_corr} compares samples of the same person, prompt, and face size. A larger view change goes with a smaller face share, a smaller face share goes with lower identity even at the same view, and pairs with a larger attention gain from FreeID show a larger identity gain. All three 95\% confidence intervals exclude zero.

\begin{table}[t]
\centering
\caption{\textbf{Face share by view change.} FLUX.2-klein on 175 identities $\times$ 10 prompts. InsightFace by view change is in Table~\ref{tab:supp_cross_view}.}
\label{tab:supp_attn_view}
\small
\begin{tabular}{lccc}
\toprule
\multirow{2}{*}{View change (yaw)} & \multirow{2}{*}{\# Images} & \multicolumn{2}{c}{Face share} \\
\cmidrule(lr){3-4}
 & & Baseline & + \textbf{FreeID} \\
\midrule
$<$ 15$^\circ$ (same view)       & 1190 & 0.72 & \textbf{0.83} \\
15--30$^\circ$                   & 197  & 0.73 & \textbf{0.85} \\
30--45$^\circ$                   & 104  & 0.73 & \textbf{0.91} \\
$\geq$ 45$^\circ$ (cross-view)   & 259  & 0.62 & \textbf{0.83} \\
\bottomrule
\end{tabular}
\end{table}

\begin{table}[t]
\centering
\caption{\textbf{Correlations between face share, view change, and identity.} Each correlation compares samples of the same person, prompt, and face size. 95\% confidence intervals are computed with an identity-level bootstrap.}
\label{tab:supp_attn_corr}
\small
\begin{tabular}{lc>{\raggedright\arraybackslash}p{0.32\linewidth}}
\toprule
Relationship & $r$ [95\% CI] & Meaning \\
\midrule
Face share $\leftrightarrow$ view change & $-0.32$ [$-0.40$, $-0.24$] & The more the head turns, the less attention goes to the face \\
\makecell[l]{Face share $\leftrightarrow$ InsightFace\\(view also controlled)} & $+0.33$ [0.27, 0.37] & Less face attention, lower identity \\
FreeID's $\Delta$ face share $\leftrightarrow$ $\Delta$ InsightFace & $+0.29$ [0.23, 0.35] & A larger attention gain goes with a larger identity gain \\
\bottomrule
\end{tabular}
\end{table}

\begingroup
\subsection{Reference Capability and Attention Correspondence}
\label{app:reference_correspondence}

To investigate the relationship between reference
capability and generation--reference attention
correspondence, we evaluated six open-weight
IT2I models spanning different levels of identity
preservation capability. We evaluated 10 identities
with five prompts each (50 images per model),
using the same reference images and prompts
for the baseline and FreeID. We measure
\textit{part correspondence} as the fraction of
attention from generated facial tokens (eyes,
nose, and mouth) directed toward their
corresponding reference regions.

\begin{table*}[t!]
    \centering
    \caption{\textbf{Reference capability and attention
    correspondence across IT2I backbones.}
    Baseline InsightFace measures identity similarity
    without FreeID. Part correspondence is reported
    before and after FreeID. Intra-model $\rho$ denotes
    the Spearman correlation between part correspondence
    and identity similarity across generated images
    within each model. $\Delta$ InsightFace denotes
    the absolute improvement after applying FreeID.}
    \label{tab:reference_correspondence}
    \vspace{2mm}
    \begin{footnotesize}
    \begin{tabular}{lcccc}
        \toprule
        Model
        & Baseline InsightFace ($\uparrow$)
        & Part correspondence ($\uparrow$)
        & Intra-model $\rho$
        & $\Delta$ InsightFace ($\uparrow$) \\
        \midrule
        UNO
        & 0.338
        & 0.711 $\rightarrow$ 0.786
        & +0.61 & +0.242 \\
        FLUX.2-klein
        & 0.445
        & 0.779 $\rightarrow$ 0.810
        & +0.30 & +0.108 \\
        OmniGen
        & 0.572
        & 0.471 $\rightarrow$ 0.606
        & +0.27 & +0.055 \\
        LongCat
        & 0.592
        & 0.706 $\rightarrow$ 0.721
        & +0.44 & +0.070 \\
        FLUX.2-dev
        & 0.645
        & 0.783 $\rightarrow$ 0.814
        & +0.54 & +0.036 \\
        FLUX.1-Kontext
        & 0.786
        & 0.900 $\rightarrow$ 0.914
        & +0.60 & +0.035 \\
        \bottomrule
    \end{tabular}
    \end{footnotesize}
\end{table*}

As shown in Table~\ref{tab:reference_correspondence},
we observe a positive inter-model trend between
reference capability and attention correspondence,
although the relationship is not strictly monotonic
across architectures. At the intra-model level,
higher correspondence is consistently associated
with better identity preservation
(pooled Spearman $\rho=0.46$, $p<10^{-15}$).
Furthermore, FreeID improves both correspondence
and identity similarity across the evaluated
backbones, supporting its effectiveness across
varying levels of reference capability.

\endgroup

\section{Limitations}
\label{supp:limitations}



\begin{table}[!t]
\centering
\small
\caption{End to end inference cost on a single NVIDIA A100 GPU.}
\label{tab:inference_cost}
\begin{tabular}{lccc}
    \toprule
    Model & Latency (s) & TFLOPs & Memory (GB) \\
    \midrule
    FLUX.2-klein                  & 1.32  & 155.0  & 21.5 \\
    + \textbf{FreeID}       & 1.53  & 177.8  & 21.5 \\
    FLUX.2-dev                    & 53.96 & 8727.6 & 44.9 \\
    + \textbf{FreeID}       & 60.89 & 9729.6 & 44.9 \\
    LongCat-Image-Edit-Turbo      & 4.82  & 521.8  & 29.7 \\
    + \textbf{FreeID}       & 5.68  & 540.9  & 29.7 \\
    \bottomrule
\end{tabular}%
\end{table}

\paragraph{Inference cost.}
\label{sec:wall_clock_cost}

We measure end to end inference latency on a single NVIDIA A100 80GB GPU using the same generation settings as the main experiments. Each measurement is averaged over 10 timed runs following 3 warmup runs. Table~\ref{tab:inference_cost} reports latency, computational cost, and peak memory consumption for each backbone.

Across the three backbones, FreeID increases latency by 15.5 percent on average, compared with an average TFLOP increase of 10.0 percent. The difference reflects runtime operations that are not fully represented by FLOP counts, including attention map extraction, token matching and selection, mask construction, and bias application. The difference is small for the two FLUX backbones and larger for LongCat-Image-Edit-Turbo, indicating that the realized overhead also depends on the backbone implementation. Peak memory consumption remains unchanged at the reported precision for all three backbones.

\paragraph{Applicability to other IT2I architectures.}
FreeID requires reference image tokens to be explicitly present as a distinct subsequence within the unified attention sequence, as in Eq.~\ref{eq:it2i}. However, some models encode the reference image via a separate VLM or MLLM before passing an abstract representation to a diffusion decoder~\citep{liu2025step1x, glm-image}, leaving no identifiable reference token indices in the DiT attention matrix at generation time. Autoregressive image generation models~\citep{cao2025hunyuanimage} likewise fall outside the DiT framework assumed by FreeID. Extending our approach to these architectures remains future work. FreeID also requires access to the model's attention computation, so it cannot be applied to closed-source models that are available only through an image-generation API~\citep{gptimage, nanobanana}.

\section{Broader Impacts}
\label{supp:broader_impacts}

\paragraph{Positive impacts.}
FreeID improves identity preservation in image-conditioned text-to-image and image-to-video generation without per-subject training or additional model parameters. This can benefit consent-based creative applications, including personalized photo editing, avatar generation, virtual content creation, and controllable media production. Because the method is training-free, it can also reduce the computational cost and repeated data collection required by per-subject fine-tuning approaches.

\paragraph{Potential negative impacts.}
The same capability may be misused to generate non-consensual identity-preserving images or videos, including impersonation, fake profiles, harassment, fraud, or misleading media. This risk is particularly relevant because FreeID can operate from a single reference image, which may be obtained from publicly available photos. The method may also inherit privacy, fairness, and safety limitations from the underlying generative model and from the face detection or recognition components used to localize identity-relevant regions. For example, identity preservation quality may vary across image quality, pose, occlusion, lighting, or demographic groups, potentially leading to uneven performance or unintended identity drift.

\paragraph{Responsible use.}
FreeID should be used only for consent-based personalization and benign creative applications. We encourage future work on stronger identity-consent mechanisms, demographic robustness analysis, and detection/provenance tools for identity-preserving generated media.

\bibliography{iclr2027_conference}

@inproceedings{rombach2022high,
  title={High-resolution image synthesis with latent diffusion models},
  author={Rombach, Robin and Blattmann, Andreas and Lorenz, Dominik and Esser, Patrick and Ommer, Bj{\"o}rn},
  booktitle={CVPR},
  year={2022}
}

@inproceedings{esser2024scaling,
  title={Scaling rectified flow transformers for high-resolution image synthesis},
  author={Esser, Patrick and Kulal, Sumith and Blattmann, Andreas and Entezari, Rahim and M{\"u}ller, Jonas and Saini, Harry and Levi, Yam and Lorenz, Dominik and Sauer, Axel and Boesel, Frederic and others},
  booktitle={ICML},
  year={2024}
}

@article{wu2025qwen,
  title={Qwen-image technical report},
  author={Wu, Chenfei and Li, Jiahao and Zhou, Jingren and Lin, Junyang and Gao, Kaiyuan and Yan, Kun and Yin, Sheng-ming and Bai, Shuai and Xu, Xiao and Chen, Yilei and others},
  journal={arXiv preprint arXiv:2508.02324},
  year={2025}
}

@article{cao2025hunyuanimage,
  title={Hunyuanimage 3.0 technical report},
  author={Cao, Siyu and Chen, Hangting and Chen, Peng and Cheng, Yiji and Cui, Yutao and Deng, Xinchi and Dong, Ying and Gong, Kipper and Gu, Tianpeng and Gu, Xiusen and others},
  journal={arXiv preprint arXiv:2509.23951},
  year={2025}
}

@inproceedings{xie2025sana,
  title={SANA: Efficient high-resolution text-to-image synthesis with linear diffusion transformers},
  author={Xie, Enze and Chen, Junsong and Chen, Junyu and Cai, Han and Tang, Haotian and Lin, Yujun and Zhang, Zhekai and Li, Muyang and Zhu, Ligeng and Lu, Yao and others},
  booktitle={ICLR},
  year={2025}
}

@misc{black2024flux,
  author = {{Black Forest Labs}},
  title = {{FLUX.1}},
  howpublished = {\url{https://github.com/black-forest-labs/flux}},
  year = {2024}
}

@misc{black2025flux2,
  author = {{Black Forest Labs}},
  title = {{FLUX.2}},
  howpublished = {\url{https://github.com/black-forest-labs/flux2}},
  year = {2025}
}

@inproceedings{gu2023mix,
  title={Mix-of-show: Decentralized low-rank adaptation for multi-concept customization of diffusion models},
  author={Gu, Yuchao and Wang, Xintao and Wu, Jay Zhangjie and Shi, Yujun and Chen, Yunpeng and Fan, Zihan and Xiao, Wuyou and Zhao, Rui and Chang, Shuning and Wu, Weijia and others},
  booktitle={NeurIPS},
  year={2023}
}

@inproceedings{kumari2023multi,
  title={Multi-concept customization of text-to-image diffusion},
  author={Kumari, Nupur and Zhang, Bingliang and Zhang, Richard and Shechtman, Eli and Zhu, Jun-Yan},
  booktitle={CVPR},
  year={2023}
}

@inproceedings{galimage,
  title={An Image is Worth One Word: Personalizing Text-to-Image Generation using Textual Inversion},
  author={Gal, Rinon and Alaluf, Yuval and Atzmon, Yuval and Patashnik, Or and Bermano, Amit Haim and Chechik, Gal and Cohen-Or, Daniel},
  booktitle={ICLR},
  year={2023}
}

@inproceedings{liu2023cones,
  title={Cones: concept neurons in diffusion models for customized generation},
  author={Liu, Zhiheng and Feng, Ruili and Zhu, Kai and Zhang, Yifei and Zheng, Kecheng and Liu, Yu and Zhao, Deli and Zhou, Jingren and Cao, Yang},
  booktitle={ICML},
  year={2023}
}

@inproceedings{ruiz2023dreambooth,
  title={Dreambooth: Fine tuning text-to-image diffusion models for subject-driven generation},
  author={Ruiz, Nataniel and Li, Yuanzhen and Jampani, Varun and Pritch, Yael and Rubinstein, Michael and Aberman, Kfir},
  booktitle={CVPR},
  year={2023}
}

@inproceedings{shah2024ziplora,
  title={Ziplora: Any subject in any style by effectively merging loras},
  author={Shah, Viraj and Ruiz, Nataniel and Cole, Forrester and Lu, Erika and Lazebnik, Svetlana and Li, Yuanzhen and Jampani, Varun},
  booktitle={ECCV},
  year={2024}
}

@inproceedings{zhu2025multibooth,
  title={Multibooth: Towards generating all your concepts in an image from text},
  author={Zhu, Chenyang and Li, Kai and Ma, Yue and He, Chunming and Li, Xiu},
  booktitle={AAAI},
  year={2025}
}

@article{ye2023ip,
  title={Ip-adapter: Text compatible image prompt adapter for text-to-image diffusion models},
  author={Ye, Hu and Zhang, Jun and Liu, Sibo and Han, Xiao and Yang, Wei},
  journal={arXiv preprint arXiv:2308.06721},
  year={2023}
}

@inproceedings{tan2025ominicontrol,
  title={Ominicontrol: Minimal and universal control for diffusion transformer},
  author={Tan, Zhenxiong and Liu, Songhua and Yang, Xingyi and Xue, Qiaochu and Wang, Xinchao},
  booktitle={ICCV},
  year={2025}
}

@article{wang2024instantid,
  title={Instantid: Zero-shot identity-preserving generation in seconds},
  author={Wang, Qixun and Bai, Xu and Wang, Haofan and Qin, Zekui and Chen, Anthony and Li, Huaxia and Tang, Xu and Hu, Yao},
  journal={arXiv preprint arXiv:2401.07519},
  year={2024}
}

@inproceedings{chen2024anydoor,
  title={Anydoor: Zero-shot object-level image customization},
  author={Chen, Xi and Huang, Lianghua and Liu, Yu and Shen, Yujun and Zhao, Deli and Zhao, Hengshuang},
  booktitle={CVPR},
  year={2024}
}

@inproceedings{li2024photomaker,
  title={Photomaker: Customizing realistic human photos via stacked id embedding},
  author={Li, Zhen and Cao, Mingdeng and Wang, Xintao and Qi, Zhongang and Cheng, Ming-Ming and Shan, Ying},
  booktitle={CVPR},
  year={2024}
}

@inproceedings{li2023blip,
  title={Blip-diffusion: Pre-trained subject representation for controllable text-to-image generation and editing},
  author={Li, Dongxu and Li, Junnan and Hoi, Steven},
  booktitle={NeurIPS},
  year={2023}
}

@inproceedings{zhang2024ssr,
  title={Ssr-encoder: Encoding selective subject representation for subject-driven generation},
  author={Zhang, Yuxuan and Song, Yiren and Liu, Jiaming and Wang, Rui and Yu, Jinpeng and Tang, Hao and Li, Huaxia and Tang, Xu and Hu, Yao and Pan, Han and others},
  booktitle={CVPR},
  year={2024}
}

@inproceedings{guo2024pulid,
  title={Pulid: Pure and lightning id customization via contrastive alignment},
  author={Guo, Zinan and Wu, Yanze and Chen, Zhuowei and Chen, Lang and Zhang, Peng and He, Qian},
  booktitle={NeurIPS},
  year={2024}
}

@article{zhang2024flashface,
  title={Flashface: Human image personalization with high-fidelity identity preservation},
  author={Zhang, Shilong and Huang, Lianghua and Chen, Xi and Zhang, Yifei and Wu, Zhi-Fan and Feng, Yutong and Wang, Wei and Shen, Yujun and Liu, Yu and Luo, Ping},
  journal={arXiv preprint arXiv:2403.17008},
  year={2024}
}

@inproceedings{wangms,
  title={MS-Diffusion: Multi-subject Zero-shot Image Personalization with Layout Guidance},
  author={Wang, Xierui and Fu, Siming and Huang, Qihan and He, Wanggui and Jiang, Hao},
  booktitle={ICLR},
  year={2025}
}

@inproceedings{tewel2024training,
  title={Training-free consistent text-to-image generation},
  author={Tewel, Yoad and Kaduri, Omri and Gal, Rinon and Kasten, Yoni and Wolf, Lior and Chechik, Gal and Atzmon, Yuval},
  booktitle={ACM TOG},
  year={2024}
}

@inproceedings{kwontweediemix,
  title={TweedieMix: Improving Multi-Concept Fusion for Diffusion-based Image/Video Generation},
  author={Kwon, Gihyun and Ye, Jong Chul},
  booktitle={ICLR},
  year={2025}
}

@inproceedings{shin2025large,
  title={Large-scale text-to-image model with inpainting is a zero-shot subject-driven image generator},
  author={Shin, Chaehun and Choi, Jooyoung and Kim, Heeseung and Yoon, Sungroh},
  booktitle={CVPR},
  year={2025}
}

@inproceedings{feng2026personalize,
  title={Personalize anything for free with diffusion transformer},
  author={Feng, Haoran and Huang, Zehuan and Li, Lin and Sheng, Lu},
  booktitle={AAAI},
  year={2026}
}

@inproceedings{xu2026withanyone,
  title={Withanyone: Toward controllable and ID consistent image generation},
  author={Xu, Hengyuan and Cheng, Wei and Xing, Peng and Fang, Yixiao and Wu, Shuhan and Wang, Rui and Zeng, Xianfang and Jiang, Daxin and Yu, Gang and Ma, Xingjun and others},
  booktitle={ICLR},
  year={2026}
}

@inproceedings{jiang2025infiniteyou,
  title={Infiniteyou: Flexible photo recrafting while preserving your identity},
  author={Jiang, Liming and Yan, Qing and Jia, Yumin and Liu, Zichuan and Kang, Hao and Lu, Xin},
  booktitle={2025 IEEE/CVF International Conference on Computer Vision (ICCV)},
  pages={10898--10907},
  year={2025},
  organization={IEEE}
}

@article{cheng2025umo,
  title={Umo: Scaling multi-identity consistency for image customization via matching reward},
  author={Cheng, Yufeng and Wu, Wenxu and Wu, Shaojin and Huang, Mengqi and Ding, Fei and He, Qian},
  journal={arXiv preprint arXiv:2509.06818},
  year={2025}
}

@inproceedings{borse2026multihuman,
  title={Multihuman-testbench: Benchmarking image generation for multiple humans},
  author={Borse, Shubhankar and Choi, Seokeon and Park, Sunghyun and Kim, Jeongho and Kadambi, Shreya and Garrepalli, Risheek and Yun, Sungrack and Malladi, Durga and Porikli, Fatih},
  booktitle={NeurIPS},
  year={2025}
}

@article{valentine1991unified,
  title={A unified account of the effects of distinctiveness, inversion, and race in face recognition},
  author={Valentine, Tim},
  journal={The Quarterly Journal of Experimental Psychology Section A},
  volume={43},
  number={2},
  pages={161--204},
  year={1991},
  publisher={SAGE Publications Sage UK: London, England}
}

@article{bruce1986understanding,
  title={Understanding face recognition},
  author={Bruce, Vicki and Young, Andy},
  journal={British journal of psychology},
  volume={77},
  number={3},
  pages={305--327},
  year={1986},
  publisher={Wiley Online Library}
}

@article{sinha2007face,
  title={Face recognition by humans: Nineteen results all computer vision researchers should know about},
  author={Sinha, Pawan and Balas, Benjamin and Ostrovsky, Yuri and Russell, Richard},
  journal={Proceedings of the IEEE},
  volume={94},
  number={11},
  pages={1948--1962},
  year={2006},
  publisher={IEEE}
}

@inproceedings{radford2021learning,
  title={Learning transferable visual models from natural language supervision},
  author={Radford, Alec and Kim, Jong Wook and Hallacy, Chris and Ramesh, Aditya and Goh, Gabriel and Agarwal, Sandhini and Sastry, Girish and Askell, Amanda and Mishkin, Pamela and Clark, Jack and others},
  booktitle={International conference on machine learning},
  pages={8748--8763},
  year={2021},
  organization={PMLR}
}

@misc{wan2025wanopenadvancedlargescale,
      title={Wan: Open and Advanced Large-Scale Video Generative Models}, 
      author={Team Wan and Ang Wang and Baole Ai and Bin Wen and Chaojie Mao and Chen-Wei Xie and Di Chen and Feiwu Yu and Haiming Zhao and Jianxiao Yang and others},
      year={2025},
      eprint={2503.20314},
      archivePrefix={arXiv},
      primaryClass={cs.CV},
      url={https://arxiv.org/abs/2503.20314}, 
}

@article{kong2024hunyuanvideo,
  title={Hunyuanvideo: A systematic framework for large video generative models},
  author={Kong, Weijie and Tian, Qi and Zhang, Zijian and Min, Rox and Dai, Zuozhuo and Zhou, Jin and Xiong, Jiangfeng and Li, Xin and Wu, Bo and Zhang, Jianwei and others},
  journal={arXiv preprint arXiv:2412.03603},
  year={2024}
}

@article{otsu1979threshold,
  title={A threshold selection method from gray-level histograms},
  author={Otsu, Nobuyuki},
  journal={IEEE transactions on systems, man, and cybernetics},
  volume={9},
  number={1},
  pages={62--66},
  year={1979},
  publisher={IEEE}
}

@inproceedings{seo2025efficient,
  title={Efficient personalization of quantized diffusion model without backpropagation},
  author={Seo, Hoigi and Jeong, Wongi and Lee, Kyungryeol and Chun, Se Young},
  booktitle={Proceedings of the Computer Vision and Pattern Recognition Conference},
  pages={7717--7727},
  year={2025}
}

@inproceedings{mou2025dreamo,
  title={Dreamo: A unified framework for image customization},
  author={Mou, Chong and Wu, Yanze and Wu, Wenxu and Guo, Zinan and Zhang, Pengze and Cheng, Yufeng and Luo, Yiming and Ding, Fei and Zhang, Shiwen and Li, Xinghui and others},
  booktitle={Proceedings of the SIGGRAPH Asia 2025 Conference Papers},
  pages={1--12},
  year={2025}
}

@article{team2025longcat,
  title={Longcat-image technical report},
  author={{Meituan LongCat Team} and Ma, Hanghang and Tan, Haoxian and Huang, Jiale and Wu, Junqiang and He, Jun-Yan and Gao, Lishuai and Xiao, Songlin and Wei, Xiaoming and Ma, Xiaoqi and others},
  journal={arXiv preprint arXiv:2512.07584},
  year={2025}
}

@article{wu2025omnigen2,
  title={OmniGen2: Exploration to Advanced Multimodal Generation},
  author={Chenyuan Wu and Pengfei Zheng and Ruiran Yan and Shitao Xiao and Xin Luo and Yueze Wang and Wanli Li and Xiyan Jiang and Yexin Liu and Junjie Zhou and Ze Liu and Ziyi Xia and Chaofan Li and Haoge Deng and Jiahao Wang and Kun Luo and Bo Zhang and Defu Lian and Xinlong Wang and Zhongyuan Wang and Tiejun Huang and Zheng Liu},
  journal={arXiv preprint arXiv:2506.18871},
  year={2025}
}

@inproceedings{kim2022adaface,
  title={Adaface: Quality adaptive margin for face recognition},
  author={Kim, Minchul and Jain, Anil K and Liu, Xiaoming},
  booktitle={CVPR},
  year={2022}
}

@misc{insightface,
  author = {{InsightFace AI Technology}},
  title = {{InsightFace}},
  howpublished = {\url{https://github.com/deepinsight/insightface}},
  year = {2021}
}

@inproceedings{xiao2025omnigen,
  title={Omnigen: Unified image generation},
  author={Xiao, Shitao and Wang, Yueze and Zhou, Junjie and Yuan, Huaying and Xing, Xingrun and Yan, Ruiran and Li, Chaofan and Wang, Shuting and Huang, Tiejun and Liu, Zheng},
  booktitle={CVPR},
  year={2025}
}

@misc{gptimage,
  author = {{OpenAI}},
  title = {{GPT Image}},
  howpublished = {\url{https://chatgpt.com/images/}},
  year = {2026}
}

@misc{nanobanana,
  author = {{Google}},
  title = {{Nano Banana}},
  howpublished = {\url{https://deepmind.google/models/gemini/}},
  year = {2026}
}

@misc{grok,
  author = {{xAI}},
  title = {{grok-imagine-image}},
  howpublished = {\url{https://grok.com/imagine}},
  year = {2026}
}

@misc{seedream,
  author = {{ByteDance Seed}},
  title = {{Seedream}},
  howpublished = {\url{https://seed.bytedance.com/en/seedream4_5}},
  year = {2026}
}

@article{liu2025step1x,
  title={Step1x-edit: A practical framework for general image editing},
  author={Liu, Shiyu and Han, Yucheng and Xing, Peng and Yin, Fukun and Wang, Rui and Cheng, Wei and Liao, Jiaqi and Wang, Yingming and Fu, Honghao and Han, Chunrui and others},
  journal={arXiv preprint arXiv:2504.17761},
  year={2025}
}

@misc{glm-image,
  author = {{Z.ai}},
  title = {{GLM-Image}},
  howpublished = {\url{https://z.ai/blog/glm-image}},
  year = {2026}
}

@inproceedings{kirillov2023segment,
  title={Segment anything},
  author={Kirillov, Alexander and Mintun, Eric and Ravi, Nikhila and Mao, Hanzi and Rolland, Chloe and Gustafson, Laura and Xiao, Tete and Whitehead, Spencer and Berg, Alexander C and Lo, Wan-Yen and others},
  booktitle={ICCV},
  year={2023}
}

@misc{unsplash,
  author = {Unsplash},
  title = {Unsplash Dataset},
  howpublished = {\url{https://unsplash.com/}},
  year = {2026},
  note = {Accessed: 2026-04-23}
}

@inproceedings{karras2017progressive,
  title={Progressive growing of gans for improved quality, stability, and variation},
  author={Karras, Tero and Aila, Timo and Laine, Samuli and Lehtinen, Jaakko},
  booktitle={ICLR},
  year={2018}
}

@article{karpukhin2025fastface,
  title={FastFace: Tuning Identity Preservation in Distilled Diffusion via Guidance and Attention},
  author={Karpukhin, Sergey and Titov, Vadim and Kuznetsov, Andrey and Alanov, Aibek},
  journal={arXiv preprint arXiv:2505.21144},
  year={2025}
}

@inproceedings{wang2023exploring,
  title={Exploring clip for assessing the look and feel of images},
  author={Wang, Jianyi and Chan, Kelvin CK and Loy, Chen Change},
  booktitle={AAAI},
  year={2023}
}

@inproceedings{cai2025diffusion,
  title={Diffusion self-distillation for zero-shot customized image generation},
  author={Cai, Shengqu and Chan, Eric Ryan and Zhang, Yunzhi and Guibas, Leonidas and Wu, Jiajun and Wetzstein, Gordon},
  booktitle={Proceedings of the Computer Vision and Pattern Recognition Conference},
  pages={18434--18443},
  year={2025}
}

@inproceedings{kim2023dense,
  title={Dense text-to-image generation with attention modulation},
  author={Kim, Yunji and Lee, Jiyoung and Kim, Jin-Hwa and Ha, Jung-Woo and Zhu, Jun-Yan},
  booktitle={2023 IEEE/CVF International Conference on Computer Vision (ICCV)},
  year={2023},
}

@inproceedings{hertz2022prompt,
  title={Prompt-to-prompt image editing with cross attention control},
  author={Hertz, Amir and Mokady, Ron and Tenenbaum, Jay and Aberman, Kfir and Pritch, Yael and Cohen-Or, Daniel},
  booktitle={ICLR},
  year={2023}
}

@inproceedings{wu2025less,
  title={Less-to-more generalization: Unlocking more controllability by in-context generation},
  author={Wu, Shaojin and Huang, Mengqi and Wu, Wenxu and Cheng, Yufeng and Ding, Fei and He, Qian},
  booktitle={ICCV},
  year={2025}
}

@article{labs2025flux,
  title={Flux. 1 kontext: Flow matching for in-context image generation and editing in latent space},
  author={{Black Forest Labs} and Batifol, Stephen and Blattmann, Andreas and Boesel, Frederic and Consul, Saksham and Diagne, Cyril and Dockhorn, Tim and English, Jack and English, Zion and Esser, Patrick and others},
  journal={arXiv preprint arXiv:2506.15742},
  year={2025}
}
\bibliographystyle{iclr2027_conference}


\clearpage
\newpage

\end{document}